\documentclass{article}
\usepackage{iclr2027_conference,times}

\usepackage{amsmath,amsfonts,bm}

\def\eqref#1{equation~\ref{#1}}

\def\1{\bm{1}}

\DeclareMathAlphabet{\mathsfit}{\encodingdefault}{\sfdefault}{m}{sl}
\SetMathAlphabet{\mathsfit}{bold}{\encodingdefault}{\sfdefault}{bx}{n}

\usepackage{hyperref}
\usepackage{url}
\usepackage{amsmath,amsthm,graphicx,booktabs,tabularx}
\newtheorem{proposition}{Proposition}
\usepackage{longtable}

\usepackage{etoolbox}
\usepackage{xcolor}
\definecolor{stageblue}{HTML}{004C99}
\definecolor{stagered}{HTML}{B85450}
\definecolor{stageorange}{HTML}{C8690A}
\definecolor{stagegreen}{HTML}{006633}
\definecolor{stagepurple}{HTML}{8064A2}
\AtBeginEnvironment{table}{%
  \setlength{\abovecaptionskip}{0pt}%
  \setlength{\belowcaptionskip}{6pt}}

\graphicspath{{figures/}}
\newcommand{\acc}{\operatorname{Acc}}
\newcommand{\auroc}{\operatorname{AUROC}}

\title{SightLine: What a Vision--Language Model\\
Reads From an Image Is Not\\
What It Answers From}

\author{Qingtao Xia, Siyao Cheng, Jiahua Bao, Yuanjun Jiang, Jie Liu\\
Harbin Institute of Technology}

\iclrfinalcopy

\begin{document}

\maketitle
\lhead{Preprint.}

\begin{abstract}
Information about an image can often be read from a vision--language
model's internal states.  It is natural to conclude that the model answers
from this information.  We show that the language model overwrites a
perfectly readable label and answers through a different pathway.
SightLine tests this by changing a value inside the model, verifying the new
value with an independent probe, and checking whether the answer follows.
In a legend-lookup task, a symbol's pixels stay identical when its assigned
label changes.  A probe still reads the assigned label from the symbol's
visual tokens with perfect accuracy: the vision encoder wrote it there from
the surrounding legend.  On both Qwen models, the language model overwrites
a different label installed at these tokens by its middle layers and keeps
its original answer.  Re-imposing it at every layer still fails to redirect
the answer.  The answer follows the printed label through eight attention
heads, and this separation and pathway replicate in three model families.
A row identity at the symbol's tokens can redirect which legend entry is
read.  On Qwen2.5-VL-7B, injecting it without training switches the answer to
the predicted label on $68\%$ and $88\%$ of evaluation pairs in two layouts,
and reversing it switches the answer back.  The injection steers the same
eight heads to a different printed label.  On real charts, the answer also
follows the printed label.  On natural benchmarks, an image-quality feature
is readable in four model families and generalizes across degradations, yet
does not predict which items the model gets wrong.  Overwriting, not
reading, is the test of use.
More experiments and code are provided in the appendix and
\mbox{\urlstyle{same}\url{https://anonymous.4open.science/r/sightline-supplement/}}.
\end{abstract}

\section{Introduction}
\label{sec:intro}

Information about an image can often be read from the internal states
of a vision--language model (VLM).  Reading this information does not show
that the model uses it to answer a question.  We ask which information
actually affects the answer.  To address this question, we distinguish
three properties of a representation:

\begin{itemize}
\item \textbf{Decodability.}  A probe can read the property from the model's state.
\item \textbf{Transferability.}  The content can be moved: written into another
  context by direct intervention, or read out unchanged after a shift in the data.
\item \textbf{Causal use.}  Changing the representation predictably changes the
  model's behavior.
\end{itemize}

That a probe can read a property the model does not use is the settled lesson
of a decade of probing critique in NLP
\citep{hewitt2019designing,belinkov2022probing,elazar2021amnesic}.
Amnesic probing separates the two by \emph{removal}: erase the property
and watch the behavior.  We separate them by \emph{installation}: write a
different value in, verify with an independent probe that it is there, and
watch what the model does with it.  We call the test
\emph{certified installation} and the instrument SightLine: a probe has a clear
line of sight to a representation, and whether the model shares it is the
question.  We run the test on the visual side of a VLM, where the vision
encoder writes into every visual token before the language model
reads them.  The write can be dated, and the question sharpens: is the
probe reading the encoder's description of the image, or the language model's
path to the answer?

\paragraph{Natural benchmarks raise the question but cannot settle it.}  The
conclusion is drawn most often from pre-answer states on natural benchmarks.
The pattern shows there too: an image-quality feature is readable in
four model families, survives changes of degradation and beats a matched
pixel baseline.  It is already present at the vision--language connector,
yet predicts nothing about which items the model gets wrong
(Appendix~\ref{app:probing}).  These benchmarks offer no exact
counterfactual value of such a feature to write in and verify, so use can
only be bounded by prediction.  A test needs content that can be rewritten
exactly.

\begin{figure}[t]
\centering
\includegraphics[width=\textwidth]{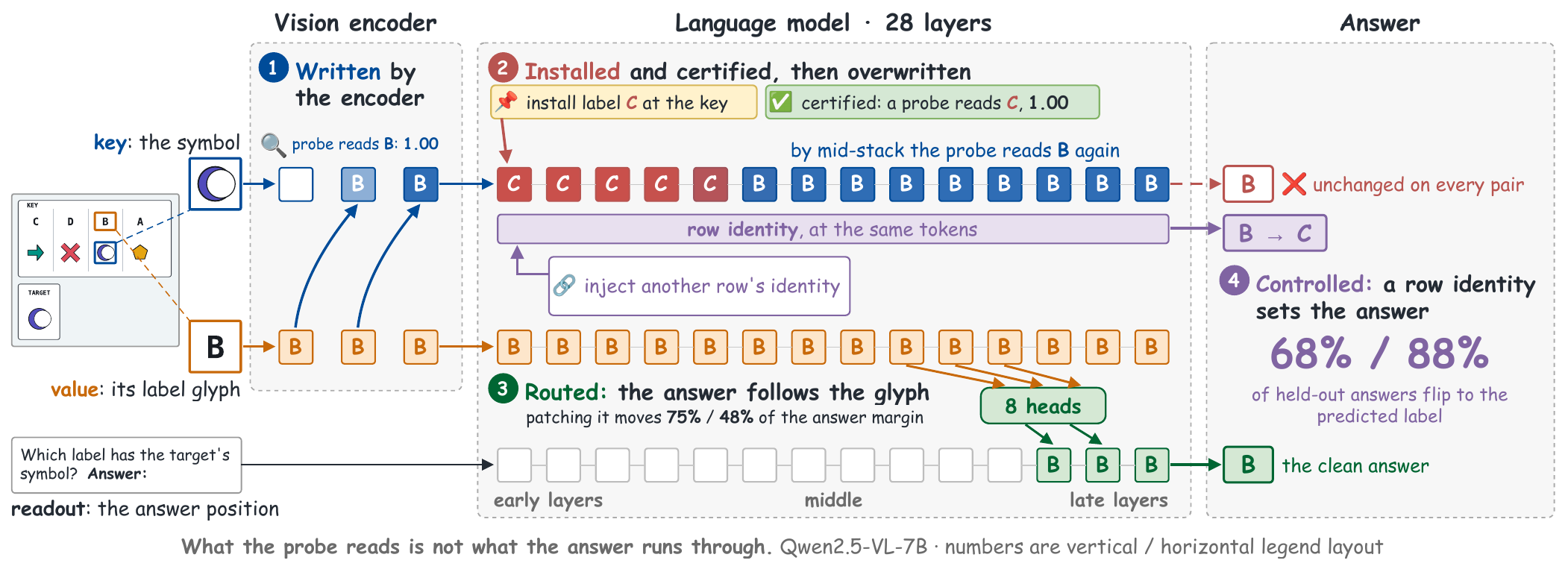}\\[1pt]
\includegraphics[width=\textwidth]{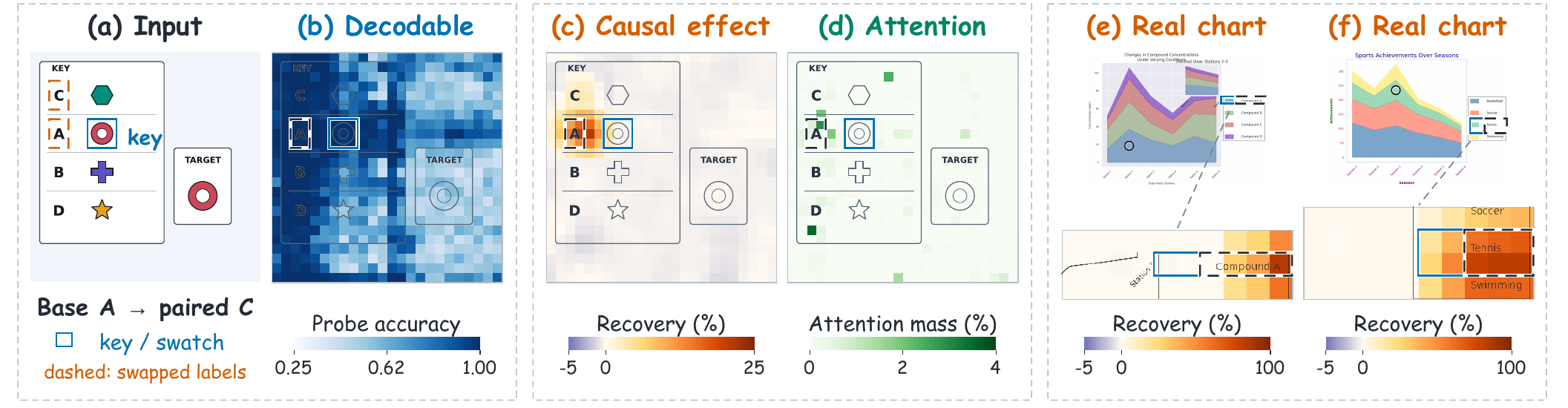}
\caption{\textbf{What a VLM reads from a legend is not what it answers from.}
Top: the pathway on Qwen2.5-VL-7B.  The encoder writes the label at the key
{\color{stageblue}[blue]}.  A certified replacement is overwritten
{\color{stagered}[red]}.  The answer follows the value glyph
{\color{stageorange}[orange]} through eight committee heads
{\color{stagegreen}[green]}, while a row identity controls which entry is read
{\color{stagepurple}[purple]}.  Figure~\ref{fig:overview} reports the results.
Bottom (Qwen3-VL-8B): \textbf{(a)} An example input.  Blue boxes mark the key
or swatch, dashed boxes the label glyphs (in (a), both swapped labels).
\textbf{(b)--(d)} All $24{\times}24$ tokens in this image's coordinates:
(b) probe accuracy over $144$ pairs sharing its layout, (c) this image's relative
recovery averaged over covering $3{\times}3$ patch windows, and (d) eight-head
attention.  Decodability spans the legend row and letter stripe, while causal effect
and attention concentrate at the glyph and a few blank cells.
\textbf{(e)--(f)} Real charts with enlarged legend patch maps on a shared
scale.  Color bars retain negative patch effects
(Appendix~\ref{app:mechanism:maps}).}
\label{fig:flow}
\end{figure}

\paragraph{One forward pass, four questions.}  A legend task built from exact
pixel counterfactuals supplies such content: two images differ only in
two labels exchanged between legend entries.  The visual tokens of the
matched symbol (the \emph{key}) therefore cover identical pixels in both.
We follow the label through one forward pass (Fig.~\ref{fig:flow}) and ask:
what does a probe at the key read, and what wrote it?  If a different label
is installed there, does the answer follow?  What does the answer depend on
instead?  And can that be used to set the answer?  Our findings, which are
also our contributions:

\begin{itemize}
\item \textbf{The vision encoder writes the label into the symbol's tokens
  (Sec.~\ref{sec:key}).}  A probe evaluated on separate pairs reads it
  from the pixel-identical key with perfect accuracy.  On Qwen3-VL-8B
  the encoder writes it within two blocks, by a displacement that leaves
  the states nearly identical by cosine similarity.
\item \textbf{An installed label is verified present, then overwritten
  (Sec.~\ref{sec:key}).}  Certified installation writes the other image's label
  at the key, and an independent probe verifies that it is there.
  Both Qwen models still answer with the original label on every
  evaluation pair.  By mid-stack the model has recomputed the label from
  the legend's own printed labels, and re-imposing it at every layer changes
  nothing.  The null is not a coverage artifact.  Patching every
  pixel-identical token moves the answer, and so does patching the symbol's
  own legend row.  The key inside that row contributes nothing under
  position-basis patching.
\item \textbf{The answer depends on the printed label
  (Sec.~\ref{sec:mechanisms}).}  On Qwen2.5-VL-7B, the checkpoint on which
  the causal chain runs end to end, the answer follows the label printed in
  the legend (the \emph{value} glyph).  Patching the key has no effect at any
  layer.  The answer is assembled at the \emph{readout} position, where it is
  generated, by a committee of eight attention heads.  On Qwen3-VL-8B, where
  attention was measured, its committee looks at the printed label and
  barely at the key.
\item \textbf{A row identity at the key's own tokens sets the answer
  (Sec.~\ref{sec:control}).}  A binding-ID estimator finds what
  position-basis patching cannot express: a \emph{layout-specific row identity}
  at the key's tokens.  This signal tells the model which legend row it is
  looking at and carries causal evidence of a binding signal on both Qwen
  models.  Injected on Qwen2.5-VL-7B with no training, it flips evaluation
  answers to the letter it predicts ($68\%$ and $88\%$).  Reversing the injection
  flips them back, with slot-permuted and norm-matched controls flat.
\end{itemize}

Figure~\ref{fig:flow}, bottom, shows this separation on the image, and
Figure~\ref{fig:overview} quantifies each stage.  The key/value separation, the
dependence on the printed label and the committee replicate causally on three
model families.  On real charts the answer still depends on the printed
label.  On Qwen2.5-VL-7B the row identity is readable at legend swatches
($0.933$ on correctly answered pairs, chance $0.25$) and names the correct
row on $85\%$ of the answers the model gets wrong.  Amplifying it does not
repair them (Sec.~\ref{sec:extensions}).

The probe reads the vision encoder's description of the image, and the language
model answers from something else.  On the visual side of a VLM, a readable
property is the default, not evidence of use: overwriting, not reading, is the
test.

\section{Related Work}
\label{sec:related}

\textbf{Probing and causal use.}  That decodable need not mean used is established
in NLP: control tasks separate what a probe extracts
from what it learns \citep{hewitt2019designing}, a property can be
encoded even when the training task does not need it
\citep{ravichander2021probing}, a survey documents it
\citep{belinkov2022probing}, amnesic probing tests behavior by \emph{removing} a property
\citep{elazar2021amnesic}, and causal abstraction licenses an interpretation
when interventions on the variable and on the network agree
\citep{geiger2021causal}.  We take this as premise.  Our delta is separation by
installation that verifies a counterfactual value in place, on a visual
pathway where the encoder's write can be dated.

\textbf{Visual information flow in VLMs.}  Where a VLM's language model
takes its visual information is known: extracted from the image tokens in
early-to-middle layers and routed to the question and answer positions, after
which the image tokens can be pruned
\citep{chen2024fastv,neo2024towards,kaduri2024whats,zhang2025crossmodal,basu2024understanding},
and video models route temporal information similarly \citep{kim2026map}.
Those studies locate the \emph{flow}.  Logit-lens reads
\citep{neo2024towards,jiang2025interpreting} find object identity decodable at
the object's own image tokens.  Upstream, the encoder mixes the image globally
and repurposes low-information tokens for that computation
\citep{darcet2024registers}, so a token can carry a label its pixels lack.  We ask what such a read is reading: installing a certified value at a visual
position, dating its write to the encoder and watching the answer bypass it
turns ``decodable at the image tokens'' into a report on the encoder.

\textbf{Causal interventions.}  Activation patching localizes causal
representations by splicing counterfactual runs \citep{meng2022locating}.  Path
and attribution patching extend localization from positions to edges of the
computational graph \citep{goldowskydill2023path,syed2024attribution}.  Our positive results use
position-basis patching and a binding-ID estimator.  Our central negative (no
transferable label at the key) is a negative for those instruments: a learned
fixed-rank subspace \citep{geiger2024finding} leaves it intact
(Sec.~\ref{sec:key}), and the edge-level search that could overturn it is
named (Sec.~\ref{sec:discussion}).

\textbf{Readout and binding.}  In multiple-choice answering, sparse sets of
mid-layer heads assemble the answer at the readout position
\citep{lieberum2023does,wiegreffe2024answer}, and binding IDs link entities to
in-context attributes \citep{feng2023binding}.  In VLMs, failures on
multi-object tasks have been read as a binding problem
\citep{campbell2024binding}, binding IDs are shared by an object's image tokens
and its textual mentions \citep{saravanan2025investigating}, and position IDs
serve as content-independent spatial indices for binding
\citep{assouel2026visual}.  Our account's destination side replicates the
readout committee in a VLM.  The binding-ID estimator we reimplement, certify on
its published cells, and point at visual stimuli, where it recovers a signal
position-basis patching cannot express.  That row identity is
content-independent in the same sense but is not the image position: it
survives translating the legend, a position difference from blank cells of the
same rows carries almost nothing (Sec.~\ref{sec:control}), and what it names
is a layout-bound legend slot (Sec.~\ref{sec:extensions}).

\textbf{Internal states and self-knowledge.}  Probes read calibration and
truthfulness from language models
\citep{kadavath2022language,burns2023discovering,azaria2023internal}, and
similar hopes attach to VLM states for hallucination detection
\citep{li2023evaluating}.  Step-level verification \citep{lightman2023lets}
motivates our matched verifier.  We add the test it
skips: privileged self-knowledge must beat \emph{matched observable evidence}
at equal capacity, and Qwen3-VL-8B's does not (Appendix~\ref{sec:boundary}).

\section{Certified Installation}
\label{sec:framework}

\begin{figure}[t]
\centering
\includegraphics[width=\textwidth]{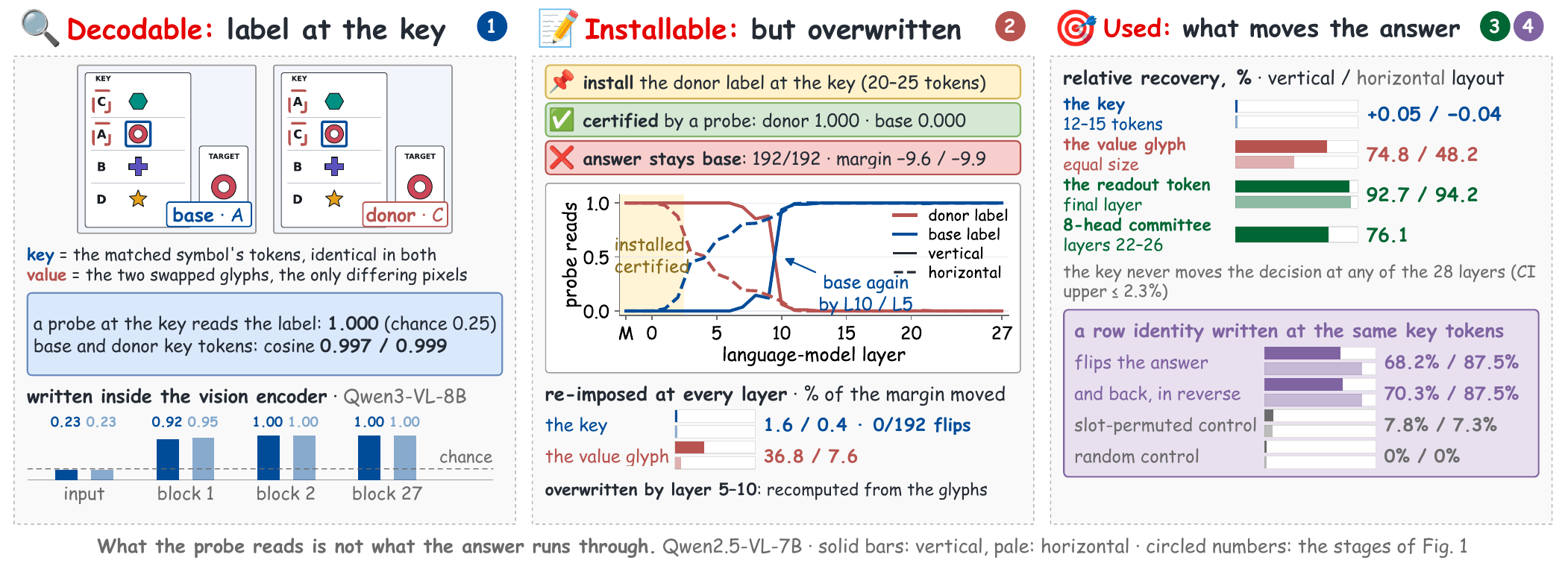}
\caption{\textbf{Quantitative evidence for Fig.~\ref{fig:flow}'s pathway.}
Qwen2.5-VL-7B.  Recovery on $64$ pairs per layout.  Certification and answer
control on $192$ held-out pairs (encoder dating: Qwen3-VL-8B).  Bars:
vertical (solid), horizontal (pale).  Circles: Fig.~\ref{fig:flow}'s stages.
Left: the label is decodable at the pixel-identical key and written in the
encoder.  Middle: an installed label is certified, overwritten by mid-stack
and never followed, even installed persistently.  Right: the value glyph, readout and eight-head committee carry the answer.
Row-identity injection controls it reversibly.}
\label{fig:overview}
\end{figure}

\subsection{Task, Notation, and Models}
\label{sec:setup}

\textbf{Task and stimuli.}  Each image shows four items and a legend mapping
four symbols to letter labels.  The paired image swaps the target symbol's legend
row with a distractor's and leaves every other pixel untouched, so the
answer must follow the mapping (Fig.~\ref{fig:overview}, left).  Stimuli come in
two \emph{visual families}, one per legend layout (vertical and horizontal),
which differ in icons, fonts and backgrounds
(Appendix~\ref{app:stimuli:legend}), and an unlabeled pair of numbers is
vertical then horizontal.  The prompt spells
out the operation (find the identical symbol, read its label), and the claim
is scoped to operation-specified retrieval, at ceiling on every reported
family and checkpoint (Appendix~\ref{app:protocols:gates}).
We call the visual tokens covering the matched symbol the \emph{key}, the
label glyph in its legend row the \emph{value}, and the answer position the
\emph{readout}.  Within a pair, the image whose answer
an intervention tries to change is the \emph{base}, the other the
\emph{donor}.  The key is nine tokens on Qwen3-VL-8B's $32$-px grid.  On
Qwen2.5-VL-7B's unaligned $28$-px grid it is $12$--$15$ at equal size and $20$--$25$
over the symbol's full region.

\textbf{Models.}  Three checkpoints
pass every behavioral criterion: Qwen2.5-VL-7B \citep{bai2025qwen25vl},
Qwen3-VL-8B \citep{qwen2025qwen3vl} and gemma-3-12b-it
\citep{gemma2025gemma3}.
Four others do not and are excluded (Appendix~\ref{app:tables:gates}).
Qwen2.5-VL-7B is the primary checkpoint: every stage from the key null to
control of the emitted answer runs there, and so does the real-chart diagnosis
of Sec.~\ref{sec:extensions}.  Qwen3-VL-8B carries the instruments run only
there (the encoder dating, the region ladder, the read maps, the
attention audit and the commitment-depth control), and gemma-3-12b-it is the
third lineage.  Each section names its checkpoint, and no
number is compared across checkpoints.

\textbf{Constructed counterfactuals.}  Every inference in
Sec.~\ref{sec:key} rests on holding the key's pixels fixed while the binding
changes.  No collection of natural images supplies that, so the pair is
constructed, and its ground truth lets a manipulation check certify what a
patch installed.  The ecological cost is measured: minimal pairs re-rendered
from real chart corpora replicate the value locus under the same estimator,
with the prior-attributable shortcut component bounded below $5\%$ per pair
(Sec.~\ref{sec:extensions}).

\subsection{Installation as a Test of Causal Use}
\label{sec:formulation}

Fix a position set $P$ and write $h$ for the model's state there on a base input, $z(h)$ for the property
in question (here the label bound to the symbol at $P$), and $f(h)$ for the
emitted answer.  A probe is a map $g$ with $g(h)=z(h)$ on held-out inputs.  The
standard test of use is \emph{removal}: apply an operator $\mathcal{R}$ meant to
destroy $z$ and ask whether behavior changes
\citep{elazar2021amnesic,ravfogel2020null}.  We use \emph{installation}: apply
$\mathcal{I}_v$, which writes the value $v \neq z(h)$ at $P$, and ask the same
question.  The two differ in what their null observations admit.

\begin{proposition}[installation separates what unchecked removal confounds]
\label{prop:install}
The removal observation $f(\mathcal{R}h)=f(h)$, without a check on
$\mathcal{R}h$, is consistent both with $z$ being
causally unused and with $\mathcal{R}$ having failed, i.e.\ $z(\mathcal{R}h) =
z(h)$.  The certified-installation observation
$\bigl(g(\mathcal{I}_v h)=v,\; f(\mathcal{I}_v h)=f(h)\bigr)$, with $g$ read on
the same forward pass, is inconsistent with the corresponding failure in
$g$'s basis, $g(\mathcal{I}_v h)=z(h)$.
\end{proposition}

An unchecked removal null cannot be told from a failed removal; amnesic
probing checks removal by projecting until retrained linear probes fall to
majority-class accuracy \citep{elazar2021amnesic}.  Installation checks
presence instead: the first
coordinate of the installation observation is a manipulation check on the
intervened state itself, and $v$ specifies a predicted answer against
which behavior is checked.  Both checks certify only in the probe's basis
(proof in Appendix~\ref{app:protocols:proof}).

We implement $\mathcal{I}_v$ by activation patching: the donor run's states are
spliced into the base run at $P$, and an out-of-sample probe $g$ reads the
patched state on the same forward pass, at the patch site and at every later
depth.
What Prop.~\ref{prop:install} leaves open, the paper measures.  A single
install leaves the model free to recompute $z$ downstream, which $g$ reads back
at later depths, and re-imposing $\mathcal{I}_v$ at every layer removes even
that freedom.  The certificate speaks in $g$'s basis, and
Sec.~\ref{sec:control} finds a different write at the same $P$ that does
move the answer.  The probe therefore checks only what the patch
installed.  Whether the model uses it is decided by the answer, and every
causal claim below rests on interventions and their controls, not on the
probe.

\subsection{Measuring Causal Effects}
\label{sec:measuring}

To find what the answer does depend on, we apply the same patch over nested
image regions, layers, the readout position and attention heads, add a binding-ID
injection \citep{feng2023binding} for a code that base and donor share, and
score every intervention with one estimand.

\textbf{Estimand.}  For a base/donor pair, let
$\mathrm{margin}=\mathrm{logit}(\text{donor answer})-\mathrm{logit}(\text{base
answer})$ on the answer token.  A patch splices donor activations into the base
run at chosen positions.  \emph{Relative recovery} is the percent of the
base-to-donor margin it moves ($100\%$: answers like the donor, $0\%$:
unchanged).  \emph{Reverse damage} is the same quantity with donor as
base and the same positions patched.  A localization claim requires its CI lower
bound above zero, so no effect is an artifact of direction.  Bootstraps are over
pairs ($10{,}000$ resamples), never over conditions within a pair.

\textbf{Normalization and equivalence.}  Recovery is normalized by each
model's clean margin span over $128$ pairs: $19.9$, $53.9$ and $28.6$ on
Qwen2.5-VL-7B, Qwen3-VL-8B and gemma-3-12b-it, so one logit unit reads
$2.7\times$ larger on Qwen2.5-VL and $1.9\times$ on gemma-3 than on Qwen3-VL.  Every table is read \emph{within} a model.  A null localization
is claimed only when the recovery's bootstrap CI \emph{upper} bound is below
$15\%$ (a one-sided criterion fixed in advance), and only beside an
equal-size positive control that moves the answer and, after
Sec.~\ref{sec:key}, evidence that the patch installed something.  Every key
CI has half-width under $0.3\%$ (precision, multiplicity:
Appendix~\ref{app:protocols:estimand}).

\textbf{Validity criteria.}  Splits, primary estimands and criteria were fixed
before any forward pass.  We interpret an intervention only when its capability
and manipulation checks pass.  A failed check makes the result \emph{invalid},
an instrument that could not run, not negative evidence
(every instance in Appendix~\ref{app:casebook}, each claim's instrument and
boundary in Table~\ref{tab:ledger}, measurement sites in
Appendix~\ref{app:protocols:sites}).

\newcommand{\rebExContentMax}{0.30}%
\newcommand{\rebExMirrorMin}{4.78}%
\newcommand{\rebExMirrorMax}{40.27}%
\newcommand{\rebRouteFlippedV}{134}%
\newcommand{\rebRouteFlippedH}{172}%
\newcommand{\rebRouteUndoneV}{134}%
\newcommand{\rebRouteUndoneH}{172}%
\newcommand{\rebRouteWriteV}{62.0}%
\newcommand{\rebRouteWriteH}{85.4}%
\newcommand{\rebRouteRandomUndoneMax}{1}%

\section{The Key: Decodable, Installable, Overwritten}
\label{sec:key}

At the \emph{key}, the label is decodable at ceiling, a different label can be
installed and certified, and the answer does not follow it
(Fig.~\ref{fig:flow}, stages 1 and 2).  The key's pixels
are byte-identical across a minimal pair, so anything its tokens encode about
the label was computed from context rather than read off the symbol.  Numbers
are Qwen3-VL-8B's, which carries the encoder dating and the region
ladder.  The probe, the installation certificate and its readback also run on
Qwen2.5-VL-7B, the checkpoint whose answer Sec.~\ref{sec:control} controls,
and the key null holds on all three checkpoints.

\textbf{The label is decodable at the key.}  A linear probe trained on separate
pairs reads the label bound to the matched symbol from the key's tokens at
$1.000$ against a chance rate of $0.25$, in both visual families and against a
max-statistic permutation null.  Base and donor key tokens have cosine
similarity $0.999$, so a cosine audit reports them as carrying the same
content.  The probe overrules the audit: the key carries its label at ceiling, and so
does the rest of its legend row (Fig.~\ref{fig:flow}, bottom b).

\textbf{The encoder writes the label.}  Probing
the same positions at increasing encoder depth dates the write.  At the
encoder's input (patch embedding plus position, the only interface with
solely the token's own pixels), the probe sits at chance ($0.23$), those pixels being identical within a pair.  After one attention
block it reads $0.92$ and $0.95$, and after two $1.00$.  The displacement carrying the label is
about $2\%$ in relative $L_2$, which is why the cosine audit missed it, and a
geometric map places decodability along the matched legend row and letter
stripe rather than in local ink.  The probe at the key reads the encoder's
description of the legend, finished before the language model exists.

\textbf{A different label can be installed and certified.}  Running the key patch and reading the patched state with an
out-of-sample probe in the same forward pass, the installed donor value
decodes at $1.000$ at the merger and through the first layers, and the base
value not at all.  This confirms that the counterfactual label is
readable in the patched state before we test its effect on the answer.
The same certificate holds on gemma-3 (Appendix~\ref{app:gemma}) and on
Qwen2.5-VL-7B, with $1.000$ donor and $0.000$ base on $192$ pairs unseen by a
probe trained on $384$ others, at the merger, where those tokens are the
donor's own, and into the language model's first layers, where they are not.

\begin{figure}[t]
\centering
\includegraphics[width=\textwidth]{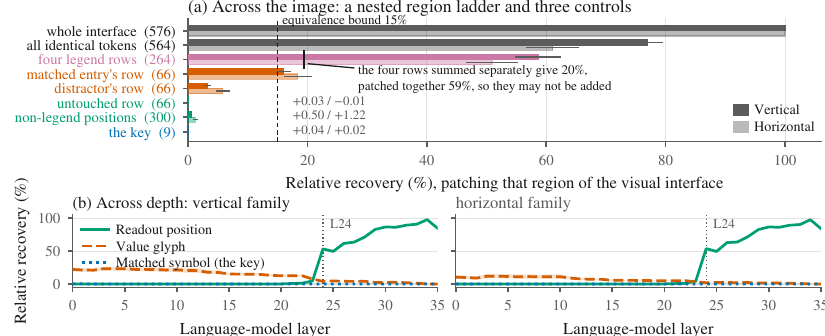}
\caption{Causal localization on Qwen3-VL-8B.  \textbf{(a)} Patching regions of
the visual interface, largest first.  The whole interface, the pixel-identical
tokens, the four legend rows, the matched entry's row and the key are nested.
The distractor's row, an untouched row and non-legend positions are controls.
The two swapped glyphs carry $100\%$ of the pixel difference, so the chain
decomposes the recovery ceiling rather than sampling it.  The interface is live
at $66$, $264$, $564$ and $576$ tokens.  The key's nine are the one region where
it is not (Appendix~\ref{app:mechanism:band}).
\textbf{(b)} Layer-wise patching, pair-clustered $95\%$ CIs: the key moves the
decision at no layer (worst-case CI upper $0.53\%$), the value glyph contributes
early and decays, the readout crosses $50\%$ at layer $24$, the model's
generic commitment depth.}
\label{fig:where}
\end{figure}

\textbf{The answer does not follow the installed label.}  In the same forward
passes, the patched answer is the base letter in $192/192$ pairs in both
families, with a large negative donor-minus-base logit margin.  On
Qwen2.5-VL-7B it is likewise $192/192$ and $192/192$, at margin $-9.6$ and $-9.9$.
Nor is this a one-interface artifact: layer-wise residual patching at the key's
positions never moves the decision at any layer (Fig.~\ref{fig:where}b), while
an equal-size patch on the value glyph does.

\textbf{The installed label is overwritten by mid-stack.}
The patched positions still carry the donor's label at the merger and through
the early layers, then cross back: by layers $8$--$16$ the probe reads the
\emph{base} label again from the same positions.  The intervention is not
ignored: the model recomputes the value it was handed from the legend's own
glyphs.  This is the paper's one place where a behavioral null gets a
mechanism rather than an absence, and it is not one model's quirk.
Qwen2.5-VL-7B, which has no re-injection of encoder tokens into the language
model at all, overwrites the same install at a comparable depth or sooner: the
donor value holds to layer $6$ and crosses back at layer $10$ of $28$ in the
vertical layout and by layer $5$ in the horizontal, with the base label read at
ceiling from layer $13$ on (Fig.~\ref{fig:overview}, middle).  Whatever performs the recomputation, it is not that
architecture's extra pathway.

\textbf{Re-imposing the label at every layer changes nothing.}  A value installed once and
recomputed by mid-stack leaves open that the model would read one that survived.
It would not.  Re-imposing the donor's value at the key at \emph{every} layer,
with the rest of the legend held clean, still leaves the answer
where it was ($0.2\%$ and $0.1\%$ of the margin here, $1.6\%$ and $0.4\%$ on
Qwen2.5-VL-7B, with no pair in $192$ flipping in either model), while the
same operation one row over, at the value, moves it ($8.4\%$ and $6.3\%$ here,
$36.8\%$ and $7.6\%$ on Qwen2.5-VL), and the row identity written into those rows decides
the answer outright (Sec.~\ref{sec:control}).  Those tokens are read, and
read as content: exchanging what the two symbols \emph{are} moves the answer
$11\times$ and $6\times$ further here than importing a counterfactual in which
only their labels differ (Table~\ref{tab:persistent}).  What the key never
supplies is the label bound to it.

\textbf{Written into the label glyph, the label at the symbol barely moves
the answer.}  There the donor's symbol tokens move the answer at most
$\rebExContentMax\%$ of the margin more than the base's own pixel-identical
symbol tokens, while the donor's glyph tokens move it $\rebExMirrorMin\%$ to
$\rebExMirrorMax\%$ even from the symbol's positions
(Table~\ref{tab:rebuttal-exchange}).  The symbol's positions are read, and at
the visual interface the label a probe reads there is not in the form in which
the answer reads a label, even with everything the encoder mixed into those
tokens.  On Qwen2.5-VL the language model later writes into the key the label
it recomputes from the legend, in a form the readout heads can read
(Appendix~\ref{app:rebuttal:mixing}).

\begin{table}[t]
\centering
\caption{The label at the symbol, written into the label glyph.
Entries are relative recovery (\%, $256$ pairs/layout: $64$ calibration and
$192$ unseen). Label content: the donor's symbol tokens written over the base's
label glyph minus the base's own pixel-identical symbol tokens written there,
with pair-clustered $95\%$ CIs. Glyph at glyph or at symbol: the donor's glyph
tokens written at the base's glyph (the reference) or at its symbol's
positions. Every layer: written at every layer with the context frozen. Full
table: Table~\ref{tab:exchange}.}
\label{tab:rebuttal-exchange}
\footnotesize
\setlength{\tabcolsep}{2pt}
\begin{tabular*}{\linewidth}{@{\extracolsep{\fill}}l%
r@{\extracolsep{0pt}\hspace{2pt}}l@{\extracolsep{\fill}\hspace{2\tabcolsep}}%
r@{\extracolsep{0pt}\hspace{2pt}}l@{\extracolsep{\fill}\hspace{2\tabcolsep}}rrrr@{}}
\toprule
& \multicolumn{4}{c}{\textbf{Label content at the glyph}} & \multicolumn{2}{c}{\textbf{Glyph at glyph}} & \multicolumn{2}{c}{\textbf{Glyph at symbol}} \\
\cmidrule(lr){2-5}\cmidrule(lr){6-7}\cmidrule(l){8-9}
\textbf{Model, write site} & \multicolumn{2}{c}{V} & \multicolumn{2}{c}{H} & V & H & V & H \\
\midrule
Qwen3-VL-8B, visual interface & $0.04$ & {\scriptsize $[-0.01,\,0.09]$} & $-0.04$ & {\scriptsize $[-0.09,\,0.01]$} & $10.25$ & $9.36$ & $8.73$ & $9.73$ \\
Qwen3-VL-8B, every layer & $0.08$ & {\scriptsize $[0.02,\,0.14]$} & $0.07$ & {\scriptsize $[0.01,\,0.13]$} & $8.09$ & $6.64$ & $6.64$ & $4.78$ \\
Qwen2.5-VL-7B, merger & $0.30$ & {\scriptsize $[0.21,\,0.40]$} & $0.00$ & {\scriptsize $[-0.07,\,0.07]$} & $73.94$ & $49.55$ & $40.27$ & $36.84$ \\
\bottomrule
\end{tabular*}
\end{table}

\textbf{The null is not a coverage artifact.}  An incomplete
patch would explain an unmoved answer, so we patched everything the label
could reach (Fig.~\ref{fig:where}a) and slid the key patch's footprint across
the image (Fig.~\ref{fig:flow}, bottom c).  Replacing \emph{every}
pixel-identical visual token ($564$ of $576$, leaving only the two swapped
glyphs) recovers $76.9\%$ and $61.0\%$.  The matched symbol's own $66$-token
legend row recovers $16.0\%$ and $18.4\%$, the same $66$ tokens from either entry the
counterfactual never touched recover between $-0.01\%$ and $+0.05\%$, and all $300$
non-legend positions (every chart item and every patch of canvas) recover
$0.5\%$ and $1.2\%$.  The carrier is the legend strip, specific to the entries
that changed, where the encoder spreads copies of the changed labels
beyond their glyphs (Appendix~\ref{app:rebuttal:mixing}).  The key's
nine tokens sit inside the most potent row in the image and contribute
$0.04\%$.  The rows are also where the mapping enters the
language model: their merger tokens alone move the decision, with reverse
damage, and the DeepStack taps do not
(Appendix~\ref{app:mechanism:study07}).

\textbf{Scope.}  The key null is relative to position-basis patching,
which cannot see a binding code that base and donor \emph{share}, the code
Sec.~\ref{sec:control} finds at these same tokens.  Nor does it depend on the
basis: on Qwen2.5-VL a learned subspace at the key (rank $\le1024$, three
layers) flips at most $1\%$ of held-out answers, like a label-shuffled
control, while the same search at the value flips $100\%$ and $99\%$ at rank
$64$ (Appendix~\ref{app:key:subspace}).  Region effects are super-additive ($59\%$ for four rows that sum to $20\%$), so the
carrier is localized \emph{to} the matched row, not within it.  Here the equal-size value control is the weakest of the three
($26.1\%$ and $11.9\%$ on the discovery split, the second below the $15\%$
bound), and the null rests on the within-run ratio (the key sits about
$300\times$ below its value control), with the digit-task control and
the stronger value controls on Qwen2.5-VL and gemma-3
(Table~\ref{tab:digits}).

\section{Localizing the Answer Pathway}
\label{sec:mechanisms}

Table~\ref{tab:interventions} follows what the answer runs through
(Fig.~\ref{fig:flow}, stage 3) on Qwen2.5-VL-7B.

\begin{table}[t]
\centering
\caption{Causal interventions on Qwen2.5-VL-7B. Entries are relative recovery
(\%, $64$ pairs/layout). The last four rows give predicted flips
(\%, $192$ held-out pairs/layout). Brackets: $95\%$ CIs (layer sweep: worst CI
upper bound). Key patches are equivalent to zero. Row writes use a $3\times3$ lattice.}
\label{tab:interventions}
\footnotesize
\setlength{\tabcolsep}{3pt}
\begin{tabular*}{\linewidth}{@{\extracolsep{\fill}}lc%
r@{\extracolsep{0pt}\hspace{2pt}}l@{\extracolsep{\fill}\hspace{2\tabcolsep}}%
r@{\extracolsep{0pt}\hspace{2pt}}l@{}}
\toprule
\textbf{Intervention} & \textbf{Tokens} & \multicolumn{2}{c}{\textbf{Vertical (\%)}} & \multicolumn{2}{c}{\textbf{Horizontal (\%)}} \\
\midrule
\textbf{Key} / equal-size patch & $12$--$15$ & $0.05$ & {\scriptsize $[-0.11,\,0.21]$} & $-0.04$ & {\scriptsize $[-0.18,\,0.11]$} \\
Key / full region & $20$--$25$ & $0.08$ & {\scriptsize $[-0.12,\,0.28]$} & $0.18$ & {\scriptsize $[0.03,\,0.34]$} \\
Key / worst of $28$ layers & $12$--$15$ & $\le 2.28$ &  & $\le 0.48$ &  \\
\addlinespace[2pt]
\textbf{Value} / equal-size patch & $12$--$15$ & {\boldmath $74.84$} & {\scriptsize $[71.77,\,77.79]$} & {\boldmath $48.16$} & {\scriptsize $[44.21,\,52.07]$} \\
Readout, final layer & $1$ & $92.7\phantom{0}$ &  & $94.2\phantom{0}$ &  \\
Top-$8$ heads, cross-family & -- & \multicolumn{4}{c}{$76.06$ {\scriptsize $[75.11,\,76.99]$}} \\
\addlinespace[2pt]
\textbf{Row identity} / forward & $9$ & {\boldmath $68.2\phantom{0}$} &  & {\boldmath $87.5\phantom{0}$} &  \\
Slot-permuted control & $9$ & $7.8\phantom{0}$ &  & $7.3\phantom{0}$ &  \\
Norm-matched random & $9$ & $0.0\phantom{0}$ &  & $0.0\phantom{0}$ &  \\
Row identity / reverse & $9$ & {\boldmath $70.3\phantom{0}$} &  & {\boldmath $87.5\phantom{0}$} &  \\
\bottomrule
\end{tabular*}
\end{table}

\textbf{The value glyph moves the answer, and the key never does.}  Patching the
key recovers $+0.05\%$ and $-0.04\%$, and stays inside the bound over the
symbol's full region and at each of the $28$ layers (CI upper $\le 2.3\%$).  The equal-size patch on the value glyph
recovers $74.8\%$ and $48.2\%$, with reverse damage.  With digit values and
answer letters confined to a randomized option line, the digit glyph recovers
$98.8\%$ and $82.1\%$: the answer follows the value where it lives, not the
answer token.

\textbf{Eight heads assemble the answer at the readout.}  Patching the readout
token is sufficient from layer $24$ of $28$ and carries $93\%$ and $94\%$ of
the margin by the last layer, after visual positions stop being sufficient.
No single head suffices (the strongest reaches $12.4\%$).  The top eight of a
full sweep, ranked on one family and scored on the other, recover $76.1\%$.
On Qwen3-VL-8B, where attention was measured, the committee looks at the
glyph, not the key: $3.2\%$ and $1.9\%$ of its attention mass
fall on the glyph's six tokens and $0.2\%$ and $0.1\%$ on the key's nine
(Fig.~\ref{fig:flow}, bottom d).  Read at all $36$ layers, attention
from the question tokens to each key token stays below that to a non-legend
image token after the first three layers (Fig.~\ref{fig:layerwise-attention}).

\section{Answer Control by a Row Identity at the Key}
\label{sec:control}

\textbf{A row identity at the key carries a binding signal.}  Position-basis
patching cannot see a binding code that base and donor share
\citep{feng2023binding}.  A binding-ID estimator, certified in-checkpoint on
its published task, finds one: a row-identity difference injected at the key's own tokens
recovers $34.1\%$ and $54.0\%$, against $1.6\%$ and $0.4\%$ for a donor
patch, $1.2\%$ and $1.7\%$ for a norm-matched random injection, and
$12.4\%$ and $14.4\%$ for a slot-permuted twin.  This is causal evidence of a
binding signal, not a complete account of binding.

\textbf{The row identity controls the emitted answer.}  With scale and layer
window chosen on separate calibration pairs, the injection
(Fig.~\ref{fig:flow}, stage 4) flips $192$
held-out answers per family to the predicted letter on $68.2\%$ and $87.5\%$ of
pairs, against slot-permuted controls below $8\%$ and random controls at zero,
and its reverse flips donors back at $70.3\%$ and $87.5\%$.  No
pixels or weights change (Fig.~\ref{fig:overview}, right): the model reads a different
legend entry because a representation the label probe never read, and
position-basis patching could not see, tells it which entry it is looking at.
The readable label is not the carrier, the value supplies content, and a
distinct row identity selects the entry
(Appendix~\ref{app:extended-mechanisms}).

\newcommand{\natVRecMain}{31.3}%
\newcommand{\natVHitsMain}{35}%
\newcommand{\natVHitPct}{18.2}%
\newcommand{\natVD}{+17.5}%
\newcommand{\natVDCI}{[14.6,\,20.4]}%
\newcommand{\natVWrongHitsMax}{1}%
\newcommand{\natVOwnLo}{61}%
\newcommand{\natVOwnHi}{19}%
\newcommand{\natVRecSame}{2.1}%
\newcommand{\natVHeldMinusFree}{+2.2}%
\newcommand{\natVHeldMinusFreeCI}{[+1.7,\,+2.7]}%
\newcommand{\natVOneShotZero}{0}%
\newcommand{\natVOneShotTwelve}{0}%
\newcommand{\natVOneShotSixteen}{2}%
\newcommand{\natVOneShotRecMax}{10.5}%
\newcommand{\cycVP}{3.08}%
\newcommand{\cycVPCI}{[2.68,\,3.48]}%
\newcommand{\cycVRatio}{0.88}%
\newcommand{\cycVLj}{69}%
\newcommand{\cycVLu}{4}%
\newcommand{\cycVLuLo}{+0.45}%
\newcommand{\cycVLuHi}{+0.24}%
\newcommand{\rteVChanged}{35}%
\newcommand{\rteVFlipped}{35}%
\newcommand{\rteVBack}{35}%
\newcommand{\rteVF}{50.6}%
\newcommand{\rteVFCI}{[48.1,\,53.1]}%
\newcommand{\rteVRandBackMax}{0}%
\newcommand{\rteVRandKeptMin}{35}%
\newcommand{\rteVG}{70.7}%
\newcommand{\rteVGFlips}{24}%
\newcommand{\natHRecMain}{55.2}%
\newcommand{\natHHitsMain}{111}%
\newcommand{\natHHitPct}{57.8}%
\newcommand{\natHD}{+31.4}%
\newcommand{\natHDCI}{[28.3,\,34.5]}%
\newcommand{\natHWrongHitsMax}{2}%
\newcommand{\natHOwnLo}{117}%
\newcommand{\natHOwnHi}{96}%
\newcommand{\natHRecSame}{1.0}%
\newcommand{\natHHeldMinusFree}{-0.1}%
\newcommand{\natHHeldMinusFreeCI}{[-0.3,\,+0.1]}%
\newcommand{\natHOneShotZero}{171}%
\newcommand{\natHOneShotTwelve}{138}%
\newcommand{\natHOneShotSixteen}{0}%
\newcommand{\natHOneShotRecMax}{70.0}%
\newcommand{\cycHP}{5.38}%
\newcommand{\cycHPCI}{[5.06,\,5.69]}%
\newcommand{\cycHRatio}{0.97}%
\newcommand{\cycHLj}{222}%
\newcommand{\cycHLu}{0}%
\newcommand{\cycHLuLo}{-0.09}%
\newcommand{\cycHLuHi}{-0.07}%
\newcommand{\rteHChanged}{112}%
\newcommand{\rteHFlipped}{111}%
\newcommand{\rteHBack}{112}%
\newcommand{\rteHF}{58.4}%
\newcommand{\rteHFCI}{[56.5,\,60.2]}%
\newcommand{\rteHRandBackMax}{5}%
\newcommand{\rteHRandKeptMin}{105}%
\newcommand{\rteHG}{83.7}%
\newcommand{\rteHGFlips}{92}%
\newcommand{\rteRandFMin}{0.5}%
\newcommand{\rteRandFMax}{2.5}%
\newcommand{\rteRandGMax}{2.1}%
\newcommand{\natPairs}{192}%
\newcommand{\natRuns}{384}%
\newcommand{\natWrongHitsMax}{2}%
\newcommand{\rteFirstAttempt}{384}%
\newcommand{\rteEvalPairs}{384}%
\newcommand{\rteAnomaly}{0.875}%

\textbf{The row identity acts through the readout committee.}  On
Qwen2.5-VL-7B, restoring the committee's eight clean head outputs at the answer
position undoes all $\rebRouteUndoneV$ and $\rebRouteUndoneH$ predicted flips,
and writing its injected outputs into a clean run flips $\rebRouteWriteV\%$ and
$\rebRouteWriteH\%$ of answers (Table~\ref{tab:rebuttal-route}).  Eight random
heads undo at most $\rebRouteRandomUndoneMax$ of these flips and produce none,
and under the injection the committee's attention moves from the base row's
label glyph to the predicted row's (Appendix~\ref{app:rebuttal:route}).
Unscaled row states computed by the model, with the legend free, switch
$\natVHitPct\%$ and $\natHHitPct\%$ of answers to the predicted label, and
restoring the same eight heads returns every changed answer to the clean answer
(Appendices~\ref{app:rebuttal:native} and~\ref{app:rebuttal:native-route}).

\begin{table}[t]
\centering
\caption{The row identity's route through the readout committee on
Qwen2.5-VL-7B ($192$ unseen pairs/layout, eager attention): head outputs
patched at the answer position under the row-identity injection.
Flips: answers switched to the predicted row's label (\% of pairs). Undone:
predicted flips that no longer occur, of those the injection produced. Margin:
change in the predicted-minus-base logit margin from the clean run, in \% of
the injection's ($12.19$ and $14.43$ logits). Full tables:
Tables~\ref{tab:route-attention} and~\ref{tab:route-patch}.}
\label{tab:rebuttal-route}
\footnotesize
\setlength{\tabcolsep}{3pt}
\begin{tabular*}{\linewidth}{@{\extracolsep{\fill}}lrrrrrr@{}}
\toprule
& \multicolumn{3}{c}{\textbf{Vertical}} & \multicolumn{3}{c}{\textbf{Horizontal}} \\
\cmidrule(lr){2-4}\cmidrule(l){5-7}
\textbf{Condition} & Flips & Undone & Margin & Flips & Undone & Margin \\
\midrule
Row-identity injection & $69.8$ & -- & $100$ & $89.6$ & -- & $100$ \\
\addlinespace[2pt]
\multicolumn{7}{@{}l}{\emph{Injected run, the heads' clean outputs restored}} \\
\quad Committee (8 heads) & $0.0$ & $134/134$ & $36.1$ & $0.0$ & $172/172$ & $31.3$ \\
\quad 8 layer-matched random heads & $69.8$ & $1/134$ & $101.2$ & $90.1$ & $0/172$ & $102.2$ \\
\quad 8 random heads, layers 12 to 27 & $69.8$ & $1/134$ & $99.2$ & $89.6$ & $0/172$ & $99.8$ \\
\addlinespace[2pt]
\multicolumn{7}{@{}l}{\emph{Clean run, the heads' injected outputs written in}} \\
\quad Committee (8 heads) & $62.0$ & -- & $80.3$ & $85.4$ & -- & $80.3$ \\
\quad 8 layer-matched random heads & $0.0$ & -- & $-1.2$ & $0.0$ & -- & $-2.0$ \\
\quad 8 random heads, layers 12 to 27 & $0.0$ & -- & $1.0$ & $0.0$ & -- & $0.4$ \\
\bottomrule
\end{tabular*}
\end{table}

\textbf{The identity is a legend slot, not an image position.}  With the
legend panel moved to two shifted positions, the same $\Delta$ still flips
$81\%$ and $90\%$ of answers at the first and $60\%$ and $93\%$ at the second, while a position difference from blank cells of the
same rows flips $12\%$ and $0\%$.  A six-layer window keeps $32\%$ and $79\%$
against permuted controls at $0\%$ and $2\%$, and without the context freeze
the injection is non-specific (Appendix~\ref{app:position}).

\section{Generality Across Models, Codebook Sizes, and Real Charts}
\label{sec:extensions}

One invariant runs through every experiment: across model families, codebook
sizes and real charts, the position that encodes the label never supplies the
answer (Table~\ref{tab:replication}).

\begin{table}[t]
\centering
\caption{Cross-model replication. Cells: vertical / horizontal layout. Recovery
normalized per model. Depth: first sufficient / total layers. Committees use a held-out layout. Flips use $192$
held-out pairs/layout. Reverse injection restores the base answer. Dash: not tested.
Qwen3-VL patch cells: the $192$-pair confirmation split. The $64$-pair discovery
split gives $26.1/11.9$ for the value.}
\label{tab:replication}
\footnotesize
\setlength{\tabcolsep}{3pt}
\begin{tabular*}{\linewidth}{@{\extracolsep{\fill}}lccc@{}}
\toprule
\textbf{Measure} & \textbf{Qwen2.5-VL-7B} & \textbf{Qwen3-VL-8B} & \textbf{gemma-3-12b-it} \\
\midrule
Key recovery (\%) & \makebox[2.9em][r]{$0.05$}\,/\,\makebox[2.9em][l]{$-0.04$} & \makebox[2.9em][r]{$0.04$}\,/\,\makebox[2.9em][l]{$0.02$} & \makebox[2.9em][r]{$0.04$}\,/\,\makebox[2.9em][l]{$-0.15$} \\
Value recovery (\%) & {\boldmath \makebox[2.9em][r]{$74.8$}\,/\,\makebox[2.9em][l]{$48.2$}} & {\boldmath \makebox[2.9em][r]{$23.8$}\,/\,\makebox[2.9em][l]{$12.0$}} & {\boldmath \makebox[2.9em][r]{$87.0$}\,/\,\makebox[2.9em][l]{$92.6$}} \\
\addlinespace[2pt]
Readout depth & $24/28$ & $24/36$ & $29/48$ \\
Top-$8$ recovery (\%) & $76.1$ & $80.9$ & $77.0$ \\
\addlinespace[2pt]
Forward flips (\%) & {\boldmath \makebox[2.9em][r]{$68.2$}\,/\,\makebox[2.9em][l]{$87.5$}} & {\boldmath \makebox[2.9em][r]{$0.0$}\,/\,\makebox[2.9em][l]{$0.0$}} & -- \\
Reverse flips (\%) & {\boldmath \makebox[2.9em][r]{$70.3$}\,/\,\makebox[2.9em][l]{$87.5$}} & {\boldmath \makebox[2.9em][r]{$0.0$}\,/\,\makebox[2.9em][l]{$0.0$}} & -- \\
\bottomrule
\end{tabular*}
\end{table}

\textbf{The account replicates across model families.}  Qwen3-VL-8B adds
DeepStack re-injection and a different token grid, and gemma-3-12b-it shares no
lineage with either.  Both replicate the key null against a value control,
readout assembly, and a readout committee found from scratch, since head indices
do not port ($80.9\%$ on Qwen3-VL, $77.0\%$ on gemma-3).  The ordering replicates,
not the layer index.  On gemma-3 the row delta beats its slot-permuted control
but not a norm-matched random injection, so causal binding evidence is
Qwen-only.

\textbf{Behavioral control is checkpoint-specific.}  The grid of injection
scales and layer windows that flips Qwen2.5-VL produces zero predicted
Qwen3-VL flips in all $60$ calibration cells and both $192$-pair held-out sets,
despite moving margins.  Scale and DeepStack controls do not explain it.

\textbf{The separation holds at eight entries.}  On Qwen3-VL-8B, doubling the
codebook leaves behavior at ceiling, the key patch inside the bound with its
manipulation check passed, and the value control moving the answer
with reverse damage.  The binding control is collinear at eight rows, so
binding is claimed through four entries.  At sixteen the model's accuracy
falls, which bounds the scope.

\textbf{On real charts, the answer follows the printed label, and the row
identity is readable.}  On minimal
pairs re-rendered from real chart corpora \citep{yang2025ecd}, the matched
swatch transfers nothing on Qwen3-VL-8B while the label control and a swatch
from a different chart move the answer, with the shortcut component bounded
below $5\%$.  On Qwen2.5-VL-7B, which answers $0.739$ of $1{,}400$ legend
questions there, the row identity estimated on synthetic legends is readable
at the real swatches ($0.933$ of correctly answered pairs, chance $0.25$), and on
$85\%$ of wrong answers the readout names the correct row.
Amplifying it does not repair them ($+0.011$ accuracy, inside every control,
Appendix~\ref{app:extensions}).

\section{Discussion and Limitations}
\label{sec:discussion}

Middle-depth assembly by a sparse committee replicates a text-only mechanism
\citep{lieberum2023does,wiegreffe2024answer}.  The source side is new: a
content-only visual key, a layout-bound row identity, and an encoder-written
value certified at image tokens but bypassed by the answer.

\textbf{Natural benchmarks show the same pattern.}  On pre-answer states, an
image-quality axis is decodable in four model families
and transfers between blur and downscale in $37$ of $40$ cells, beating a
matched pixel baseline in each.  It is already present at the vision--language
connector, predicts none of the item-level accuracy loss, and on Qwen3-VL-8B
a verifier reading it ties one reading observable evidence.  Nothing can be
installed there, so use is bounded by prediction
(Appendix~\ref{app:probing}).

The key's position is used, since a row identity written there sets the
answer.  The label a probe reads there is not, and the title contrasts the two.  The null is instrument-relative: it
survives a fixed-rank subspace search \citep{geiger2024finding}, and
edge-level analyses \citep{goldowskydill2023path,syed2024attribution} remain
open.  Binding
evidence is Qwen-only, behavioral control checkpoint-specific, and the
real-chart path incomplete (Appendix~\ref{app:extended-discussion}).

\section{Conclusion}
\label{sec:conclusion}

We asked whether a VLM's answer runs through what a probe reads from its
internal states, and tested it by certified installation: write a
different value into the representation, verify it arrived and watch the
answer.  The probe read what the vision encoder wrote, and the answer came from
elsewhere.  In the legend task, the label at the
matched symbol's tokens is decodable at ceiling, installed, certified and
overwritten by mid-stack, while the answer follows the label's glyph, an
eight-head readout committee and a layout-specific row identity whose injection
sets the emitted answer on Qwen2.5-VL-7B.  The core of this account replicates
causally across three model families, and its value locus on real charts.  The
same pattern appears over natural benchmarks, where a decodable, transferable
image-quality feature predicts none of the model's item-level errors.  On a VLM's visual side,
decodability is the default, not evidence of use, and a claim of use needs an
intervention with a manipulation check.  The row identity is a
train-free handle on which entry the model reads.  Open directions are a binding instrument beyond four entries and the
row identity's necessity.

\subsection*{Reproducibility statement}
For every study, data splits, stimulus manifests, primary estimands and
pass/fail criteria were written into a protocol document before any model
forward pass, and failed capability or manipulation checks are recorded as
invalid rather than negative.  Appendix~\ref{app:protocols} gives the
criteria and estimators used in the main text, including the estimator's
model-dependent normalizer and the exact form of the equivalence criterion.
Appendices~\ref{app:key}--\ref{app:extensions} and~\ref{app:rebuttal} report the full per-arm
numbers, including every control condition, and Appendix~\ref{app:models}
lists every checkpoint and data source.  All supplementary materials
are available in an anonymized repository at
\url{https://anonymous.4open.science/r/sightline-supplement/}:
the stimulus generators, manifests with their SHA-256 hashes, patch runners,
analyzers with their threshold regression tests, and the protocol documents
with their revision history, so that the order of criteria and results can
be checked.

\bibliography{strings,refs}
\bibliographystyle{iclr2027_conference}

\clearpage
\appendix
\section*{Appendix Overview}

\begingroup
\hypersetup{hidelinks}
\setlength{\tabcolsep}{0pt}
\newcommand{\overviewpart}[2]{%
  \textbf{\ref{#1}} & \textbf{\nameref{#1}}\,\dotfill\, & \pageref{#1} \\
  & \small #2 & \\ \addlinespace[5pt]}
\noindent\begin{tabularx}{\linewidth}{@{}p{1.7em}Xr@{}}
  \overviewpart{app:stimuli}{Rendered pairs with legends, digit legends and
    text options, codebooks of 8 and 16 entries, real-chart pairs and the
    degradation ladder. Extends Sec.~\ref{sec:framework}.}
  \overviewpart{app:protocols}{The claim ledger, the causal estimator,
    measurement sites, validity criteria, cross-backend agreement, the proof of
    Prop.~\ref{prop:install} and reproduction. Extends
    Sec.~\ref{sec:framework}.}
  \overviewpart{app:key}{Decodability, the certificate and overwrite, an
    install that cannot be overwritten, the region ladder, the shape key, read
    maps and a learned subspace. Extends Sec.~\ref{sec:key}.}
  \overviewpart{app:pathway}{Layer sweep, commitment depth, the readout
    committee, digit legends, the row identity, answer control on two
    checkpoints and position controls. Extends Secs.~\ref{sec:mechanisms}
    and~\ref{sec:control}.}
  \overviewpart{app:extensions}{The behavioral screen, gemma-3-12b-it,
    codebooks of 8 and 16 entries, real charts and one table across settings.
    Extends Sec.~\ref{sec:extensions}.}
  \overviewpart{app:probing}{Four model families, path selection,
    decodability and transfer, the matched verifier and a terminated direction.
    Extends Secs.~\ref{sec:intro} and~\ref{sec:discussion}.}
  \overviewpart{app:casebook}{Each validity check that rejected a model, task
    size, instrument, run or sentence. Extends Sec.~\ref{sec:framework}.}
  \overviewpart{app:extended-discussion}{What is new and what replicates, the
    limitations in full, and the outlook. Extends Sec.~\ref{sec:discussion}.}
  \overviewpart{sec:pbr}{A separate finding on geometry judgments, kept
    compact. The main text does not rely on it.}
  \overviewpart{app:models}{Every checkpoint and benchmark, and each model's
    visual-token grid. Extends Sec.~\ref{sec:framework}.}
  \overviewpart{app:rebuttal}{Text-to-image
    attention at every layer, the label at the symbol written into the label
    glyph, the row identity's route through the readout committee, accuracy
    recorded under the rank-3 slot projection, a chart-native row
    direction on real charts, model-computed row states with the legend
    free and their route through the committee, and the key tested against
    the encoder's mixing and six readout families.  Extends Secs.~\ref{sec:key} to~\ref{sec:extensions}.}
\end{tabularx}
\endgroup

\section{Stimulus and Task Details}
\label{app:stimuli}

Every mechanism claim in this paper is measured on stimuli that were rendered,
audited and hashed before any model produced an answer.  This appendix
catalogs the task families with rendered examples, because the strength of the
causal design is easiest to judge by looking at what actually differs within a
minimal pair.

\subsection{Four-Entry Legend Families}
\label{app:stimuli:legend}

\begin{figure}[!ht]
\centering
\includegraphics[width=\textwidth]{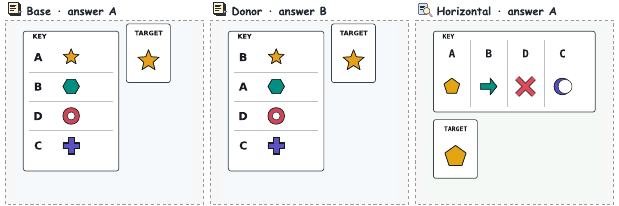}
\caption{Vector redraws of the stimuli. Left, middle: a value-locus minimal pair from the vertical
family (pair \texttt{car-v-v-000}, base and donor).  The four icons, the
target, the background, and every pixel outside two label glyphs are
byte-identical.  Only the labels of the matched row (star) and a distractor
row (hexagon) are transposed (A$\leftrightarrow$B), so the correct answer
must flip from A to B.  Right: the base image of the corresponding horizontal
family pair (\texttt{car-v-h-000}), with a different icon vocabulary
(pentagon/arrow/x/crescent), fonts, layout axis, and backgrounds.}
\label{fig:stim-legend}
\end{figure}

Each stimulus is a 768$\times$768 canvas containing a legend panel
(labeled \textsc{key} in the image, with four rows or columns mapping icons to letter labels) and a \textsc{target}
card showing one icon (Fig.~\ref{fig:stim-legend}).  The prompt specifies the
operation (``find the identical symbol and read its label'').  Two pair types
share this geometry:

\textbf{Value-locus pairs.}  The pair fixes the target symbol and all
icon pixels and transposes exactly two label glyphs, so the matched symbol's
row carries a different letter.  The only pixel difference between base and
donor is the two swapped glyphs.  The matched symbol is pixel-identical.  These
are the pairs behind the key null, the readout sweep, the committee, and the
row-identity estimator.

\textbf{Query pairs.}  The complement: the legend is pixel-identical and only
the \textsc{target} icon changes, so the model must re-run the match.  The
query is not a self-sufficient transplantable key
(Appendix~\ref{app:key:query}).

Scale: 576 pairs per pair type per family, 2{,}304 questions per set (both
mappings $\times$ two operation-specified prompts), 9{,}216 behavioral
questions and 5{,}760 images in total, with image hashes unique, disjoint
across families and from the earlier legend study of
Appendix~\ref{app:mechanism:study07}.  Balancing is exactly
factorial: answer letters, target icons, base/donor column pairs, backgrounds,
and the four target positions are each exactly balanced, and the target
position is fully crossed with the answer letter (a first implementation left
$4$ of the $16$ answer$\times$position cells empty and was corrected before
any model answer).

\textbf{Pre-answer render audits (per family, per pair type).}  Every
counterfactual pair's answers differ.  Value-locus pairs differ \emph{only} in the two swapped
glyphs (all icon regions pixel-diff zero).  Region masks are non-empty,
grid-aligned, and equal-token-count where controls require it.  Letter and
symbol boxes share \emph{zero} merged visual tokens (the 32-pixel grid
alignment that a naive port of the predecessor layout would have violated:
the letter and symbol boxes would have shared three merged tokens, and a
payload verdict could have been produced by leakage alone).

\subsection{Digit Legends and Text Options}
\label{app:stimuli:digits}

Because in the letter stimuli the retrieved value \emph{is} the emitted
answer token, a deflationary reading existed (the ``value'' results might be
answer-token bookkeeping).  Two derived families remove it:

\textbf{Digit legends.}  The legend maps icons to digit glyphs from
$\{2,4,7,9\}$.  The A--D letters leave the image entirely and appear only in a
text option line \texttt{A) $\sigma$(A) B) $\sigma$(B) \dots} under a
per-pair bijection $\sigma$, balanced so the emitted letter is exactly
decoupled from the retrieved digit (each of the 24 bijections used exactly 24
times, and every answer-letter $\times$ answer-digit cell exactly $576/16=36$).
Token geometry is untouched: digits render at the same size in the same
cells.

\textbf{Text counterfactual.}  Holding the digit-legend \emph{image}
byte-identical, the counterfactual transposes two digits in the text option
line only, verified to tokenize to the same length and to differ at exactly
the two option-digit positions.  This is the pair type that located the value-to-answer-token mapping at the
option-line digit token and measured its editing deadline
(Appendix~\ref{app:mechanism:stage10}).

\textbf{Non-legend MCQ controls.}  Two further tasks keep the four-option
format and remove retrieval entirely: a no-legend visual task (name the
displayed shape, with options as shape names in text) and a text-only task (the
target named in words).  These are the controls that show the layer-24
landmark to be the model's generic commitment depth
(Appendix~\ref{app:mechanism:layer24}).

\subsection{Codebook Scaling to 8 and 16 Entries}
\label{app:stimuli:scale}

\begin{figure}[!ht]
\centering
\includegraphics[width=\textwidth]{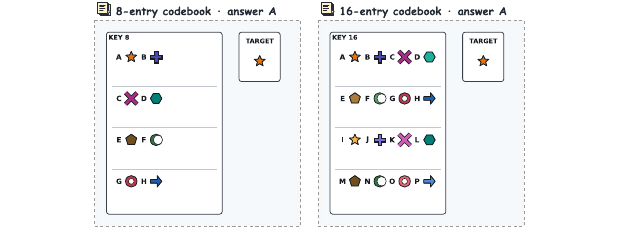}
\caption{Vector redraws of the stimuli. Left: an 8-entry stimulus (\texttt{car-s8-v-000}, labels A--H, 4
rows $\times$ 2 columns).  Right: a 16-entry stimulus
(\texttt{car-s16-v-000}, labels A--P, 4$\times$4).  In the 16-entry codebook
the icon vocabulary necessarily reuses shapes at different shades (compare
rows 1/3 and 2/4: star/cross/x/hexagon and pentagon/crescent/ring/arrow in two
color variants each).  The size-16 capability failure concentrates exactly on
these same-shape different-shade confusions (Appendix~\ref{app:scale}).}
\label{fig:stim-scale}
\end{figure}

The scaling generator extends the renderer lineage: same canvas, same
per-entry cell sizes, same paired row-exchange construction, labels
\texttt{A..H} / \texttt{A..P} audited as distinct single tokens per model,
576 pairs per size per family with hashes disjoint from all four-entry sets
and from the other size.  Pre-GPU audits additionally fix 64-pair
mechanism manifests stratified by answer $\times$ target position, and
64 content-balanced row-identity estimation samples per cell with all cyclic
rotation contexts (512 images at size 8, 1{,}024 at size 16).

\subsection{Real-Chart Minimal Pairs (ECD)}
\label{app:stimuli:ecd}

\begin{figure}[!ht]
\centering
\includegraphics[width=\textwidth]{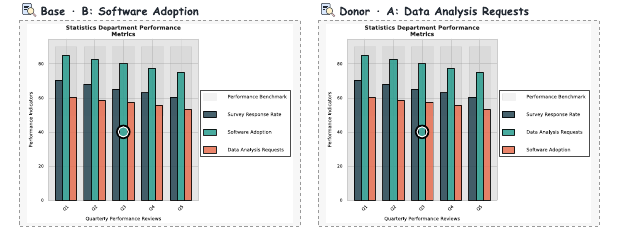}
\caption{Vector redraw of a real-chart minimal pair (\texttt{car-ecd-ecd10k-004647}),
re-rendered from corpus-shipped matplotlib source under a fixed seed.  The
plot area, the ringed query point, and the option text are identical.  The
only difference is which series label sits beside which legend swatch (here
``Software Adoption'' and ``Data Analysis Requests'' are transposed), so the
correct answer for the ringed teal bar changes.  This pair is also one of the
three on which the two inference interfaces disagree: it generates correctly
under the deployment backend on both prompt variants, yet its donor form
misses the exact argmax under the HF logit interface, reproducibly
(Appendix~\ref{app:casebook}).}
\label{fig:stim-ecd}
\end{figure}

ECDBench and ECD-10k-Images ship the matplotlib source for every chart
(1{,}224 and 10{,}535 scripts), which is what makes exact pixel
counterfactuals possible on real charts: re-rendering under a fixed seed
yields two forms that differ only in the legend's label--swatch pairing
(Fig.~\ref{fig:stim-ecd}).  Content (data, series names, palettes, chart
types) is untouched.  Layout is normalized as a \emph{disclosed} deviation: a
fixed 768$\times$576 canvas passes through the vision preprocessor
unchanged, the legend is rebuilt outside the plot area (the corpora
overwhelmingly use \texttt{loc='best'}, which occludes the data), and legend
geometry is derived from the token grid so key and value never share a token.
Twelve per-pair audits raise rather than warn.  Among them, the pixel
difference is confined to the two swapped label boxes, swatches and texts are
pairwise token-disjoint, the ring marker is identical across forms, and the
option order is never the identity permutation.

Because ECD series names are semantically load-bearing (the data is generated
to match them), a model can answer from priors without reading the legend.
The behavioral gate therefore scores \emph{pairs}, not charts: a pair
survives only if all four cells (\{base, donor\} $\times$ two prompts) are
answered correctly, which is only possible by reading the legend.  Of 350
audited script-disjoint pairs, 222 survive ($0.6343$ $[0.5829, 0.6829]$
against a $0.50$ floor fixed in advance).  The survivor set is balanced on
every design factor (all $p > 0.25$) and selected only on ring isolation:
post-hoc analysis shows survival tracks the ringed point's clearance from
other series ($p = 0.0245$), not swatch color separation ($p = 0.51$).  The
pair-level $2{\times}2$ table (both correct 227 / base-only 37 / donor-only
20 / neither 66 on the current gate outputs) bounds the prior-attributable
component at $17/350 = 4.9\%$ $[0.6\%, 9.1\%]$ (historical first-pool
snapshot: $11/150 = 7.3\%$, never mixed with the current denominator).

\subsection{Degradation Ladder for the Probing Experiments}
\label{app:stimuli:ladder}

The calibration stimuli behind Appendix~\ref{sec:boundary} hold the item,
question, options, and token layout fixed and change only pixels: the clean
image, five scale-invariant Gaussian blur levels (radius $f \cdot \min(H,W)$,
$f \in \{0.0025, 0.005, 0.01, 0.02, 0.04\}$) and five downscale--upscale
levels ($s \in \{\tfrac12, \tfrac14, \tfrac18, \tfrac1{16},
\tfrac1{32}\}$), plus a uniform blank image as the floor, applied \emph{after} replicating the model's own
image preprocessing so the degradation the model receives is exactly the one
applied.  Scale: five benchmarks (GQA, MMStar, POPE, HallusionBench, and
MathVista) \citep{hudson2019gqa,chen2024mmstar,li2023evaluating,
guan2024hallusionbench,lu2024mathvista}, four model families, 250 base items per benchmark for the
original two and 100 for the added three, 16 sampled paths per view.  A third
operator (five-level Gaussian noise, 1{,}250 views, 20{,}000 paths) exists
for the transfer-breaking control.

\subsection{Environment and Backends}
\label{app:stimuli:env}

All experiments ran locally on 8$\times$ NVIDIA L20 (46\,GB).  Behavioral
gates run on vLLM with greedy decoding and a strict single-letter parser.
Mechanism runs use native HF Transformers forwards.  Cross-backend agreement
is measured before any scan on a new checkpoint and required to be
$\ge 0.98$, after a case in which the two backends agreed on only $83.4\%$
of items for one candidate model (Appendix~\ref{app:casebook}).

\section{Protocols, Estimators, and Validity Criteria}
\label{app:protocols}

For every study, the stimulus manifests (with SHA-256 hashes), data splits,
primary estimands, pass/fail criteria, control conditions and the capability
checks that must pass before any effect is interpreted were written into a
protocol document before any model forward pass.  Those documents are part of
the supplementary material.  Table~\ref{tab:ledger} summarizes, per claim, the instrument that decides it
and the boundary of the conclusion it supports.  The rest of this appendix gives
the machinery behind that table.

%
\begingroup
\setlength{\tabcolsep}{3pt}
\footnotesize
\begin{longtable}{@{}>{\raggedright\arraybackslash}p{3.55cm}
                    >{\raggedright\arraybackslash}p{3.65cm}
                    >{\raggedright\arraybackslash}p{2.25cm}
                    >{\raggedright\arraybackslash}p{3.60cm}@{}}
\caption{Claim ledger: for each claim, the instrument that decides it, the
checkpoints and settings it holds on, and the boundary of what it supports.
Recovery magnitudes are not comparable across models
(Sec.~\ref{sec:framework}).  Read within a column.}
\label{tab:ledger}\\
\toprule
Claim & Decisive evidence (instrument) & Holds on & Boundary \\
\midrule
\endfirsthead
\multicolumn{4}{@{}l}{\emph{Table~\ref{tab:ledger}, continued from the previous page.}}\\
\toprule
Claim & Decisive evidence (instrument) & Holds on & Boundary \\
\midrule
\endhead
\midrule
\multicolumn{4}{r@{}}{\emph{continued on the next page}}\\
\endfoot
\bottomrule
\endlastfoot

\multicolumn{4}{@{}l}{\emph{The key} (Sec.~\ref{sec:key})}\\
\midrule
The key's tokens carry the bound label &
Held-out linear probe at $1.000$, chance $0.25$ (decoding) &
Qwen3-VL, Qwen2.5-VL, gemma-3 &
Decodability only, licensing nothing about use \\

The label can be installed there and verified &
Independent probe reads the donor's label off the patched key at $1.000$
(manipulation check) &
Qwen3-VL, Qwen2.5-VL, gemma-3 &
Certifies what the patch installed, not what the model does with it \\

No position-basis transfer at the key, at any layer &
Layer-wise residual patching, CI upper below the $15\%$ bound at every
layer &
Qwen3-VL, Qwen2.5-VL &
Instrument-relative: survives a learned fixed-rank subspace at the key
(next row), while the edge-level analysis stays open \\

No learned subspace at the key transports the label &
Rank-$r$ interchange at the key, $r\le1024$, three layers: flips $\le1\%$,
recovery CI upper $\le6.8\%$, label-shuffled control at the same level, while the
same search at the value glyph flips $100/99\%$ at rank $64$ &
Qwen2.5-VL &
Linear fixed-rank interchange applied once per layer at five layers, not covering
non-linear readouts or pair-varying subspaces \\

The carrier is the legend strip, entry-specific, and skips the key &
Nested region patch: all $564$ pixel-identical tokens $76.9/61.0\%$, the
matched row $16.0/18.4\%$, an untouched entry's row $\pm0.05\%$, all $300$
non-legend positions $0.5/1.2\%$ &
Qwen3-VL &
Region-completeness closed here only.  Effects are super-additive, so regions may
not be summed.  Qwen2.5-VL closed at the symbol's region, never at row
granularity \\

The installed value is overwritten from context &
Same-pass probe reads the donor's label at the merger, the base label again by
mid-stack (L8--16 of 36 on Qwen3-VL, L10 and L5 of 28 on Qwen2.5-VL) &
Qwen3-VL, Qwen2.5-VL &
Not measured on gemma-3.  The checkpoint without encoder re-injection overwrites
at a comparable depth or sooner, so the pathway is not that architecture's \\

The null survives an install that cannot be overwritten &
Donor activations re-imposed at every layer with the legend frozen: $0.2/0.1\%$
and $1.6/0.4\%$, no pair flipping, against $8.4/6.3\%$ and $36.8/7.6\%$ one
row over &
Qwen3-VL, Qwen2.5-VL &
Same instrument as the row-identity write.  The two symbol swaps beside it are
post-hoc diagnostics on Qwen3-VL only \\
\midrule
\multicolumn{4}{@{}l}{\emph{What the model uses} (Secs.~\ref{sec:mechanisms}, \ref{sec:control})}\\
\midrule
The answer is assembled at the readout position by a small readout committee &
Top-8 of a full head sweep, ranked on one visual family and scored on the other
&
Qwen3-VL, Qwen2.5-VL, gemma-3 &
Head indices and the absolute layer do not port, but the ordering does \\

Attention identifies the route but does not rank the movers &
Within-committee attention mass versus causal recovery, $\rho=-0.14$ &
Qwen3-VL &
One task, one committee.  A caution about attention-based attribution, not a
general law \\

A layout-specific row identity carries causal binding evidence &
Binding-ID injection against slot-permuted and norm-matched controls, paired
CIs excluding zero &
Qwen3-VL, Qwen2.5-VL &
Causal evidence of a binding signal, not a complete account of binding.  The
slot-specific part is layout-bound \\

The row identity is a legend-slot code, not an image position &
The same $\Delta$ on legends moved by one to four layout cells ($81/90\%$ flips
against $68/88\%$), a blank-cell position difference from the same rows
($12/0\%$), and a six-layer window ($32/79\%$) &
Qwen2.5-VL &
Within-layout translation only.  Across layouts the slot-specific part stays
layout-bound.  Without the context freeze the injection is non-specific \\
\midrule
\multicolumn{4}{@{}l}{\emph{Scope} (Sec.~\ref{sec:extensions})}\\
\midrule
The row identity controls the emitted answer (Sec.~\ref{sec:control}) &
Predicted-letter flip rate on zero-overlap held-out pairs &
Qwen2.5-VL only &
Zero flips on Qwen3-VL under the same grid.  Neither cell extrapolates to
the other \\

Neither magnitude nor the re-injection pathway explains that difference &
The $\alpha$ grid, and the whole grid re-run with the DeepStack taps suppressed
in context, estimation and injection alike &
Qwen3-VL &
Still zero predicted and zero any-flips in all $120$ cells and both held-out
sets, with capability inside the criterion and recovery \emph{higher}.  The
difference is unexplained \\

The key/value separation survives ecological and load shifts &
Same analyzer, unchanged criteria, on real chart minimal pairs and an eight-entry
codebook &
Real charts, size 8 &
Real charts support the value locus only.  The binding instrument and the
real-chart readout check fail validity and are not read as negative \\

On real charts the row identity is readable, and amplifying it does not
repair errors &
Slot readout at the swatch ($0.933$ on correct pairs, $0.855$ on wrong pairs,
chance $0.25$).  Answer-agnostic amplification against norm-matched, subspace
and reversed controls ($+0.011$, all inside) &
Qwen2.5-VL, real charts &
Decodability, not causal transport across layouts.  The amplification
null is valid and does not establish whether the identity guides the
real-chart answer \\
\midrule
\multicolumn{4}{@{}l}{\emph{Probing on natural benchmarks} (Appendix~\ref{sec:boundary})}\\
\midrule
A visual-accessibility axis is decodable and transfers across operators, yet
knows nothing item-level and beats no matched observable evidence &
Cross-operator transfer against a matched classical pixel probe, an item-level
residual null, and a matched latent versus output-only verifier &
4 families, 5 benchmarks (transfer).  Qwen3-VL-8B (verifier) &
Low-pass operators only, and the axis already exists at the connector.  No
intervention on this axis was run: usability is bounded behaviorally, not
representationally \\
\end{longtable}
\endgroup

\subsection{Causal Estimator}
\label{app:protocols:estimand}

For a base/donor minimal pair, all causal arms share one estimand.  On the
answer-token first-token logits,
\[
\mathrm{margin} = \mathrm{logit}(\text{donor letter}) -
\mathrm{logit}(\text{base letter}), \qquad
\mathrm{recovery} = \frac{\mathrm{margin}_{\mathrm{patched}} -
\mathrm{margin}_{\mathrm{base}}}{\mathrm{margin}_{\mathrm{donor}} -
\mathrm{margin}_{\mathrm{base}}} .
\]
Recovery $1$ means the patched run answers like the donor, and $0$ means
unchanged.  \emph{Reverse damage} is the identical quantity computed with the
roles exchanged (the donor run as base, the same positions patched from the
base run), and every localization claim requires its CI lower bound above zero,
so that a recovery cannot be an artifact of one direction.  The bootstrap unit
is always the \emph{pair} (10{,}000 resamples).  Strata, dual prompts, and
conditions within a pair are never treated as independent samples.

\paragraph{Normalization and cross-model comparison.}  The
normalizer $\mathrm{margin}_{\mathrm{donor}} - \mathrm{margin}_{\mathrm{base}}$
is a property of the checkpoint, not of the intervention.  Measured clean spans
are $53.9$ on Qwen3-VL-8B, $19.9$ on Qwen2.5-VL-7B and $28.6$ on gemma-3-12b-it
($128$ pairs each, both families pooled, recomputed from the recorded patch
shards), so an identical absolute logit movement yields a recovery $2.7\times$
larger on Qwen2.5-VL and $1.9\times$ larger on gemma-3.  Two consequences are
carried through the paper.  Recoveries are compared \emph{within} a checkpoint,
never across (the $11$--$29\times$ cross-model row-identity gap in
Appendix~\ref{app:mechanism:binding} is reported with this factor of three
already flagged).  And the $<15\%$ equivalence bound, being absolute, is
a slightly different test on each model: it is easier to satisfy where the span
is large.  What makes the key nulls interpretable is therefore not the bound
alone but the within-run ratio to the equal-size positive control, which runs
from roughly $300\times$ to over $1000\times$ depending on the cell.

\paragraph{Equivalence and multiplicity.}  A null localization requires the
bootstrap CI \emph{upper} bound below the $15\%$ equivalence bound: a one-sided
equivalence criterion fixed before execution, not a post-hoc reading of a
non-significant point estimate.  No power analysis or minimum detectable effect
was fixed in advance.  What the design supports is the precision it achieved, and
in every key arm the CI half-width is below $0.3\%$.  Recomputed from each arm's
own pair-level dispersion, that precision is a minimum detectable effect at
$80\%$ power (two-sided $0.05$) of $0.14\%$ and $0.12\%$ on Qwen3-VL-8B and
$0.29\%$ and $0.22\%$ on Qwen2.5-VL-7B: between $50$ and $125$ times finer than
the $15\%$ bound, and between $100$ and $260$ times finer than the equal-size
value control measured on the same pairs, whose recoveries are $26.05\%$ /
$11.89\%$ and $74.84\%$ / $48.16\%$.  The observed key recoveries
($0.08\%$ / $0.04\%$ and $0.08\%$ / $0.18\%$) sit at or below that detection
floor.  These nulls bound a small effect.  They are not a failure to see a large
one.  Each arm carries one
primary estimand with its own criterion, fixed in advance.  The specificity and control
conditions reported beside it are uncorrected for multiplicity and are
exploratory context for that primary, not a family of independent tests.  Two hard instrument gates accompany every
patch run: the full-interface patch must reproduce the donor margin exactly
(per-sample deviation $<10^{-3}$, in practice $0.0$ in all reported runs),
and clean base/donor margins must be large and opposite in sign (a silent
encoding failure produces a blind model with near-zero margins, a failure
mode that was caught, Appendix~\ref{app:casebook}).

\subsection{Measurement Sites in the Forward Pass}
\label{app:protocols:sites}

\begin{figure}[h]
\centering
\includegraphics[width=\textwidth]{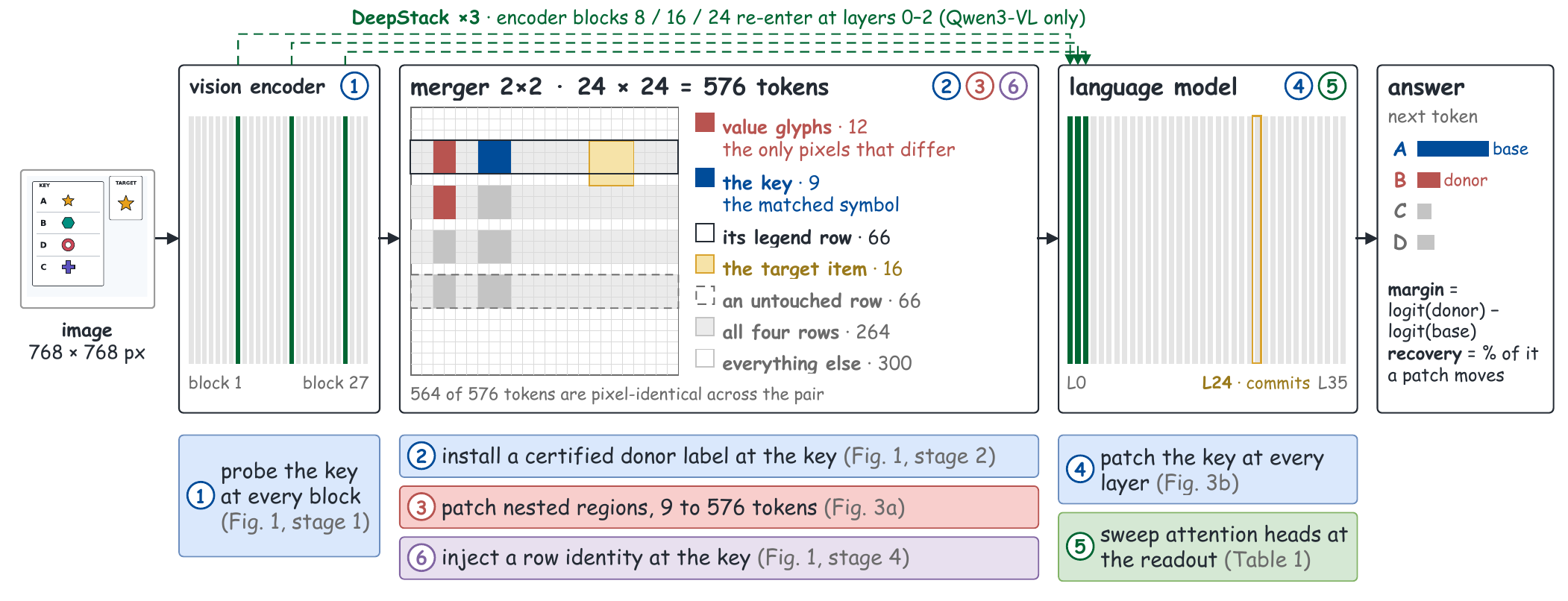}
\caption{Measurement sites in the forward pass of Qwen3-VL-8B: a
$27$-block vision encoder, the $2{\times}2$ merger that leaves $24{\times}24=576$
visual tokens, and a $36$-layer language model that commits by layer $24$.  The
three DeepStack taps make ``the visual interface'' the merger plus three
injection sites.  The merger grid is drawn at the measured geometry, so the
nested regions of Fig.~\ref{fig:where}a are exact ($9$, $66$, $264$, $564$ and
$576$ tokens), and only the $12$ tokens of the two swapped glyphs differ within
a pair.  Each of the six interventions sits under the stage it acts on.  The
answer is read as the margin,
$\mathrm{logit}(\text{donor})-\mathrm{logit}(\text{base})$, and every patch is
reported as the percent of that margin it moves.  Layer indices are Qwen3-VL-8B.
The claim is the ordering, not the index.}
\label{fig:architecture}
\end{figure}

Figure~\ref{fig:architecture} places each intervention of
Secs.~\ref{sec:key}--\ref{sec:control} at the stage of the forward pass it
acts on, with the token regions of Fig.~\ref{fig:where}a drawn at their
measured geometry.

\subsection{Invalid Instruments}
\label{app:protocols:invalid}

A failed capability or manipulation check ends an arm as \emph{invalid}: the
effect is not interpreted in either direction, and the result is never
reported as a negative mechanism finding.  The rule is kept from becoming a
shield in three ways.  The checks reject something (the behavioral screen
rejected four checkpoints and one task size, Appendix~\ref{app:tables:gates}).
Every equivalence claim is valid only beside an equal-size positive control
that does move the answer and, for the key, beside a manipulation check showing
the patch installed decodable donor content.  And each protocol records a
prediction that is scored afterwards, misses included
(Appendix~\ref{app:casebook}).

\subsection{Behavioral Capability Gates}
\label{app:protocols:gates}

The legend-task criterion (per pair type, per family): parse rate $=1.00$ under a strict
single-letter parser, overall accuracy $\ge 0.98$ with pair-clustered CI
lower bound $>0.95$, counterfactual pair consistency $\ge 0.95$ (CI lower
$>0.92$), answer flip rate $\ge 0.98$, dual-prompt consistency $\ge 0.95$,
and every stratum (answers, icons, backgrounds, positions) $\ge 0.95$.
Scaled codebooks use the same structure with per-size criteria fixed in
advance.  The real-chart criterion is the pair-survival rule of
Appendix~\ref{app:stimuli:ecd}, and the answer-control study adds zero-delta drift
($\le 10^{-3}$), delta non-collinearity, and grid-completeness guards.

\subsection{Selection Protocol}
\label{app:protocols:selection}

Discovery and confirmation are separated everywhere.  Committee heads are
ranked on one visual family and scored out-of-family.  Scale and layer windows
for the answer-control injection are selected on a 64-pair calibration split
under a tie-break rule fixed in advance and then confirmed on 192 zero-overlap
held-out pairs.
Row-identity deltas are estimated on stimuli that share no file with the
evaluation manifests.  Probe folds are grouped by pair and hashed before the
first fit.  Where a choice was nonetheless made while looking at evaluation data, it is
disclosed as such (Appendix~\ref{app:casebook}).

\subsection{Cross-Backend Agreement}
\label{app:protocols:backends}

Behavioral gates run on vLLM, and mechanism forwards run on HF Transformers.
After the Idefics3 case ($83.38\%$ item-level agreement between backends,
Appendix~\ref{app:casebook}), agreement $\ge 0.98$ became a precondition for
any scan on a new checkpoint: gemma-3 measured $1.0000$ vertical / $0.9983$
horizontal, and the two Qwen families reproduce vLLM behavior exactly under HF.
The measured values matter more than the threshold, because a nominal
$0.98$ would admit roughly four disagreeing pairs in a 192-pair held-out set, the
same order as some of the effects reported here.  What bounds the exposure is
that the split is confined to the \emph{gate}: every recovery, every layer
sweep, and every flip is a comparison between two runs of the same HF harness
on the same input, with the no-injection baseline recomputed in that harness
rather than imported from the vLLM gate.  A backend disagreement can therefore
make a behavioral gate unrepresentative of the harness the mechanism runs in,
but it cannot manufacture a recovery or a flip.
The real-chart readout sweep (Appendix~\ref{app:ecd}) is this rule biting in
the opposite direction: three pairs that generate correctly under vLLM miss an
exact HF argmax criterion, and the sweep is not read rather than
reinterpreted.

\subsection{Proof of Proposition~\ref{prop:install}}
\label{app:protocols:proof}

\begin{proof}
Under a failed removal nothing at $P$ changed, so $f(\mathcal{R}h)=f(h)$
identically.  Under a genuine removal of an unused property the answer is
likewise unchanged.  The observation is the same in both, so behavior
alone does not separate them.  A check on $\mathcal{R}h$ separates them within
its basis: a probe that still decodes $z$ there exposes the failure, while one
that now fails on
$\mathcal{R}h$ shows only that $z$ is no longer decodable \emph{in that
basis}, which a successful removal and a displacement of $z$ both produce.
For installation the first coordinate is a manipulation check evaluated on
the intervened state itself: $g(\mathcal{I}_v h)=v\neq z(h)$ excludes the
failure $g(\mathcal{I}_v h)=z(h)$, so $\mathcal{I}_v$ took effect in
$g$'s basis, and the second coordinate is a behavioral null
under a demonstrably changed state.
\end{proof}

\subsection{Reproduction}
\label{app:protocols:repro}

Each protocol document records its exact commands, environment, manifest
hashes and output directories.  Outputs are never overwritten (new replications
write to new paths), superseded sets are retained rather than deleted, and
analysis scripts pin their criteria to the recorded
literals under regression tests.  The anonymized supplementary package contains
the stimulus generators, manifests, patch runners, analyzers and the protocol
documents.

\section{The Key: Additional Results}
\label{app:key}
\label{app:mechanism}
\label{app:mechanism:ext10}

This appendix gives the full results behind Sec.~\ref{sec:key}: the
decodability grid and its dating inside the vision encoder, the installation
certificate and its layer-by-layer readback on both Qwen checkpoints, the
install that cannot be overwritten, the nested region ladder, and the read maps
drawn over the image.  Unless a paragraph says otherwise the model is
Qwen3-VL-8B and the stimuli are the value-locus pairs of
Appendix~\ref{app:stimuli:legend}.  Conventions are those of
Appendix~\ref{app:protocols}.

\subsection{Decodability at the Key and the Encoder's Write}
\label{app:key:decode}

\begin{figure}[t]
\centering
\includegraphics[width=\textwidth]{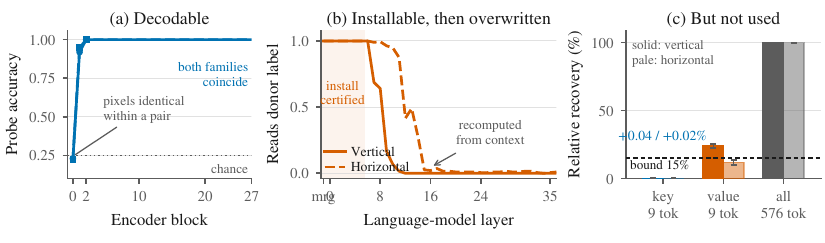}
\caption{The three properties on Qwen3-VL-8B (Fig.~\ref{fig:overview} is the
Qwen2.5-VL-7B version).  \textbf{(a)} A held-out probe reads the bound label
from the key at $1.000$ against chance $0.25$.  At the encoder's input it is at
chance, dating the write to encoder blocks 1--2.  \textbf{(b)} With a donor's
value patched in, an independent same-pass probe reads the donor's label at
$1.000$ through layer $5$ and the \emph{base} label again by mid-stack.
\textbf{(c)} The answer does not follow: recovery at the key is
$+0.04\%/+0.02\%$ against $23.8\%/12.0\%$ for an equal-size patch on the value
glyph.  Dashed line: the $15\%$ equivalence bound.  Confirmation split,
$n{=}192$ per family.}
\label{fig:teaser}
\end{figure}

A linear probe trained on held-out pairs reads the bound letter from the key's
$9$ merger tokens at $1.000$ in both families, against a max-statistic
permutation null (p95 $= 0.288$).  The earlier inference from the base/donor
cosine of $0.999$ (relative $L_2$ $0.045$) that the key ``does not encode'' its
label was wrong, and an offset-translated decodability map shows why the two
families' shifted controls had disagreed: decodability is carried along the
matched legend row or column and the letter stripe, not by local ink, so a
shifted control lands inside that band in one layout and outside it in the
other.

\textbf{Dating.}  Probing the same positions at increasing encoder depth
(Table~\ref{tab:ext10}, left): at the encoder's input (patch embedding plus
position, the only interface containing solely the token's own pixels), the
probe sits at chance ($0.230$ / $0.226$, a structural zero, since the key's
pixels are identical within a pair in all $576$ pairs).  After one attention
block it reads $0.919$ / $0.947$, and after two, $1.000$.  The bound letter is
written into the key by encoder blocks 1--2, before the language model exists,
carried by a displacement of about $2\%$ in relative $L_2$ that a cosine audit
cannot see.

\begin{table}[!ht]
\centering
\caption{Left: decodability of the bound letter at the key across encoder
depth (the write happens in blocks 1--2, and depth 0 is a structural zero because
the key's pixels are identical within a pair).  Right: the manipulation
check.  After the key patch, an out-of-sample probe reads the installed donor
value at ceiling while behavior never moves.}
\label{tab:ext10}
\small
\begin{tabular}{@{}lccc@{}}
\toprule
Encoder depth & Vert.\ & Horiz.\ & rel.\ $L_2$ (vert.) \\
\midrule
0 (patch embed + pos.) & $0.230$ & $0.226$ & $0.0000000$ \\
1 & $0.919$ & $0.947$ & $0.001094$ \\
2 & $1.000$ & $1.000$ & $0.004439$ \\
3--27 & $1.000$ & $1.000$ & $0.006$--$0.023$ \\
\bottomrule
\end{tabular}
\hspace{1em}
\begin{tabular}{@{}lcc@{}}
\toprule
Interface & patched $\to$ donor & patched $\to$ base \\
\midrule
merger & $1.000$ & $0.000$ \\
embed / L0--L5 & $1.000$ & $0.000$ \\
L8 & $0.167$ (v) / $0.964$ (h) & $0.833$ / $0.036$ \\
L12 & $0.000$ (v) / $0.490$ (h) & $1.000$ / $0.510$ \\
L16--L35 & $0.000$--$0.036$ & $0.958$--$1.000$ \\
\bottomrule
\end{tabular}
\end{table}

\subsection{Installation Certificate and Overwrite}
\label{app:key:certificate}

\textbf{Manipulation check.}  Running the key patch and reading the patched
representation with an out-of-sample probe in the same forward pass, the
installed donor value decodes at $1.000$ (base at $0.000$) at the merger and
through layer $5$ (Table~\ref{tab:ext10}, right): the patch demonstrably
installs the value.

\textbf{Behavior and overwrite.}  In the same forward passes the patched answer
is the base letter in $192/192$ pairs in both families (mean donor-minus-base
logit margin $-26.96$ / $-26.83$), and by layers 8--16 the probe reads the
\emph{base} letter again from the same positions (crossover at L8 vertical, L12
horizontal).  The installed value is not merely ignored but recomputed from
context by mid-stack.  The supported sentence is: the key's tokens carry the
bound value at ceiling, the value can be installed by intervention and verified
as installed, and the model overwrites it rather than reading it.

\textbf{Replication on Qwen2.5-VL-7B.}  The same probe recipe (standardize,
PCA-256, standardize, $C = 0.1$) and analyzer were carried over unchanged to the
checkpoint whose emitted answer Sec.~\ref{sec:control} controls, and the
certified cut is the one that produced that checkpoint's null (the full
matched-symbol region).  Two structural differences were declared before
execution.  First, there is no DeepStack, so the visual interface is the merger alone and the
interface axis is $30$ rather than $38$.  Second, a $28.44$-px cell does not
align to the layout, so the region holds $20$ or $25$ tokens depending on the
matched row's sub-cell phase (mean pooling is unaffected, and the per-token axis is
undefined and was not written).  The extraction anchor is this checkpoint's own
base/donor merger cosine, $0.9929$ / $0.9960$, inside the $[0.9869, 0.9981]$ /
$[0.9903, 0.9986]$ bands measured on its own records.  On $192$ held-out pairs
per family, with the probe trained on $384$ disjoint pairs, the bound letter
decodes at $1.000$ at the merger (chance $0.25$).  After the patch the installed
donor value decodes at $1.000$ and the base value at $0.000$ there.  The answer
is the base letter in $192/192$ pairs in both families (margin $-9.57$ /
$-9.91$), with clean base and donor accuracy both $1.000$, and the readback
crosses back to the base letter at layer $10$ and layer $5$ of $28$, reading
base at ceiling from layer $13$ on.  The behavioral null on these $192$ pairs,
measured in the same forward passes, is $-0.10\%$ / $+0.01\%$ for the
full-region cut and $-0.07\%$ / $-0.07\%$ for the equal-size cut, beside the
$+0.05\%$ / $-0.04\%$ reported on the $64$ calibration pairs
(Table~\ref{tab:interventions}).  The two pair sets are kept separate.  The
overwrite is therefore not a property of Qwen3-VL's re-injection pathway, which
this checkpoint does not have.

\subsection{An Install That Cannot Be Overwritten}
\label{app:key:persistent}

A value installed once and recomputed by mid-stack leaves open that the model
would read one that survived.  Table~\ref{tab:persistent} measures this inside
the row-identity instrument of Sec.~\ref{sec:control}: the moved activations
are re-imposed at \emph{every} layer and the rest of the legend is held to a
clean forward at every layer, so the recomputation cannot erase them.  The
key's row still transfers nothing and flips nothing on either checkpoint, while
the value's row and the row-identity write move the same answers in the same
forwards.  Two representational swaps on Qwen3-VL-8B, added as diagnostics,
show those tokens are read as content: exchanging what the two symbols
\emph{are} moves the answer $11\times$ and $6\times$ further than importing a
counterfactual in which only their labels differ.

\begin{table}[!ht]
\centering
\caption{The patch when it cannot be overwritten ($192$ held-out pairs per
family per model).  Every row is measured inside one instrument: the moved
activations are re-imposed at every layer and the rest of the legend is held to
a clean forward at every layer.  Read within a model: the two checkpoints'
margin spans differ by $2.7\times$ (Appendix~\ref{app:protocols:estimand}).
The two representational swaps were not run on Qwen2.5-VL-7B.  Recovery rows
are in percent of the margin, and ``pairs flipped'' rows are percent of pairs.}
\label{tab:persistent}
\footnotesize
\setlength{\tabcolsep}{2.5pt}
\begin{tabular}{@{}lrrrr@{}}
\toprule
& \multicolumn{2}{c}{Qwen3-VL-8B} & \multicolumn{2}{c}{Qwen2.5-VL-7B} \\
\cmidrule(lr){2-3}\cmidrule(lr){4-5}
Condition & Vertical & Horizontal & Vertical & Horizontal \\
\midrule
donor activations at the key's row & $0.20$ & $0.09$ & $1.60$ & $0.42$ \\
\quad $95\%$ CI & $[.11, .28]$ & $[.03, .16]$ & $[1.25, 1.98]$ & $[.27, .58]$ \\
\quad pairs flipped to donor & $0.0$ & $0.0$ & $0.0$ & $0.0$ \\
donor activations at the value's row & $8.44$ & $6.27$ & $36.77$ & $7.55$ \\
\quad pairs flipped to donor & $0.5$ & $0.0$ & $25.0$ & $0.0$ \\
norm-matched random at the key & $0.10$ & $0.15$ & $1.24$ & $1.65$ \\
row identity written at the key (Table~\ref{tab:qwen25binding}) & $2.98$ & $1.84$ & $34.09$ & $54.04$ \\
\midrule
exchange the two symbols & $2.16$ & $0.51$ & -- & -- \\
\quad $95\%$ CI & $[1.76, 2.61]$ & $[.40, .63]$ & & \\
exchange the two labels & $1.43$ & $1.20$ & -- & -- \\
\bottomrule
\end{tabular}
\end{table}

\subsection{Region Completeness: The Carrier Is the Legend Strip}
\label{app:mechanism:band}

The decodability map shows the bound label readable along the whole matched
legend row, so ``the label spilled past the nine tokens we patch'' is a
hypothesis with geometry behind it.  A nested ladder of regions, each a strict
superset of the last, tests it on the unchanged manifests.  The pixel audit
established that the two swapped glyphs carry $100.00\%$ of the base-versus-donor
pixel difference in every pair, so the image partitions exactly into a
pixel-changed side ($12$ tokens) and a pixel-identical side ($564$), and since
patching all $576$ recovers exactly $100\%$ per sample, the ladder decomposes
that ceiling rather than sampling it.  Each of the four legend entries occupies
exactly three merger lines, so removing the two-line letter stripe leaves every
entry's row at exactly $66$ tokens with no equalization padding.  On the
discovery split the pipeline reproduces the published key null
($+0.08\%\,[-0.02,+0.18]$ and $+0.04\%\,[-0.05,+0.12]$) and the equal-size
letter control ($26.05\%$ and $11.89\%$) to the last printed digit.
Table~\ref{tab:band} is the confirmation split, plotted in
Fig.~\ref{fig:where}a.

\begin{table}[!ht]
\caption{Nested region ladder, confirmation split ($n{=}192$ per family,
Qwen3-VL-8B).  Relative recovery, in \%, at the visual interface
(merger plus all three DeepStack taps).  Every region listed is
pixel-identical between base and donor, asserted per pair, except the last two
rows.  The four legend rows are exactly equal in size by construction.
Regions may not be summed: patching the four rows together gives far more than
their sum.}
\label{tab:band}
\centering
\small
\begin{tabular}{@{}lrrr@{}}
\toprule
Region & tokens & vertical (\%) & horizontal (\%) \\
\midrule
the key (matched symbol) & 9 & $+0.04$ $[-0.02, +0.10]$ & $+0.02$ $[-0.04, +0.09]$ \\
matched entry's row & 66 & $+16.04$ $[+14.83, +17.29]$ & $+18.39$ $[+16.15, +20.79]$ \\
\quad same, minus the queried item & 54--66 & $+16.04$ & $+18.37$ \\
distractor entry's row & 66 & $+3.30$ $[+2.82, +3.78]$ & $+5.80$ $[+4.69, +7.05]$ \\
untouched entry's row (1) & 66 & $+0.03$ $[-0.04, +0.09]$ & $-0.01$ $[-0.09, +0.07]$ \\
untouched entry's row (2) & 66 & $+0.05$ $[-0.02, +0.12]$ & $+0.04$ $[-0.04, +0.12]$ \\
all four legend rows & 264 & $+58.60$ $[+54.75, +62.39]$ & $+50.93$ $[+46.52, +55.28]$ \\
all non-legend positions & 300 & $+0.50$ $[+0.26, +0.73]$ & $+1.22$ $[+0.80, +1.69]$ \\
all pixel-identical tokens & 564 & $+76.92$ $[+74.12, +79.57]$ & $+61.04$ $[+56.62, +65.47]$ \\
\midrule
the two swapped glyphs & 12 & $+22.14$ $[+19.60, +24.78]$ & $+35.40$ $[+31.23, +39.71]$ \\
full interface & 576 & $+100.00$ (exact) & $+100.00$ (exact) \\
\bottomrule
\end{tabular}
\end{table}

Three readings follow.  The key null is not a coverage artifact: the interface
is live at $12$, $66$, $264$, $564$ and $576$ tokens, and the key's own nine are
the one region on which it is not, inside the row that recovers most.  The
carrier is entry-specific: the primary contrast, matched row minus distractor
row, is $+12.74\%\,[+11.43,+14.07]$ and $+12.58\%\,[+9.95,+15.27]$, and the two
rows belonging to entries the counterfactual never touched recover nothing at
CI half-widths of $0.08\%$.  The carrier is the legend strip: $264$ of $576$
tokens hold $76$--$83\%$ of what the entire pixel-identical side holds, while
every chart item and every patch of canvas together hold $0.5$--$1.2\%$.  One
fact bounds how the table may be read: patching the four rows together yields
$59\%$ where they sum to $20\%$, so the model resists partial installs of the
mapping far more than a linear account predicts.  No mechanism is claimed for
that.  Reverse damage tracks every non-null rung in both directions
($+16.74\%$ and $+21.53\%$ at the matched row, $+3.65\%$ and $+7.65\%$ at the
distractor's) and neither direction at the key ($-0.02\%$, $-0.00\%$).  The
full interface is exact to $0$ on every pair, and pixel-difference shares are
exactly $0$ on every pixel-identical region.

\subsection{The Rows Enter at the Merger, and the Key Is a Shape Key}
\label{app:mechanism:study07}

Patching only the $32$ merger tokens of the two exchanged legend rows recovers
$57.1\%$ $[50.9, 63.4]$ / $49.3\%$ $[42.0, 56.9]$ in the two families with
reverse damage and six flat equal-size controls, while the individual DeepStack
taps are near zero: the earliest sufficient single interface is the final
vision merger.  This is also where the task's scope was set.  The first confirmation family
missed the behavioral criterion (accuracy $0.7135$), and the per-prompt
decomposition showed why: on the same images an abstract prompt (``use the legend'') scores $0.4271$ while the
operation-specified prompt (``find the identical symbol and read that row's
letter'') scores $1.0000$.  Token-length-matched generic/explicit prompt pairs
both score $1.0000$ with a paired gain of exactly zero, so the gap is not
instruction length, and the claim is scoped to operation-specified retrieval,
revalidated on a third independent family ($480$ new pairs, horizontal layout,
new icons, fonts and backgrounds: $1{,}920/1{,}920$ correct).

The key is a shape key.  A difficulty ladder that holds token geometry
byte-identical while varying icon discriminability finds that removing the
color shortcut entirely costs nothing (accuracy $1.0000$), near-identical
shapes at full size cost under one point, and only spatial scale breaks the
model ($22$-px icons: accuracy $0.9275$).  Those failures are upstream of the
mechanism and are not analyzed further.

\subsection{The Query Symbol Contributes but Does Not Suffice}
\label{app:key:query}

The complementary pair holds the legend pixel-identical and changes only the
target icon, so the model must re-run the match.  Transplanting the query
symbol's merger tokens with the legend fixed is directional, specific and
merger-localized (significantly above every control including equal-size
cross and shifted patches, with reverse damage) but moves the decision only
$46.2\%$ $[39.9, 52.6]$ / $34.9\%$ $[28.7, 41.4]$ of the way, below the $50\%$
sufficiency criterion, and symbol-specific tracking is $0.391$ / $0.297$
against a $0.90$ criterion.  Supplementary controls are mixed (the non-member
null passes vertically and fails horizontally at $0.078$).  The query's tokens
carry a real contribution, but they are not a self-sufficient transplantable key,
and no sufficiency claim is made.

\subsection{Read Maps on the Image}
\label{app:mechanism:maps}

\begin{figure}[t]
\centering
\includegraphics[width=\textwidth]{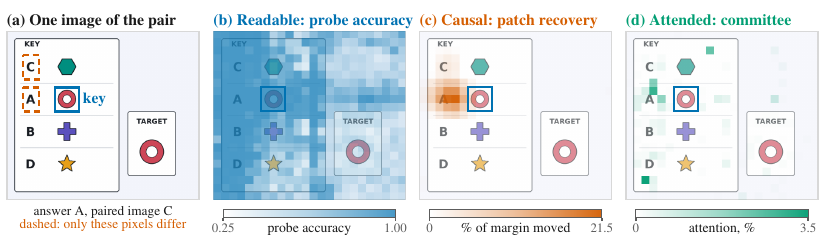}
\caption{Read maps of one image with their scales (Qwen3-VL-8B, the maps of
Fig.~\ref{fig:flow}, bottom).  \textbf{(a)} One image of a pair.
\textbf{(b)} Accuracy of a linear probe for the key's label at each token,
over the $144$ pairs with this legend layout (chance $0.25$).  \textbf{(c)}
Percent of the answer margin moved by a $3{\times}3$ patch from the paired
image, this image.  \textbf{(d)} Attention from the readout position, averaged
over the eight committee heads, this image.}
\label{fig:maps-image}
\end{figure}

The bottom row of Fig.~\ref{fig:flow} draws three measurements over one
image, at every token of its $24{\times}24$ grid.  Figure~\ref{fig:maps-image} is
the same row with its scales, and Fig.~\ref{fig:maps} the population version.
All are on Qwen3-VL-8B.  The probe map is the single-token probe of
Appendix~\ref{app:key:decode} restricted to the pairs whose matched symbol sits
at the same grid cell as the shown image's ($144$ pairs of $576$, with the same folds by
pair, PCA, penalty and bootstrap), so every token is the same offset for every
pair and all $576$ tokens are scored with the same $n$.  On the shown image the
label reads at $1.00$ along its legend row and down the whole letter stripe,
including blank canvas above and below the legend panel, at $0.84$ on the other
symbols, and at $0.51$ on the target.  The other two maps are the shown
image's own, from re-runs of existing measurements per token on the $64$ pairs
of the value-locus set.  For attention, the forward pass of the audit
(Appendix~\ref{app:mechanism:stage6}) is repeated and the readout-position
attention of the eight committee heads is kept per visual token instead of
being summed by region.  The region sums of the saved maps reproduce the
audit's stored values exactly (maximum absolute difference $0$ over $64$ pairs,
eight heads and four regions).  For the patch map, the key patch of
Appendix~\ref{app:mechanism:band} (merger tokens and the three DeepStack
taps, donor into base) is applied to every $3{\times}3$ window of the grid at
stride one ($484$ windows per pair), and each token is assigned the mean
recovery of the windows that cover it.  The key's own region recovers $0.08\%$
in the same passes, and the most effective window $32.2\%$ on average.  The
maps add no claim: they are the per-token form of the region ladder of
Fig.~\ref{fig:where}a and of Table~\ref{tab:attention}.

The population version (Fig.~\ref{fig:maps}) averages the same three
measurements over pairs in the frame whose origin is each pair's matched
symbol, and reports only offsets that are in bounds for every pair, so that
each cell has the same $n$: the offset map of
Appendix~\ref{app:key:decode} ($576$ pairs) and the means of the $64$
patch and attention maps.

\begin{figure}[t]
\centering
\includegraphics[width=\textwidth]{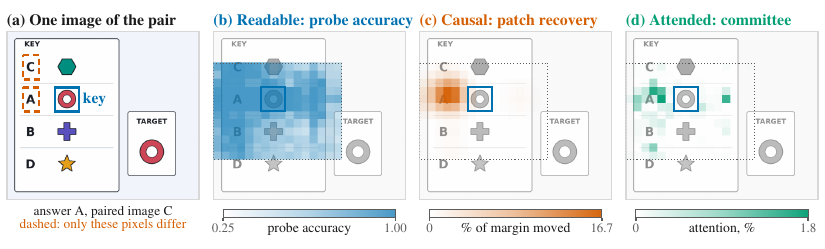}
\caption{Read maps, population version (Qwen3-VL-8B, with means over pairs aligned
on the matched symbol, drawn over one stimulus and shown where every pair is
in bounds, dotted).  \textbf{(a)} One image of a pair.  \textbf{(b)} Accuracy of a
linear probe for the key's label at each token offset ($576$ pairs, chance
$0.25$).  \textbf{(c)} Percent of the answer margin moved by a $3{\times}3$
patch from the paired image ($64$ pairs).  \textbf{(d)} Attention from the
readout position, averaged over the eight committee heads ($64$ pairs).}
\label{fig:maps}
\end{figure}

\begin{figure}[t]
\centering
\includegraphics[width=\textwidth]{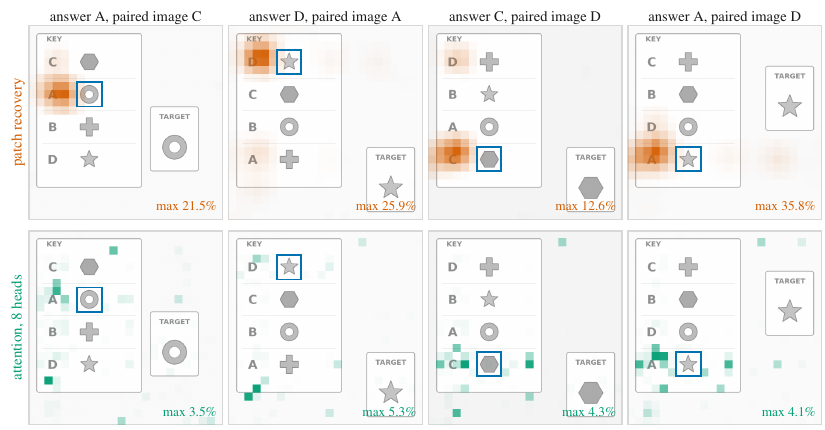}
\caption{Single pairs behind Fig.~\ref{fig:maps}c--d (Qwen3-VL-8B, the first
four pairs of the evaluation set).  Top: percent of the answer margin moved by
each $3{\times}3$ patch.  Bottom: attention of the eight committee heads from the
readout position.  The key is outlined in blue.}
\label{fig:maps-pairs}
\end{figure}

Single pairs look like the mean for the patch and differ from it for attention
(Fig.~\ref{fig:maps-pairs}).  The most effective window overlaps the target's own
glyph in $64$ of $64$ pairs.  The best window that touches neither swapped glyph
averages $7.8\%$, inside the matched legend row of Fig.~\ref{fig:where}a.  Attention exceeds an equal-size non-answer letter
in every pair (Appendix~\ref{app:mechanism:stage6}), but the single hottest
token of the committee is on the glyph in only $6$ of $64$: the heads also
place mass on a few blank cells at the foot of the legend's letter stripe and
on one corner token that the other $568$ heads share (on the shown image, the
foot of the column takes $3.5\%$ and the glyph's hottest token $3.0\%$).  These
sit at fixed image positions, so they wash out in the symbol-centered mean while the glyph, at a
fixed offset from the symbol, does not.

\begin{figure}[t]
\centering
\includegraphics[width=\textwidth]{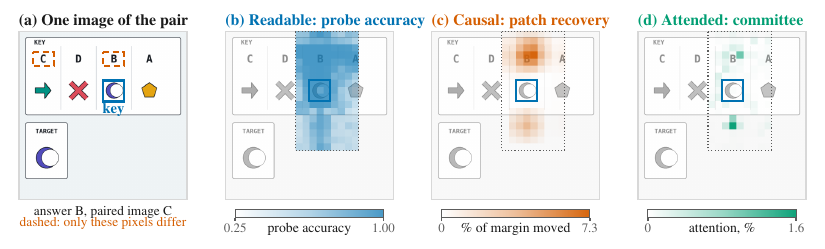}
\caption{Read maps in the horizontal layout (Qwen3-VL-8B, with panels and
conventions as in Fig.~\ref{fig:maps}).  The key's column position varies over
pairs, so the offsets in bounds for every pair form a narrower window.  The
glyph above the key and blank canvas below it are both readable, causal and
attended, while the key's own tokens are readable only.}
\label{fig:maps-horizontal}
\end{figure}

\textbf{Horizontal layout.}  The same maps in the horizontal layout
(Fig.~\ref{fig:maps-horizontal}) put the glyph first again and add a second
site: blank canvas five tokens below the key, under the legend panel, where the
label is also decodable ($0.89$), a patch moves the answer, and the committee
places its largest mean attention in the window ($1.6\%$, against $1.1\%$ at the glyph's
hottest token).  The key's own region recovers $0.04\%$ and the most effective
window $19.7\%$ on average.  That window overlaps the target's own glyph in
$30$ of $64$ pairs, the other swapped glyph in $15$ and neither in $19$, and
the committee's single hottest token is never on the glyph.  The region
contrasts of Table~\ref{tab:attention} are sums over these maps and are
unchanged.

\begin{figure}[t]
\centering
\includegraphics[width=\textwidth]{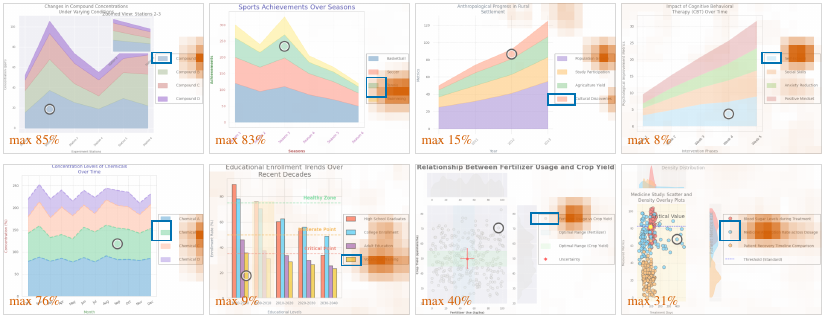}
\caption{Patch maps on real charts (Qwen3-VL-8B, the first eight pairs of the
real-chart pilot pool): percent of the answer margin moved by each $3{\times}3$ patch
from the paired image, in which two legend labels are exchanged.  The target's
swatch is outlined in blue and the queried data point is circled.}
\label{fig:maps-ecd}
\end{figure}

\textbf{Real charts.}  The same sliding patch was run on the first $24$ pairs
of the real-chart pilot pool (Appendix~\ref{app:stimuli:ecd}, with $24{\times}18$ tokens and
$352$ windows per pair), all answered correctly in both images.  The most
effective window overlaps a swapped legend label in $24$ of $24$ pairs and the
target's own label in $22$.  Patching the target's full label region recovers
$77.8\%$ of the margin on average, and its swatch $0.02\%$
(Fig.~\ref{fig:maps-ecd}).  The full-region patch is larger than the
equal-size control of Table~\ref{tab:ecdfull}, so the two recoveries are not
the same quantity.  Committee attention is not drawn for real charts: the
committee was identified on the legend task, the real-chart prompt carries its
options as text, and these heads place $7\%$ of their mass on the image there.

\subsection{A Learned Subspace at the Key Transports Nothing}
\label{app:key:subspace}

The null of Sec.~\ref{sec:key} replaces every dimension of the key.  A
low-rank subspace could in principle carry the label while the remaining
dimensions cancel it, so a null at full rank does not imply a null at lower
rank.  This section searches for such a subspace directly, on Qwen2.5-VL-7B
and both layouts, with a distributed interchange intervention
\citep{geiger2024finding}.  An orthonormal basis $B\in\mathbb{R}^{d\times r}$
($d=3584$) is trained so that
$h'_p = h_p + BB^{\top}\bigl(h^{\mathrm{donor}}_p - h_p\bigr)$, applied once at
every token $p$ of the matched symbol's full region ($20$ or $25$ tokens) in
the residual stream entering language-model layer $\ell$, makes the base run
answer with the donor's letter.  The objective is the cross-entropy of the
four-way answer softmax toward the donor letter (Adam, learning rate
$10^{-3}$, batch $4$, at most $20$ epochs, early stopping on validation
interchange accuracy and then validation loss, patience $4$).  The basis $B$ is fit on
$320$ pairs and selected on $64$, and every number below is on the $192$
held-out pairs of Table~\ref{tab:interventions}, which are never read during
training.  Ranks $r\in\{1,4,16,64,256,1024\}$ (vertical) and $\{4,64,1024\}$
(horizontal) are searched at $\ell\in\{0,6,10\}$.  The rank $r=d$, where $BB^{\top}=I$
and the intervention is the full patch, is evaluated untrained at
$\ell\in\{0,3,6,10,14\}$ as an anchor.  \emph{Interchange accuracy} is the
share of held-out pairs whose answer becomes the donor's letter.  The clean
base answer is the base letter on every pair, so it is a flip rate.  The
criteria were fixed in advance.  A transferable subspace is found at a cell
$(\ell,r)$ with $r<d$ if interchange accuracy reaches $50\%$ and the recovery
CI lower bound exceeds $15\%$ while the label-shuffled control at that cell
stays below $30\%$.  The null is general within this class if no key cell
reaches $30\%$ interchange accuracy or a recovery CI upper bound above $15\%$,
provided the same search at the value glyph reaches $50\%$ at some $r\le64$.

\textbf{No key subspace moves the answer, while the same search at the value moves
almost every one.}  Table~\ref{tab:subspace} gives every cell.  At the key
the largest interchange accuracy is $1.0\%$ (two pairs of $192$, at $\ell=10$,
$r=64$, on both layouts) and the largest recovery CI upper bounds are $5.2\%$
and $6.8\%$.  The label-shuffled control, trained with the donor letters
permuted across pairs so that the subspace can learn only a pair-independent
bias, reaches the same levels ($3.3\%$ and $2.7\%$ recovery at that cell, and
on the horizontal layout a higher interchange accuracy, $2.1\%$, than the real
arm), so the one to five percent the search buys carries no label.  The same
pipeline at the value glyph reaches interchange accuracy $100\%$ and $99.0\%$
at rank $64$ with recovery $86.3\%$ and $78.4\%$, above the full-rank patch
($73.7\%$ and $50.2\%$): the search finds a transferable label subspace where
one exists, and finds a rank-$64$ one that beats replacing all $3{,}584$
dimensions, because the full patch carries donor components that partly
cancel.  At the key it finds none.

\begin{table}[!ht]
\centering
\caption{Learned-subspace interchange at the key on Qwen2.5-VL-7B, $192$
held-out pairs per layout.  Flips: interchange accuracy (\%).  Recovery (\%)
with pair-clustered $95\%$ CIs.  Dash: not run.  Rows with $r=d=3584$ are the
untrained full patch, and rank $0$ is the identity check.}
\label{tab:subspace}
\scriptsize
\setlength{\tabcolsep}{3pt}
\begin{tabular}{@{}llrrlrl@{}}
\toprule
& & & \multicolumn{2}{c}{Vertical} & \multicolumn{2}{c}{Horizontal} \\
\cmidrule(lr){4-5} \cmidrule(lr){6-7}
Site & $\ell$ & $r$ & Flips & Recovery [CI] & Flips & Recovery [CI] \\
\midrule
key, identity & 0 & 0 & $0.0$ & $0.00$ $[0.00, 0.00]$ & $0.0$ & $0.00$ $[0.00, 0.00]$ \\
\addlinespace[2pt]
key, learned & 0 & 1 & $0.0$ & $0.14$ $[0.05, 0.24]$ & -- & -- \\
key, learned & 0 & 4 & $0.0$ & $0.42$ $[0.28, 0.56]$ & $0.0$ & $0.27$ $[0.07, 0.50]$ \\
key, learned & 0 & 16 & $0.0$ & $0.72$ $[0.52, 0.93]$ & -- & -- \\
key, learned & 0 & 64 & $0.0$ & $1.07$ $[0.85, 1.31]$ & $0.0$ & $0.80$ $[0.39, 1.30]$ \\
key, learned & 0 & 256 & $0.0$ & $1.31$ $[1.05, 1.57]$ & -- & -- \\
key, learned & 0 & 1024 & $0.0$ & $1.02$ $[0.76, 1.29]$ & $0.0$ & $0.63$ $[0.45, 0.81]$ \\
key, full patch & 0 & $d$ & $0.0$ & $-0.10$ $[-0.22, 0.02]$ & $0.0$ & $0.01$ $[-0.08, 0.09]$ \\
key, full patch & 3 & $d$ & $0.0$ & $-0.07$ $[-0.20, 0.05]$ & $0.0$ & $0.02$ $[-0.07, 0.10]$ \\
\addlinespace[2pt]
key, learned & 6 & 4 & $0.0$ & $0.52$ $[0.33, 0.72]$ & $0.0$ & $1.61$ $[0.49, 2.98]$ \\
key, learned & 6 & 64 & $0.0$ & $1.82$ $[1.42, 2.26]$ & $0.0$ & $2.24$ $[1.14, 3.59]$ \\
key, learned & 6 & 1024 & $0.0$ & $2.58$ $[2.13, 3.06]$ & $0.0$ & $1.70$ $[1.23, 2.20]$ \\
key, full patch & 6 & $d$ & $0.0$ & $-0.04$ $[-0.16, 0.08]$ & $0.0$ & $0.03$ $[-0.07, 0.12]$ \\
\addlinespace[2pt]
key, learned & 10 & 4 & $0.0$ & $0.68$ $[0.51, 0.86]$ & $0.5$ & $2.68$ $[1.23, 4.37]$ \\
key, learned & 10 & 64 & $1.0$ & $3.59$ $[2.31, 5.16]$ & $1.0$ & $4.66$ $[2.78, 6.79]$ \\
key, learned & 10 & 1024 & $0.0$ & $3.38$ $[2.77, 4.04]$ & $0.0$ & $2.00$ $[1.52, 2.53]$ \\
key, full patch & 10 & $d$ & $0.0$ & $-0.06$ $[-0.18, 0.05]$ & $0.0$ & $0.01$ $[-0.07, 0.10]$ \\
key, full patch & 14 & $d$ & $0.0$ & $0.79$ $[0.49, 1.11]$ & $0.0$ & $0.52$ $[0.37, 0.67]$ \\
\addlinespace[2pt]
key, equal size, learned & 0 & 64 & $0.0$ & $0.69$ $[0.50, 0.90]$ & -- & -- \\
key, equal size, full patch & 0 & $d$ & $0.0$ & $-0.07$ $[-0.17, 0.03]$ & $0.0$ & $-0.07$ $[-0.15, 0.02]$ \\
\addlinespace[2pt]
key, label-shuffled & 0 & 64 & $0.0$ & $0.91$ $[0.62, 1.20]$ & $0.0$ & $0.49$ $[0.24, 0.79]$ \\
key, label-shuffled & 6 & 1024 & $0.0$ & $2.33$ $[1.85, 2.84]$ & $0.0$ & $0.83$ $[0.59, 1.09]$ \\
key, label-shuffled & 10 & 64 & $1.0$ & $3.32$ $[2.01, 4.87]$ & $2.1$ & $2.74$ $[1.35, 4.51]$ \\
\addlinespace[2pt]
value, learned & 0 & 64 & $100.0$ & $86.28$ $[84.56, 88.07]$ & $99.0$ & $78.41$ $[76.77, 80.03]$ \\
value, full patch & 0 & $d$ & $94.8$ & $73.69$ $[72.02, 75.34]$ & $50.5$ & $50.24$ $[48.20, 52.26]$ \\
value, full patch & 3 & $d$ & $94.8$ & $72.96$ $[71.29, 74.59]$ & $38.5$ & $45.49$ $[43.41, 47.55]$ \\
value, full patch & 6 & $d$ & $79.2$ & $64.28$ $[62.42, 66.11]$ & $7.8$ & $30.81$ $[29.12, 32.57]$ \\
value, full patch & 10 & $d$ & $52.6$ & $53.48$ $[51.24, 55.76]$ & $2.1$ & $22.81$ $[21.38, 24.31]$ \\
value, full patch & 14 & $d$ & $38.0$ & $45.36$ $[43.33, 47.41]$ & $0.5$ & $19.65$ $[18.42, 21.00]$ \\
\bottomrule
\end{tabular}
\end{table}

\textbf{Decodability and use separate inside one basis.}  The paper's probe
recipe (standardization, PCA, standardization, multinomial logistic regression
with $C=0.1$), trained on the base and donor images of the $384$ training
pairs and tested on those of the held-out $192$, reads the bound letter from
the projection $B^{\top}h$ onto the learned key subspace at $1.000$ (vertical)
and $0.943$ (horizontal) at rank $64$, against chance $0.25$
(Table~\ref{tab:subspace-probe}).  Installing the donor's component of that
same subspace moves the answer on at most two pairs.  The objection that the
certificate holds only in the probe's basis is answered in the basis the
search chose.  The shuffled arm's basis reads the letter as well ($1.000$ and
$0.930$), so a high probe accuracy is generic to low-rank projections of this
representation and is not evidence that the search recovered the probe's
subspace.

\begin{table}[!ht]
\centering
\caption{Accuracy of the paper's linear probe for the key's label on the
projection $B^{\top}h$ of each learned key subspace ($192$ held-out pairs,
both images, chance $0.25$).  On the full state $h$ the same probe reads
$1.0000$ in every cell.  Dash: not run.}
\label{tab:subspace-probe}
\small
\begin{tabular}{@{}rrllll@{}}
\toprule
& & \multicolumn{2}{c}{Learned} & \multicolumn{2}{c}{Label-shuffled} \\
\cmidrule(lr){3-4} \cmidrule(lr){5-6}
$\ell$ & $r$ & Vertical & Horizontal & Vertical & Horizontal \\
\midrule
0 & 1 & $0.3203$ & -- & -- & -- \\
0 & 4 & $0.6745$ & $0.2865$ & -- & -- \\
0 & 16 & $0.9948$ & -- & -- & -- \\
0 & 64 & $1.0000$ & $0.9427$ & $1.0000$ & $0.9297$ \\
0 & 256 & $1.0000$ & -- & -- & -- \\
0 & 1024 & $1.0000$ & $1.0000$ & -- & -- \\
6 & 4 & $0.6667$ & $0.3411$ & -- & -- \\
6 & 64 & $1.0000$ & $0.9870$ & -- & -- \\
6 & 1024 & $1.0000$ & $1.0000$ & $1.0000$ & $1.0000$ \\
10 & 4 & $0.5182$ & $0.2917$ & -- & -- \\
10 & 64 & $1.0000$ & $0.9479$ & $1.0000$ & $0.9427$ \\
10 & 1024 & $1.0000$ & $1.0000$ & -- & -- \\
\bottomrule
\end{tabular}
\end{table}

The equal-size key subspace at $\ell=0$, $r=64$ reads $1.0000$ (vertical), and
the value subspace at the same cell $1.0000$ and $0.9349$.

\textbf{Instrument.}  The rank-$0$ intervention reproduces the clean logits
bitwise.  The untrained $r=d$ cell at $\ell=0$ is the certified full patch of
Sec.~\ref{sec:key} on the same $192$ pairs and reproduces its recovery to six
decimals ($-0.001039$ and $+0.000087$, and for the equal-size key $-0.000735$ and
$-0.000656$).  The $r=d$ cells at the value glyph ($73.7\%$, $50.2\%$) and at
the key at $\ell=14$ ($0.79\%$, $0.52\%$) match the $64$-pair calibration
values (respectively $74.8\%$ and $48.2\%$, and $0.91\%$ and $0.39\%$) in sign and size on a separate
denominator.  Base and donor have bitwise-equal token ids and the same
$27{\times}27$ grid, region masks are derived per pair, and the key's pixels
are identical within every one of the $576$ pairs while the value's differ.
Two deviations were written before any result.  Early stopping on validation
interchange accuracy alone with patience $2$ would have stopped the key arms,
whose validation accuracy is zero by expectation, at epoch $3$ with an
untrained $B$.  The selection rule became interchange accuracy and then loss,
with patience $4$, which favors finding a subspace.  The final evaluation
runs at batch $1$ so that the identity check is bitwise (at batch $4$ the bf16
reduction order moved single logits by up to $0.5$ while the margin moved
$0.0003$).  Key arms train for $6$--$20$ epochs with four-way training
accuracy at zero throughout, while the value arm reaches $0.906$ training accuracy
in its first epoch.

\textbf{Boundary.}  The search covers linear, fixed-rank, orthogonal
projections of the base-to-donor difference applied once at the input of one
layer, at five layers, on one checkpoint.  Non-linear readouts and
pair-varying subspaces are outside it.  Not run: (i) Qwen3-VL-8B, (ii) ranks $1$, $16$
and $256$ and the equal-size key on the horizontal layout, and (iii) low-rank cells at
$\ell=3$ and $14$ (the full-rank sweep of Appendix~\ref{app:pathway} covers
all $28$ layers).  One prediction failed: the horizontal layout was expected
to be uniformly smaller in magnitude, and on the key side it is larger at
$\ell=6$, $r=4$ and at every rank at $\ell=10$.

\section{The Answer Pathway: Additional Results}
\label{app:pathway}
\label{app:extended-mechanisms}

This appendix gives the full results behind Secs.~\ref{sec:mechanisms}
and~\ref{sec:control}: the layer sweep and the commitment-depth control, the
readout committee and what it attends to, the digit legends that separate the
value from the answer token, the row-identity estimator with its certification
and controls, and the answer-control study on both Qwen checkpoints.  Unless a
paragraph says otherwise the model is Qwen3-VL-8B, on which the layer sweep,
attention audit and digit control were run.  Qwen2.5-VL-7B's numbers are given
beside them wherever the arm was ported.

\subsection{Layer-Wise Patching}
\label{app:pathway:layers}

Residual-stream patching at every language-model layer over the fixed
position sets decides between an addressable binding slot at the key and
readout-side assembly.  Table~\ref{tab:stage5} gives the crossings plotted in
Fig.~\ref{fig:where}b.  The key's positions never acquire the label at any
depth (worst case roughly $28\times$ inside the bound).  The readout position
carries nothing through layer $20$ and crosses $50\%$ at layer $24$.  Visual
positions stop being sufficient at layer $19$, exactly as the readout becomes
decisive: the handoff window.  On Qwen2.5-VL-7B the same sweep gives no
binding slot at any of $28$ layers (worst-case CI upper $2.28\%$ / $0.48\%$)
and a readout crossing at layer $24$ of $28$.  The equal-size key patch is
$+0.05\%$ / $-0.04\%$ and the full-region patch ($20$--$25$ tokens) is likewise
null, against a value control of $74.84\%$ / $48.16\%$
(Table~\ref{tab:interventions}).  Two build deviations forced by that
checkpoint's unaligned $28.4$-px grid were declared before any recovery was
read, and both tightened the controls: minimum-count equalization after upward
padding, which had turned an empty control positive, and an adaptive
shifted-control displacement.

\begin{table}[!ht]
\centering
\caption{Layer sweep on Qwen3-VL-8B ($36$ layers, $64$ pairs per family,
recoveries in \%).}
\label{tab:stage5}
\small
\begin{tabular}{@{}lll@{}}
\toprule
Quantity & Vertical & Horizontal \\
\midrule
key, peak recovery & $0.33$ (L1) & $0.21$ (L2) \\
key, worst-case CI upper over all layers & $0.53$ & $0.35$ \\
readout, first layer $\ge 50\%$ & 24 & 24 \\
readout, peak & $98.01$ (L34) & $97.86$ (L34) \\
all visual positions, first layer $<50\%$ & 19 & 19 \\
value glyph, peak & $23.37$ (L3) & $11.86$ (L3) \\
equal-size controls, every layer & $\le 3.2$ & $\le 0.5$ \\
\bottomrule
\end{tabular}
\end{table}

\subsection{The Commitment Depth Is Generic}
\label{app:mechanism:layer24}

Four measurements converge on layer $24$ of Qwen3-VL-8B: the readout crossing
on letters and on digits, the two strongest committee heads, and the
source-side editing deadline of the text counterfactual below.  Two non-legend
four-option controls, one visual without a legend and one text-only, cross at
exactly the same layer ($\Delta = 0$, step-shaped, $<12\%$ at L23 and $>74\%$ at
L24), so the landmark is the model's generic commitment depth rather
than a signature of retrieval.  Two other third-checkpoint candidates failed capability
(Appendix~\ref{app:casebook}) before gemma-3 broke the absolute-versus-relative
tie:
its crossing is layer $29$ of $48$, neither absolute $24$ nor the Qwen relative
depth, while the structure (early visual sufficiency, a five- to six-layer
handoff, one-step readout sufficiency at its end) replicates on all three
lineages.  The claim is the ordering, never the index.

\begin{center}
\small
\begin{tabular}{@{}lcccc@{}}
\toprule
Control run (Qwen3-VL-8B) & $L^{*}$ & $\Delta$ vs.\ 24 & mean @ L23 & mean @ L24 \\
\midrule
visual no-legend, vertical & 24 & 0 & $6.92$ & $79.42$ $[78.50, 80.32]$ \\
visual no-legend, horizontal & 24 & 0 & $11.71$ & $77.27$ $[75.67, 78.87]$ \\
text-only, vertical & 24 & 0 & $7.48$ & $74.63$ $[73.41, 75.82]$ \\
text-only, horizontal & 24 & 0 & $8.17$ & $75.36$ $[74.14, 76.59]$ \\
\bottomrule
\end{tabular}
\end{center}

\subsection{The Readout Committee and What It Attends To}
\label{app:mechanism:stage6}
\label{app:tables:committee}
\label{app:tables:attention}

Per-head patching at the readout position (Qwen3-VL-8B: layers 12--29 $\times$
32 heads $= 576$ conditions, with the top-$8$ ranked on the vertical family only and
scored on the horizontal) finds no single head above a $20\%$ criterion (the
strongest, \texttt{L24H29}, reaches $17.3\%/17.5\%$), while the joint
top-1/2/4/8 on the held-out family recover $17.6\% / 37.9\% / 60.8\% /
80.9\%$ $[79.4, 82.2]$.  The sum of all individually positive head recoveries
($87.9\%$) is close to the top-$8$ joint value, so contributions are
near-additive: $8$ of $576$ heads carry $81\%$ and the median head carries
$0.05\%$.  Table~\ref{tab:committee-all} gives the same discovery on all three
checkpoints, each from scratch, since head indices do not port.

\begin{table}[!ht]
\centering
\caption{Head-committee discovery and confirmation on three checkpoints.
Selection is always on one visual family, and the joint recovery (in percent of
the margin) is scored on the family that played no part in selection.  Slashed
cells in the single-head row are discovery then confirmation, i.e.\ vertical
then horizontal.  No single head reaches the $20\%$ criterion in both families
on any checkpoint.}
\label{tab:committee-all}
\footnotesize
\setlength{\tabcolsep}{3pt}
\begin{tabular}{@{}lccc@{}}
\toprule
 & Qwen3-VL-8B & Qwen2.5-VL-7B & gemma-3-12b-it \\
\midrule
LM layers $\times$ heads & $36 \times 32$ & $28 \times 28$ & $48 \times 16$ \\
Swept conditions & 576 & 448 & 288 \\
Strongest single head & $17.3/17.5$ (L24H29) & $15.18/12.35$ (L24H21) & $10.67/11.03$ (L29H1) \\
Joint top-1 & $17.6$ & $12.35$ & $11.03$ \\
Joint top-2 & $37.9$ & $22.10$ & $47.70$ \\
Joint top-4 & $60.8$ & $47.51$ & $66.98$ \\
\textbf{Joint top-8 (out of family)} & $\mathbf{80.9}$ $[79.4, 82.2]$ & $\mathbf{76.06}$ $[75.11, 76.99]$ & $\mathbf{77.02}$ $[74.78, 79.24]$ \\
Committee layers & 23--29 & 22--26 & 26--32 \\
Readout crossing & L24/36 & L24/28 & L29/48 \\
\bottomrule
\end{tabular}
\end{table}

Head sets on Qwen3-VL: \texttt{L24H29, L24H31, L29H5, L28H0, L26H26, L29H11,
L29H6, L23H4}.  On Qwen2.5-VL: \texttt{L24H21, L26H24, L23H11, L26H26, L24H26,
L24H27, L26H25, L22H1}.  On gemma-3: \texttt{L29H1, L28H10, L29H11, L32H11,
L26H11, L28H6, L32H7, L29H3}.  Indices are not part of any claim, but the
committee shape is.

\textbf{Attention identifies the route, and patching ranks the movers.}  From the
readout position, committee attention mass on the value glyph exceeds
an equal-size, equally salient non-answer letter in the same legend
($0.0316$ vs.\ $0.0041$ vertical, $0.0191$ vs.\ $0.0020$ horizontal), exceeds the $568$-head
non-committee population, and holds in $64/64$ and $61/64$ pairs, while
attention on the key sits at population level: there is no key-lookup route to
see (Table~\ref{tab:attention}).  Within the committee, attention mass and
causal recovery are uncorrelated (Spearman $\rho = -0.143$, $p = 0.74$), and
the head attending most to the value glyph is the weakest causal contributor.
On this task attention is a worked counterexample to attention-based
attribution: the right instrument for finding where to look, and no ranking of
what moves the answer.

\begin{table}[!ht]
\centering
\caption{Committee-mean attention mass from the readout position
(Qwen3-VL-8B).  Letters task: the committee prefers the value glyph
over an equal-size non-answer letter.  Digits task: it prefers the matched
digit in the image and the matching digit in the option line, and is
statistically indifferent among option \emph{letters}.}
\label{tab:attention}
\footnotesize
\setlength{\tabcolsep}{2pt}
\begin{tabular}{@{}lrr@{}}
\toprule
Letters task & Vertical & Horizontal \\
\midrule
value glyph & $0.0316$ & $0.0191$ \\
equal-size non-answer letter & $0.0041$ & $0.0020$ \\
the key & $0.0017$ & $0.0012$ \\
population (568 heads) on the value glyph & $0.0019$ & $0.0012$ \\
value glyph $-$ other letter & $+0.0275\,[+0.0230,+0.0320]$ & $+0.0172\,[+0.0140,+0.0206]$ \\
\midrule
Digits task & Vertical & Horizontal \\
\midrule
image: matched digit glyph & $0.00123$ & $0.00061$ \\
image: other digit glyph & $0.00019$ & $0.00014$ \\
image: the key & $0.00024$ & $0.00015$ \\
text: option-line answer letter & $0.07586$ & $0.07179$ \\
text: option-line answer digit & $0.11213$ & $0.11581$ \\
text: other option letters (per token) & $0.07835$ & $0.07884$ \\
text: other option digits (per token) & $0.00665$ & $0.00692$ \\
answer letter $-$ digit & $-0.0363\,[-0.0489,-0.0238]$ & $-0.0440\,[-0.0574,-0.0309]$ \\
\bottomrule
\end{tabular}
\end{table}

\subsection{Digit Legends and the Text Counterfactual}
\label{app:mechanism:stage10}
\label{app:tables:digits}
\label{app:tables:deadline}

In the letter stimuli the retrieved value \emph{is} the emitted answer token,
so the value results could in principle be answer-token bookkeeping.  With
digit legends and randomized text option lines (Appendix~\ref{app:stimuli:digits})
all behavioral gates pass on both Qwen checkpoints and both decisive results
replicate at unchanged criteria, with the digit-glyph positive control
\emph{stronger} than the letter control (Table~\ref{tab:digits}).  The
letter-task committee, doubly out of sample (new value type, both families
unseen), carries $86.5\%$ / $89.4\%$, and an independent re-sweep rediscovers
5--7 of its $8$ heads with the identical top three.  Attention decomposes by
content: the committee prefers the matched digit glyph in the image over its
equal-size twin, prefers the correct digit among the option digits in text
$16\times$, and is statistically indifferent among option \emph{letters}
(Table~\ref{tab:attention}).  One committee routes by the value wherever it
lives, never by the key, and never by the answer token as such.

\begin{table}[!ht]
\centering
\caption{Digit legends (answer letters only in text): both decisive results
replicate on both Qwen checkpoints at unchanged criteria.  The digit-glyph
positive control is stronger than the letter-task control in three of the four
cells (Qwen3-VL horizontal $18.16\%$ against $11.89\%$, and both Qwen2.5-VL cells by
a wide margin) and marginally weaker in the fourth (Qwen3-VL vertical
$24.47\%$ against $26.05\%$).  Recovery cells are in percent of the margin, and
dashes mark arms not run on that checkpoint.}
\label{tab:digits}
\small
\begin{tabular}{@{}lcc@{}}
\toprule
 & Qwen3-VL-8B (V / H) & Qwen2.5-VL-7B (V / H) \\
\midrule
key (equal size) & $+0.10$ / $-0.10$ & $-0.20$ / $+0.08$ \\
key (full region) & -- & $-0.24$ / $-0.11$ \\
digit-glyph positive control & $+24.47$ / $+18.16$ & $+98.79$ / $+82.12$ \\
worst key CI upper over all layers & $0.59$ / $0.16$ & $0.85$ / $1.56$ \\
readout crossing & L24/36 both & L24/28 both \\
letter-task committee, joint top-8 & $86.5$ / $89.4$ & -- \\
\bottomrule
\end{tabular}
\end{table}

\textbf{The source-side deadline.}  A pure text counterfactual (image
byte-identical, two option-line digits transposed) reaches the commitment
depth from the source side: the changed digit tokens are fully sufficient
through layer ${\sim}15$, decay across 16--23, and collapse at layer $24$.  The
non-legend text-only control shows the same collapse shape at the same layer.
The option-line value token binds its own option letter from the earliest
layers, which is why the committee never needed to look at letters.

\begin{center}
\small
\begin{tabular}{@{}lcccccccccc@{}}
\toprule
Option-digit sufficiency (\%) & L15 & L16 & L17 & L18 & L19 & L20 & L21 & L22 & L23 & L24 \\
\midrule
vertical & $99$ & $95$ & $95$ & $94$ & $79$ & $69$ & $64$ & $57$ & $37$ & $\mathbf{1}$ \\
horizontal & $100$ & $94$ & $93$ & $91$ & $74$ & $67$ & $63$ & $59$ & $39$ & $\mathbf{0}$ \\
text-only MCQ control & \multicolumn{10}{l}{$97.7$ (L12) $\to 58.9$ (L16) $\to 21.0$ (L19) $\to 10.0$ (L23) $\to \mathbf{0.7}$ (L24)} \\
\bottomrule
\end{tabular}
\end{center}

\subsection{The Row Identity: Estimator, Certification, and Controls}
\label{app:mechanism:binding}
\label{app:tables:binding}

The key null has a principled blind spot: a binding code shared by
base and donor moves with neither patch, so position-basis patching cannot see
it \citep{feng2023binding}.  A binding-ID estimator answers it.

\textbf{Estimator and certification.}  Row-identity vectors $b(k)$ are
estimated against cyclically shifted contrast contexts ($500$ samples $\times$
$4$ rotations, rendered by the same renderer as the stimuli and sharing no
file with any evaluation manifest), so that content cancels exactly and $\Delta = b(j) -
b(k)$ differs at the key's $3{\times}3$ lattice by a row identity and nothing
else.  It is injected at every layer with the legend context held to a clean
forward, the published construction \citep{feng2023binding}.  The
reimplementation reproduces every cell of the published six-condition table on
LLaMA-13b, Qwen3-8B and Qwen3-VL-8B's language model (control $1.0000$,
attribute and entity interventions $0.0000$, both-restored $1.0000$, randoms
$1.0000$), and the one remaining fidelity gap, RoPE position promotion, once
implemented changes exactly the one cell it should ($0.1100 \to 0.0650$ on
LLaMA-13b's attribute arm, all other cells unchanged to four decimals).  A
simplified estimator (one slot instead of two, one layer at a time, mean-based
deltas and, decisively, no context freezing) fails its own positive control
($6.09\%$ against a $20\%$ criterion) and is not used.  Under context
freezing the reference operation itself drops from $26.05\%$ to $8.11\%$, so
criteria for this instrument are set as fractions of the same-run reference
operation.  On Qwen2.5-VL-7B the legend slot is linearly decodable from
the key's nine lattice tokens at every one of the $28$ layers on the
estimation corpus ($1.000$, chance $0.25$; at layer $0$ partly through
sub-cell phase differences of the unaligned grid), so the identity is present
from the merger on, and Appendix~\ref{app:position} shows where it is used.

\textbf{Confirmation.}  On $192$ unseen vertical pairs and $192$ pairs of an
untouched family (Table~\ref{tab:ext7}), the constructed $\Delta$ at the key's
tokens recovers $2.98\%$ $[2.49, 3.51]$ / $1.84\%$ $[1.58, 2.13]$, against the
donor patch at the same tokens ($0.20\%$ / $0.09\%$, the key null
reproduced inside the harness) and norm-matched random ($0.10\%$ / $0.15\%$).
The paired difference is $+2.78\%$ / $+1.75\%$ with CIs far from zero.
Position-basis patching missed a causally real row identity, and on this checkpoint
the effect is modest (roughly a third of the reference operation, and it never
flips a decision).

\begin{table}[!ht]
\centering
\caption{The row-identity confirmation (Qwen3-VL-8B, $192$ held-out pairs per
family, instrument fixed at its calibration configuration).  The co-primary is
the paired difference between the constructed row-identity injection and the
donor patch at the same tokens.  Entries are relative recovery in percent
of the margin, and the last row is a ratio.}
\label{tab:ext7}
\small
\begin{tabular}{@{}lrr@{}}
\toprule
Condition & Vertical (held out) & Horizontal (new family) \\
\midrule
constructed $\Delta$ at the key & $2.98$ $[2.49, 3.51]$ & $1.84$ $[1.58, 2.13]$ \\
donor patch at the key & $0.20$ $[0.11, 0.28]$ & $0.09$ $[0.03, 0.16]$ \\
\textbf{paired difference} & $\mathbf{+2.78}$ $[2.30, 3.31]$ & $\mathbf{+1.75}$ $[1.49, 2.04]$ \\
norm-matched random at the key & $0.10$ & $0.15$ \\
constructed $\Delta$ at the value & $3.67$ & $10.68$ \\
donor patch at the value (reference op.) & $8.44$ & $6.27$ \\
swap symbols / swap letters & $2.16$ / $1.43$ & $0.51$ / $1.20$ \\
key $\Delta$ / reference & $0.353$ & $0.294$ \\
\bottomrule
\end{tabular}
\end{table}

\textbf{Characterization.}  A slot-permutation control (own-family $\Delta$,
wrong slots) separates identity from perturbation: correct slots beat permuted
slots $2.2\times$ / $3.3\times$ ($2.98\%$ vs.\ $1.36\%$ vertical, $1.84\%$ vs.\
$0.56\%$ horizontal), with the permuted vector verified anti-correlated with the real one
(mean cosine $-0.268$ / $-0.202$, never exceeding $+0.22$), so the control is
not the same intervention in disguise.  Cross-family transport withdraws the
word ``abstract'': transported deltas beat random $4$--$5\times$ but no longer
distinguish which slot they name (paired transport-minus-permuted $+0.22\%$ /
$+0.02\%$, CIs touching or crossing zero), so the slot-specific component is
layout-bound (Table~\ref{tab:ext8}).  The representational decomposition agrees
(cross-family matched-slot cosine $0.136$, of which $0.094$ is slot-generic)
and localizes the slot-specific part to a depth peak at layer $23$.  A causal
window sweep confirms the depth out of sample: the slot-specific effect lives
at layers 15--20/23 and is exactly zero from layer $24$ on, while the letter
reference operation peaks at 21--26: retrieval completes before commitment.
(A window-restricted ratio to the reference operation is not a valid criterion:
the window handicaps the reference $6\times$ and the primary $1.7\times$, so
the ratio rises while the absolute effect falls from $1.84\%$ to $1.09\%$.)

\begin{table}[!ht]
\centering
\caption{The identity decomposition (Qwen3-VL-8B): slot-specific within a
layout, slot-generic across layouts.  Entries are relative recovery in percent
of the margin.}
\label{tab:ext8}
\footnotesize
\setlength{\tabcolsep}{3pt}
\begin{tabular}{@{}lrr@{}}
\toprule
Condition & Vertical & Horizontal \\
\midrule
own family, correct slots & $2.98$ & $1.84$ \\
own family, wrong slots (slot-permuted) & $1.36$ & $0.56$ \\
\textbf{paired correct $-$ permuted} & $\mathbf{+1.61}$ $[1.13, 2.13]$ & $\mathbf{+1.28}$ $[1.02, 1.57]$ \\

other family, correct slots (transport) & $0.92$ & $0.80$ \\
other family, wrong slots & $0.70$ & $0.78$ \\
paired transport $-$ permuted & $+0.22$ $[0.01, 0.44]$ & $+0.02$ $[-0.19, 0.23]$ \\
norm-matched random (transport norms) & $0.19$ & $0.15$ \\
\bottomrule
\end{tabular}
\end{table}

Depth profile of the slot-specific component (paired correct $-$ permuted,
6-layer windows, discovery family): nothing through L11, $+0.28\%$ at 12--17,
peak $+0.82\%$ $[+0.33, +1.32]$ at 15--20, $+0.65\%$ at 18--23, $+0.14\%$ at
21--26, and zero (CIs containing 0) for every window from $24$ on.  The window
carried unchanged to the confirmation family gives $+0.73\%$ $[+0.58, +0.91]$.
The letter reference operation peaks at 21--26 ($+3.89\%$): the two operations
are separated in depth.

\textbf{Second checkpoint.}  On Qwen2.5-VL-7B (instrument certified
in-checkpoint: all six text cells exact) the same construction recovers
$34.09\%$ / $54.04\%$ against the donor patch $1.60\%$ / $0.42\%$, random $1.24\%$ /
$1.65\%$ and permuted $12.41\%$ / $14.38\%$, and already flips the emitted
answer to the predicted row's letter on $24.0\%$ / $59.9\%$ of held-out pairs
in this pilot form, while permuted flips land on the predicted letter almost
never ($1.0\%$ of $6.2\%$ vertical, $0.5\%$ of $14.6\%$ horizontal) and random flips nothing
(Table~\ref{tab:qwen25binding}).  The $11$--$29\times$ cross-model magnitude
gap is read with this checkpoint's $2.7\times$ smaller margin span in mind
(Appendix~\ref{app:protocols:estimand}).

\begin{table}[!ht]
\centering
\caption{The second checkpoint (Qwen2.5-VL-7B, $192$ held-out pairs per
family): the row identity replicates, with emitted-answer flips already visible
in this pilot form (the answer-control study is Table~\ref{tab:flip}).
Magnitudes are not comparable with the Qwen3-VL tables above: this checkpoint's
margin span is about a third as large.  Recovery rows are in percent of the
margin, and flip rows are percent of pairs.}
\label{tab:qwen25binding}
\small
\begin{tabular}{@{}lrr@{}}
\toprule
Condition & Vertical & Horizontal \\
\midrule
constructed $\Delta$ at the key & $34.09$ $[30.67, 37.68]$ & $54.04$ $[50.80, 57.27]$ \\
slot-permuted & $12.41$ & $14.38$ \\
paired correct $-$ permuted & $+21.68$ $[18.22, 25.31]$ & $+39.66$ $[36.46, 42.81]$ \\
donor patch at the key & $1.60$ & $0.42$ \\
norm-matched random & $1.24$ & $1.65$ \\
flip rate / lands on predicted letter & $24.0$ / $24.0$ & $60.4$ / $59.9$ \\
permuted: flip / predicted & $6.2$ / $1.0$ & $14.6$ / $0.5$ \\
random: flip / predicted & $0.0$ / $0.0$ & $0.0$ / $0.0$ \\
\bottomrule
\end{tabular}
\end{table}

\subsection{Answer Control on Two Checkpoints}
\label{app:flip}

The primary estimand is the percent of held-out pairs whose full-vocabulary
greedy first token \emph{changes} relative to the no-injection baseline
\emph{and} becomes the letter predicted by the injected row-identity
difference (a baseline that already emits the donor letter does not count).
Scale $\in \{0.5,1,1.5,2,3\}$ and layer windows (all layers plus all 6-layer
windows, stride 3) were selected on the $64$-pair calibration split only.
Held-out evaluation uses $192$ zero-overlap pairs per family, and every cell
must also pass clean parse, accuracy, pair-consistency, zero-delta drift
($\le 10^{-3}$) and delta non-collinearity checks (max positive cosine
between the slot-permuted and correct deltas $< 0.50$).
Table~\ref{tab:flip} is the result.

\begin{table}[!ht]
\centering
\caption{Predicted-letter flip rates, in percent of $192$ held-out pairs per
cell.  Criteria fixed before execution: Qwen2.5-VL ${\ge}20\%$/${\ge}50\%$
(vertical/horizontal), Qwen3-VL ${\ge}5\%$.  Every cell also requires CI lower
bound $>0$, a $3\times$ margin over the larger control, and positive paired
differences over each control.}
\label{tab:flip}
\small
\begin{tabular}{@{}llllll@{}}
\toprule
Model / family & Config & Predicted flip & Slot-perm. & Random & Reverse \\
\midrule
Qwen2.5-VL-7B vertical & $1.5\times$ all & $68.23$ $[61.46,74.48]$ & $7.81$ & $0.00$ & $70.31$ \\
Qwen2.5-VL-7B horizontal & $1.5\times$ all & $87.50$ $[82.81,92.19]$ & $7.29$ & $0.00$ & $87.50$ \\
Qwen3-VL-8B vertical & $0.5\times$ all & $0.00$ $[0.00,0.00]$ & $0.00$ & $0.00$ & $0.00$ \\
Qwen3-VL-8B horizontal & $0.5\times$ all & $0.00$ $[0.00,0.00]$ & $0.00$ & $0.00$ & $0.00$ \\
\bottomrule
\end{tabular}
\end{table}

All four cells pass every check, so the Qwen3-VL cells are valid results below
the criterion, not failed instruments.  On Qwen3-VL all $60$ calibration
configurations already produce zero predicted flips, and the reported configuration
is the tie-break fixed in advance (smallest scale, widest window).

\textbf{Scale does not explain the difference.}  Across $\alpha \in
\{0.5,1,1.5,2,3\}$ at all layers, Qwen3-VL's relative recovery is
$1.1 \to 3.0 \to 4.6 \to 5.1 \to 5.4\%$ (vertical) and
$0.9 \to 2.1 \to 3.2 \to 3.9 \to 3.8\%$ (horizontal): a saturating curve
whose last doubling of $\alpha$ buys $0.3\%$ and $-0.1\%$, with no predicted
flip anywhere in it.  Qwen2.5-VL's clean margin span is roughly $0.37$ of Qwen3-VL's, so
span-matching its selected $1.5$ would ask for $\alpha \approx 4$, past the end of a curve that has stopped rising, and the
instrument's own valid range ends first: at $\alpha = 3$ Qwen2.5-VL is still
flipping answers ($50.0\%$ / $60.9\%$) but its slot-permuted control flips too
($18.8\%$ / $25.0\%$), a specificity failure rather than a stronger effect.
There is no larger injection at which the two models could be compared.

\textbf{Neither does the re-injection pathway.}  Qwen3-VL's DeepStack taps
read vision-encoder blocks $8$, $16$ and $24$ and are added to the visual
positions after language-model layers $0$, $1$ and $2$, so they cannot compete
with the injection where it lands: the instrument restores the frozen legend
positions to their clean values plus $\Delta$ at every layer's input, a tap
firing after layer $\ell$ is overwritten at layer $\ell+1$, and the
perturbation entering each layer at the injected tokens is exactly $\Delta$
(the zero-$\Delta$ cell reproduces the clean logits bitwise on Qwen3-VL).  What
remains is the regime: the taps hold the rest of the image near the encoder's
own description while the perturbation propagates.  Suppressing them in the
clean cache, the $\Delta$ estimation and the injection alike, and re-running the
entire grid in that regime with the same stimuli, manifests, $500$ estimation
contexts, scales, windows, selection rule, seeds and criteria, costs the model
almost nothing: on the $64$ calibration pairs per family it still answers
$1.000$ (vertical) and $0.9844$ (horizontal), with the one failing item
(\texttt{car-v-h-175}, D read as A) the same item and the same error as with
the taps in place.  On the held-out sets,
vertical stays at $1.000$/$1.000$ and horizontal falls from $1.000$/$1.000$ to
$0.9896$/$0.9896$, three pairs of $192$ (\texttt{-510} on both sides,
\texttt{-368} on base, \texttt{-168} on donor), inside the capability gate.  The
re-estimated $\Delta$ passes the same non-collinearity check (max positive
cosine $0.2231$/$0.2032$).  All $120$ calibration cells are capability-valid,
and every one has a predicted flip rate of $0.0000$ and an any-flip rate of
$0.0000$.  The $192$-pair held-out sets confirm, with relative recovery $1.21\%$
$[1.02,1.39]$ and $0.93\%$ $[0.77,1.10]$.  The injection is not weaker in this
regime but stronger: recovery runs $1.37 \to 4.42 \to 6.50 \to 6.41 \to
5.58\%$ (vertical) and $0.88 \to 2.70 \to 5.00 \to 5.41 \to 4.73\%$
(horizontal) against $1.1 \to \cdots \to 5.4\%$ and $0.9 \to \cdots \to 3.8\%$
with the taps on.  Removing the pathway lets the perturbation travel further
and leaves the answer exactly where it was.  Both candidate explanations of the
model difference are excluded.  The difference stands, unexplained.

\subsection{Position Controls and Lighter Injections}
\label{app:position}

The row identity is estimated by cyclic shifts of content across legend slots,
so it could in principle be nothing more than the absolute position of the
slot's tokens.  The injection that uses it also re-imposes $\Delta$ at every
layer with the legend context held to a clean forward.  Three controls test
both, on Qwen2.5-VL-7B in both layouts, with the answer-control instrument of
Appendix~\ref{app:flip}, its $192$ held-out pairs per layout, its
configuration (scale $1.5$, all layers) unless a row says otherwise, and its
scoring (Table~\ref{tab:position}).

\textbf{A position difference from blank cells does not carry the identity.}
The same estimator, run on a $3{\times}3$ lattice of blank cells in each slot's
row, gives a
$\Delta_{\mathrm{blank}}$ whose injection at the key flips $11.5\%$ and $0.0\%$
of answers against the calibrated $\Delta$'s $68.2\%$ and $87.5\%$.  The lattice
lies inside the legend panel in the vertical layout (columns 9--11 of the
$32$-px grid) and on pure canvas below the figure in the same columns in the
horizontal layout (rows 21--23), the one blank placement each layout allows (a
token-level ink audit over $2{,}384$ stimuli finds no ink under any lattice
token, and six other candidates were rejected by their ink counts).  Matching its
norm per layer to $\Delta$'s changes nothing ($12.5\%$ and $1.6\%$), so the
gap is not one of magnitude, and the mirror agrees: the calibrated $\Delta$ written
at the blank lattice flips $2.6\%$ and $0.0\%$, at its own permuted control.
The two vectors share a minority of their direction (per-layer cosine $0.372
\to 0.178$ with mean $0.336$ in the vertical layout, and $0.344 \to 0.081$ with mean
$0.233$ in the horizontal), and what that share carries is the vertical
$11.5\%$: blank cells inside the panel, in the same row, hold a small, real
part of the identity, and pure canvas holds none.

\textbf{The identity survives translating the legend.}  The same held-out
pairs were re-rendered with the whole legend panel moved by one layout cell
right and two down (vertical) or one cell diagonally (horizontal), and by four
cells down and one cell the other way, respectively.  The move is a pixel-exact
panel copy audited on every image, and the model answers all four translated
sets at $1.0000$.  The \emph{untranslated} $\Delta$ flips $81.2\%$ and $89.6\%$
of answers on the moved legends, $60.4\%$ and $93.2\%$ at the second offsets,
with reverse injection and controls as before.  A $\Delta'$ re-estimated on
translated contexts flips $81.8\%$ and $91.7\%$ and shares about $70\%$ of its
direction with $\Delta$ (global cosine $0.703$ and $0.685$, per-layer cosine
$0.549$--$0.796$ and $0.535$--$0.790$, norm ratios $0.950$ and $0.983$), the
remainder traceable to the sub-token phase that a $32$-px shift necessarily
changes on this checkpoint's $28.44$-px grid.  The identity is a code for the
legend slot, not for the slot's place in the image.  Its slot-specific part is
still layout-bound across layouts (Appendix~\ref{app:mechanism:binding}).

\begin{table}[!ht]
\centering
\caption{Row identity against position (Qwen2.5-VL-7B, $192$ held-out pairs
per layout).  Predicted-letter flips in percent of pairs with pair-clustered
$95\%$ CIs.  The norm-matched random control is $0.0$ in every row.  Offsets in
pixels of the $768$-px canvas ($32$ px is one layout cell) are $(+32,+64)$
vertical and $(+32,+32)$ horizontal for the first, and $(0,+128)$ and $(-32,-32)$ for the second.}
\label{tab:position}
\scriptsize
\setlength{\tabcolsep}{2.5pt}
\begin{tabular}{@{}lrrrrrr@{}}
\toprule
& \multicolumn{3}{c}{Vertical} & \multicolumn{3}{c}{Horizontal} \\
\cmidrule(lr){2-4}\cmidrule(lr){5-7}
Injection at the key & flip & perm. & reverse & flip & perm. & reverse \\
\midrule
$\Delta$ (Table~\ref{tab:flip}) & $68.2$ $[61.5,74.5]$ & $7.8$ & $70.3$ & $87.5$ $[82.8,92.2]$ & $7.3$ & $87.5$ \\
$\Delta_{\mathrm{blank}}$ from the same rows & $11.5$ $[7.3,16.1]$ & $1.6$ & $9.9$ & $0.0$ $[0.0,0.0]$ & $0.0$ & $0.5$ \\
\quad norm-matched to $\Delta$ & $12.5$ $[7.8,17.2]$ & $1.6$ & $10.9$ & $1.6$ $[0.0,3.6]$ & $2.6$ & $2.6$ \\
$\Delta$ written at the blank lattice & $2.6$ $[0.5,5.2]$ & $2.1$ & $3.1$ & $0.0$ $[0.0,0.0]$ & $0.0$ & $0.5$ \\
\midrule
$\Delta$, legend moved, first offset & $81.2$ $[75.5,86.5]$ & $7.8$ & $77.6$ & $89.6$ $[84.9,93.8]$ & $9.4$ & $87.5$ \\
$\Delta$, legend moved, second offset & $60.4$ $[53.6,67.2]$ & $7.3$ & $62.5$ & $93.2$ $[89.6,96.4]$ & $7.3$ & $94.3$ \\
$\Delta'$ re-estimated, first offset & $81.8$ $[76.6,87.0]$ & $8.3$ & $80.7$ & $91.7$ $[87.5,95.3]$ & $9.4$ & $92.2$ \\
\bottomrule
\end{tabular}
\end{table}

\textbf{A single window suffices, and an injection without the context freeze does not.}  With the
calibrated $\Delta$ and the best six-layer window of the calibration grid (layers
12--17, not re-selected), the injection still flips $32.3\%$ and $78.6\%$ of
answers with slot-permuted controls at $0.0\%$ and $2.1\%$, and every changed
answer lands on the predicted letter (Table~\ref{tab:lighter}).  Without the
context freeze the injection accumulates layer by layer: over all layers it
changes $46.9\%$ and $69.8\%$ of answers but lands on the predicted letter no
more often than its permuted control ($21.9\%$ against $20.8\%$ vertical, $20.3\%$
against $15.6\%$ horizontal), and restricted to the window it recovers a specific effect
in the horizontal layout ($29.2\%$ against $3.1\%$) and a borderline one in
the vertical ($18.2\%$ against $11.5\%$).  The zero-$\Delta$ cell reproduces
the clean logits exactly in every unfrozen configuration.

\begin{table}[!ht]
\centering
\caption{Lighter injections of the calibrated $\Delta$ (Qwen2.5-VL-7B, $192$
held-out pairs per layout, percent of pairs, pair-clustered $95\%$ CIs).
``Any'' counts every changed first token, ``flip'' only those that land on the
predicted letter.}
\label{tab:lighter}
\footnotesize
\setlength{\tabcolsep}{3pt}
\begin{tabular}{@{}llrrrrrr@{}}
\toprule
& & \multicolumn{3}{c}{Vertical} & \multicolumn{3}{c}{Horizontal} \\
\cmidrule(lr){3-5}\cmidrule(lr){6-8}
Layers & Context frozen & flip & perm. & any & flip & perm. & any \\
\midrule
all $28$ & yes (Table~\ref{tab:flip}) & $68.2$ $[61.5,74.5]$ & $7.8$ & $68.2$ & $87.5$ $[82.8,92.2]$ & $7.3$ & $87.5$ \\
12--17 & yes & $32.3$ $[25.5,38.5]$ & $0.0$ & $32.3$ & $78.6$ $[72.9,84.4]$ & $2.1$ & $78.6$ \\
all $28$ & no & $21.9$ $[16.1,28.1]$ & $20.8$ & $46.9$ & $20.3$ $[15.1,26.0]$ & $15.6$ & $69.8$ \\
12--17 & no & $18.2$ $[13.0,24.0]$ & $11.5$ & $35.9$ & $29.2$ $[22.9,35.4]$ & $3.1$ & $32.8$ \\
\bottomrule
\end{tabular}
\end{table}

Not run: (i) $\Delta'$ at the second offset (the first already separates the
mechanism from the direction), (ii) a rescaled legend, whose lattice would have to
be defined on a rescaled pixel grid, (iii) a second blank placement per layout,
which the target card and the letter and symbol rows leave no room for, and
(iv) Qwen3-VL-8B, which has no emitted-answer flips to control for.  The
norm-matched blank arm was added after the blank arm had been scored, to rule
out a magnitude explanation.  No criterion or scoring rule changed.

\section{Generality: Additional Results}
\label{app:extensions}
\label{app:extended-scope}

\subsection{Behavioral Screen Across Checkpoints}
\label{app:tables:gates}

Table~\ref{tab:gates-all} gives the four-cell behavioral screen on every
checkpoint the program touched.  It passes three checkpoints at or near
ceiling (Qwen2.5-VL-7B answers all $9{,}216$ questions correctly, against a
written prediction that it would fail) and rejects four: the two smaller Qwen3-VL scales fail monotonically in
scale, Idefics3-8B-Llama3 parses perfectly ($1.0000$ on all $9{,}216$ items)
but misses the accuracy criterion on every cell, and Ovis1.6-Gemma2-9B emits
chain-of-thought and never reaches a letter within eight tokens.  Nothing about
the rejected models' mechanisms is concluded.

\begin{table}[!ht]
\centering
\caption{The four-cell behavioral screen across checkpoints (accuracy per
cell, where a pass requires accuracy $\ge 0.98$ with CI lower $> 0.95$, pair
consistency $\ge 0.95$, flip $\ge 0.98$, parse $= 1.00$, all strata
$\ge 0.95$).  Query cells change only the target icon, and value cells change only
the legend's label pairing.}
\label{tab:gates-all}
\footnotesize
\setlength{\tabcolsep}{4pt}
\begin{tabular}{@{}lcccc@{}}
\toprule
Model & query, vert.\ & query, horiz.\ & value, vert.\ & value, horiz.\ \\
\midrule
Qwen3-VL-8B & pass $1.0000$ & pass $1.0000$ & pass $1.0000$ & pass $0.9935$ \\
Qwen2.5-VL-7B & pass $1.0000$ & pass $1.0000$ & pass $1.0000$ & pass $1.0000$ \\
gemma-3-12b-it & pass $1.0000$ & pass $0.9974$ & pass $1.0000$ & pass $0.9965$ \\
Qwen3-VL-4B & pass $1.0000$ & fail $0.9800$ & pass $0.9970$ & fail $0.9423$ \\
Qwen3-VL-2B & fail $0.9371$ & fail $0.8294$ & fail $0.9102$ & fail $0.6250$ \\
Idefics3-8B-Llama3 & fail $0.9505$ & fail $0.9401$ & fail $0.9041$ & fail $0.7474$ \\
Ovis1.6-Gemma2-9B & \multicolumn{4}{c}{fail: parse $\approx 0$ (chain-of-thought within 8 tokens)} \\
\bottomrule
\end{tabular}
\end{table}

\subsection{Third Model Family: gemma-3-12b-it}
\label{app:gemma}

All arms reuse the $64$-pair manifests per visual family.  Recovery is relative
recovery in percent of the base-to-donor margin, with
pair-clustered bootstrap CIs ($10{,}000$ resamples).  The manipulation check
trains an independent donor-value probe on $512$ non-evaluation pairs and
tests on the $64$ causal pairs: clean-base, clean-donor and patched-donor
accuracies are all $1.000$, so the key patch installs the donor value even
though behavior does not move.  Committee build-up on the held-out family:
top-1 $11.03\%$, top-2 $47.70\%$, top-4 $66.98\%$, top-8 $77.02\%$.  The readout
crosses at layer $29$ of $48$ in both families.  The row-identity arm is
ambiguous: the correct delta beats its slot-permuted control but does not
separate from a norm-matched random injection, so causal binding evidence is
Qwen-only.

\begin{table}[!ht]
\centering
\caption{gemma-3 causal arms.  The committee is ranked on the vertical family
only and scored out of family.}
\label{tab:gemma}
\small
\begin{tabular}{@{}lll@{}}
\toprule
Arm & Vertical (\%) & Horizontal (\%) \\
\midrule
Key patch (bound $<15\%$) & $+0.04$ $[-0.15,+0.23]$ & $-0.15$ $[-0.44,+0.13]$ \\
Value control & $87.00$ $[84.16,89.46]$ & $92.61$ $[90.47,94.72]$ \\
Reverse value damage & $87.98$ $[85.74,89.91]$ & $90.73$ $[87.35,93.88]$ \\
Strongest single head (criterion $20\%$) & $10.67$ (L29H1) & $11.03$ \\
Top-8 committee (ranked on vertical) & -- & $77.02$ $[74.78,79.24]$ \\
Row identity: correct delta & $3.80$ $[2.72,4.93]$ & $8.53$ $[6.42,10.66]$ \\
\quad vs.\ slot-permuted (paired) & $+1.89$ $[0.70,3.13]$ & $+4.68$ $[1.82,7.54]$ \\
\quad norm-matched random & $4.47$ $[3.38,5.71]$ & $8.00$ $[5.65,10.88]$ \\
\quad donor patch & $2.09$ $[1.62,2.60]$ & $6.25$ $[4.72,7.96]$ \\
\bottomrule
\end{tabular}
\end{table}

\subsection{Codebook Scaling to Eight and Sixteen Entries}
\label{app:scale}

At eight entries (labels A--H, $576$ pairs per family, Qwen3-VL-8B) every
behavioral criterion is met at $1.000$.  The key patch recovers $0.06\%$
$[-0.05,0.18]$ / $-0.04\%$ $[-0.17,0.08]$ with the manipulation check passed
(worst probe cell $0.9844$ $[0.9531,1.0000]$).  The value control recovers
$31.59\%$ $[28.40,34.85]$ / $34.32\%$ $[30.87,37.75]$ with reverse damage
$32.81\%$/$34.88\%$, and the readout crosses at layer $26$ of $36$ in both
layouts with a zero-deviation all-positions ceiling.  The binding instrument
cannot run at eight rows: the slot-permuted control becomes collinear with the
correct delta (max $|\cos|$ $0.8379$/$0.8195$ against the $<0.75$ criterion,
concentrated on slot pair $2\!\leftrightarrow\!6$), reproduced exactly by an
independent re-estimation, so no effect pairs were run and no binding
conclusion exists at size $8$ in either direction.

At sixteen entries the vertical family fails the capability criterion:
accuracy $0.5677$ $[0.5356,0.5998]$, paired consistency $0.4575$
$[0.4201,0.4931]$, answer flip $0.6675$, worst label stratum $0.3750$.  A
$128$-cell cross-backend recheck agrees at $0.96875$ with accuracies
$0.6328$/$0.6172$, so the failure is not a backend artifact, and confusions
concentrate between same-shape, different-shade icon groups
(Fig.~\ref{fig:stim-scale}).  The horizontal family and all size-16 mechanism
arms were not started: this is a task floor that bounds the testable scope,
not a capacity ceiling and not a mechanism result.

\subsection{Real Charts: The Value Locus}
\label{app:ecd}
\label{app:mechanism:ecd}

On the $219$ held-out real-chart pairs (Appendix~\ref{app:stimuli:ecd},
Qwen3-VL-8B) the analyzer of the synthetic families runs unchanged.
Table~\ref{tab:ecdfull} gives every condition beside the synthetic families.
The null is not a dead intervention: a \emph{different chart's} swatch injected
at the same positions moves the answer $+19.75\%$, so the region is causally
live and what transfers nothing is precisely the own-donor swatch.  That
cross-chart condition is the one materially larger than in the synthetic
family (a foreign color in a foreign context is far out of distribution),
recorded for anyone porting a payload analysis.  The positive control is
conservative (equalized \emph{down} to the swatch's 2--6 tokens on $210$ of
$219$ pairs, against label regions of up to $24$ tokens), and the swatch cosine
has a minimum of $0.4530$ against its mean of $0.9931$: on at least one pair
the representations differ substantially and still transfer nothing.  The
current $224$-pair manifest gives the same picture (matched swatch $-0.14\%$
$[-0.34,+0.04]$, label control $+17.83\%$ $[+14.32,+21.54]$, cross-chart swatch
$+19.56\%$), with the pair-level prior-attributable bound at $17/350 =
4.857\%$ $[0.571\%,9.143\%]$ (historical snapshot $11/150 = 7.3\%$).  The two
denominators are never mixed.

\begin{table}[!ht]
\centering
\caption{Real-chart value-locus arm versus the synthetic families,
recoveries in \% (last row: cosine).  Historical $219$-pair snapshot.  The
current $224$-pair manifest gives $-0.14\%/+17.83\%/+19.56\%$ for the first,
second and cross-chart rows.}
\label{tab:ecdfull}
\small
\begin{tabular}{@{}lrrr@{}}
\toprule
Condition & Real charts ($n{=}219$) & Synth.\ vert.\ & Synth.\ horiz.\ \\
\midrule
matched swatch (the key) & $-0.10$ $[-0.27, +0.06]$ & $+0.08$ & $+0.04$ \\
matched label (the value) & $+17.33$ $[+13.91, +21.01]$ & $+26.05$ & $+11.89$ \\
both changed labels & $+9.96$ & $+10.48$ & $+13.10$ \\
another entry's swatch & $+0.10$ & $+0.04$ & $+0.09$ \\
background & $-0.01$ & $+0.23$ & $+0.14$ \\
shifted control & $+0.08$ & $+1.05$ & $+3.95$ \\
foreign swatch (another chart) & $+19.75$ & $+7.43$ & $+3.59$ \\
matched-swatch cosine & $0.9931$ & $0.9990$ & $0.9993$ \\
\bottomrule
\end{tabular}
\end{table}

The layer-wise readout sweep on all $224$ pairs produces a crossing at layer
$24$ of $36$ with an all-positions ceiling deviation of $0$, but the same HF
forward classifies only $221/224 = 0.9866$ donors correctly in the A--D decision set
against an exact criterion: three pairs that generate correctly under the
deployment backend on both prompt variants miss the argmax under the logit
interface, reproducibly (Appendix~\ref{app:casebook}).  The crossing is
therefore diagnostic only, the committee-transfer and row-identity arms on
these charts were not run on Qwen3-VL-8B, and real charts support the value
locus.

\subsection{Real Charts: Row-Identity Readout and Steering (Qwen2.5-VL-7B)}
\label{app:steer}

This study asks whether the row identity of Sec.~\ref{sec:control} can be used,
without access to the answer, to raise Qwen2.5-VL-7B's legend accuracy on the
real-chart pool.  Every split, readout definition, grid and selection rule was
fixed before any forward pass on this checkpoint.

\textbf{Headroom.}  Table~\ref{tab:steer0} gives the behavioral picture on all
$350$ pairs ($1{,}400$ questions: two forms $\times$ two prompts).  A
\emph{partner} error is a wrong answer equal to the other form's correct
letter, i.e.\ the swapped legend entry.  The headroom criteria (failing pairs
$\ge 0.15$, partner errors $\ge 0.30$ of wrong cells) pass.  The population
for the readout and steering measurements is defined by the HF clean forward over all $1{,}400$
cells (the same forward the intervention's clean condition runs) rather than
by the deployment backend, after the two interfaces agreed on only $124/128$
cells of a subsample (below the $0.98$ criterion, with prompt construction shared
code, pixel values byte-identical across backends, and the four
disagreements near-ties on the bf16 logit grid).  On the full population
they agree on $1{,}382/1{,}400$ cells with identical accuracy to four
decimals, and the headroom criteria re-pass there ($0.383$, $0.388$).  On this
checkpoint the $768 \times 576$ canvases resolve to a $21 \times 27$ grid of
$567$ visual tokens.  Of the $350$ items, $349$ clear the grid-dependent audits (one
ring shares a token with a swatch), giving $134$ error pairs ($44$ calibration,
$90$ held-out, split by hash order) and $215$ survivor pairs.

\begin{table}[!ht]
\centering
\footnotesize
\setlength{\tabcolsep}{4pt}
\caption{Headroom on the $350$-pair real-chart pool.  Qwen3-VL-8B is the
existing record re-typed with the same analyzer.  Qwen2.5-VL-7B is shown under
the deployment backend and under the HF forward that defines the population
for the readout and steering measurements.}
\label{tab:steer0}
\begin{tabular}{@{}lccc@{}}
\toprule
 & Qwen3-VL-8B & Qwen2.5-VL-7B (dep.) & Qwen2.5-VL-7B (HF) \\
\midrule
Accuracy ($1{,}400$ questions) & $0.7707$ $[0.7314,0.8071]$ & $0.7386$ $[0.6964,0.7786]$ & $0.7386$ \\
Joint survival ($350$ pairs) & $227/350 = 0.6486$ & $219/350 = 0.6257$ & $216/350 = 0.6171$ \\
Failing pairs & $0.3514$ & $0.3743$ & $0.3829$ \\
Wrong cells & $321$ & $366$ & $366$ \\
Partner errors (of wrong) & $119 = 0.3707$ & $143 = 0.3907$ & $142 = 0.3880$ \\
$2\times2$: both/base/donor/neither & $227/37/20/66$ & $219/22/27/82$ & $216/26/27/81$ \\
Prior-attributable bound & $0.0486$ & $0.0000$ & $0.0000$ \\
\bottomrule
\end{tabular}
\end{table}

\textbf{Readout.}  The row-identity deltas are the answer-control cache for this
checkpoint, estimated answer-agnostically by cyclic shift over $500$ synthetic
contexts per family.  For an image, the per-image mean over the four entries'
swatch tokens is subtracted, the matched swatch's residual is projected onto the
spatially averaged row-identity deltas, and the slot with the largest projection is
read out.  The layer window was swept on the calibration manifests only.
Validity on the synthetic $192$-pair held-out sets: $1.000$ in both families (chance
$0.25$), every window near ceiling, window selected as all layers.  On real
charts the vertical deltas were transported exactly as specified in advance and
never tuned (spatial mean over the $3\times3$ lattice, broadcast to each
chart's equalized swatch tokens).  The averaged deltas are mutually
anti-correlated as in the source study (mean cosine $-0.266$, max positive
$0.278$).  Readout accuracy for the matched entry is $0.9326$
$[0.8977, 0.9628]$ over $215$ survivor pairs and $0.8545$ $[0.7948, 0.9105]$
over $134$ error pairs.  Recorded before the steering measurement: the prediction that
amplification would fall below its criterion, because the readout already
names the correct row on most wrong cells.

\textbf{Steering.}  A hook adds to the residual stream at the matched swatch's
tokens in a layer window.  Arm A (primary): $\alpha$ times the projection of
the model's own residual onto the delta span.  Arm A2: the same operation at
all four swatches, using no site information.  Arm B: $\alpha \cdot
(\Delta(k^\ast) - \bar{\Delta})$ with $k^\ast$ from the readout.  Controls, all
scored on emitted first-token accuracy: clean, a norm-matched random
direction, a random subspace of matched norm (A) or slot-permuted reinforcement
(B), and the reversed sign.  Grid $\alpha \in \{0.5, 1, 1.5, 2, 3\}$ $\times$
nine windows (all layers plus six-layer windows at stride three), selected on
the $44$ calibration pairs (clean $0.3011$) by treatment minus the strongest
control, then confirmed once on the $90$ held-out pairs ($360$ cells, clean
$0.3250$, Table~\ref{tab:steer2}).  At $\alpha = 1$ the added vector is
$8$--$20\%$ of the residual norm, the same order as the successful flip
injection on this checkpoint.  Criteria: (i) gain $\ge 0.10$ absolute with CI lower
$> 0$, (ii) treatment minus strongest control CI lower $> 0$, (iii) survivor accuracy
$\ge 0.98$ under the selected configuration, and (iv) reversed sign below treatment.
Pair-clustered bootstrap, $10{,}000$ resamples.

\begin{table}[!ht]
\centering
\footnotesize
\setlength{\tabcolsep}{4pt}
\caption{Steering, held-out confirmation on $90$ error pairs ($360$ cells), clean
accuracy $0.3250$, one configuration per arm, selected on calibration.  Arm A
amplifies the model's own identity at the matched swatch (primary), Arm A2
does so at all four swatches, and Arm B reinforces the slot the readout names.
Brackets are pair-clustered $95\%$ CIs.}
\label{tab:steer2}
\footnotesize
\setlength{\tabcolsep}{3.5pt}
\begin{tabular}{@{}lccc@{}}
\toprule
 & Arm A & Arm A2 & Arm B \\
\midrule
Configuration & $\alpha\,0.5$, L9--14 & $\alpha\,0.5$, L9--14 & $\alpha\,0.5$, L6--11 \\
Treatment & $0.3361$ & $0.3444$ & $0.3306$ \\
Norm-matched random & $0.3278$ & $0.3389$ & $0.3361$ \\
Subspace / slot-permuted & $0.3194$ & -- & $0.3083$ \\
Reversed sign & $0.3222$ & $0.3389$ & $0.3000$ \\
Gain vs.\ clean (criterion $0.10$) & $+0.0111$ & $+0.0194$ & $+0.0056$ \\
\quad $95\%$ CI & $[-0.0194,+0.0389]$ & $[-0.0222,+0.0611]$ & $[-0.0306,+0.0417]$ \\
vs.\ strongest control & $+0.0083$ & $+0.0056$ & $-0.0056$ \\
\quad $95\%$ CI & $[-0.0194,+0.0333]$ & $[-0.0361,+0.0472]$ & $[-0.0444,+0.0306]$ \\
Survivors (criterion $0.98$) & $0.9872$ & $0.9779$ & $0.9721$ \\
\bottomrule
\end{tabular}
\end{table}

The primary arm is a valid null: every capability and instrument check passed,
the zero-delta self-check was exact, the grid was complete ($45/45$
configurations on an identical cell set), and calibration and held-out pairs
are disjoint.  The calibration surface is itself informative: in every arm the
maximum sits at the smallest $\alpha$ and accuracy falls close to monotonically
as $\alpha$ grows (Arm A from $0.3466$ at $\alpha = 0.5$ to $0.2159$ at $\alpha
= 3$, and Arm B to $0.1705$), against a clean $0.3011$: a perturbation, not a weak
repair signal.  The two secondary arms harm survivors ($19/860$ and $24/860$
cells) and are reported as such with no re-selection.  Arm A2 answers the
site-oracle objection in the only available direction: the identical operation
with no privileged information produces the same nothing.  An optional
committee-boost stage was not run, because on most wrong cells the
readout below already names the ringed series' entry.

\textbf{Error anatomy (exploratory, with no criterion and no new forward).}  Each
wrong cell among the $134$ error pairs was decomposed from the readout records
and the clean scoring, asking whether the readout names the ringed series'
entry and whether the emitted letter is the label currently at the entry the
readout named.  Of $366$ wrong cells, $311$ ($0.850$) decode as the
correct row at the swatch and answer another entry's label, $16$ ($0.044$) read a
wrong entry and answer it, and $39$ ($0.107$) read a wrong entry and answer yet
another.  Licensed: a readout estimated on synthetic legends decodes the
row identity on real charts, and amplifying it does not repair the errors.
Not licensed: causal transport of the identity across
layouts (Appendix~\ref{app:mechanism:binding}), that the identity guides
the real-chart answer, anything about Qwen3-VL-8B, or steering interventions
in general.

\subsection{One Table Across Settings}
\label{app:tables:retrieval}

Table~\ref{tab:retrieval} is the numeric companion to the claim ledger
(Table~\ref{tab:ledger}): one row per result, one column per setting.

\begin{table}[!ht]
\centering
\caption{The retrieval mechanism across settings.  Entries are relative
recovery in percent of the margin, and slashes separate the two
visual families.  The Qwen3-VL patch cells are the $64$-pair discovery split,
which is why they differ from the $192$-pair confirmation split of
Table~\ref{tab:replication} ($.04/.02$ and $23.8/12.0$).  Both are reported and
neither replaces the other.  Dashes mark arms that were never run.
\textbf{Columns are not comparable to one another}: recovery is normalized by
each checkpoint's own clean margin span, which differs by $2.7\times$
between the two Qwen models (Appendix~\ref{app:protocols:estimand}).  The
row-identity rows give the injection's recovery beside its norm-matched random
control (slot-permuted controls and CIs are in Tables~\ref{tab:ext7},
\ref{tab:qwen25binding} and \ref{tab:gemma}, and on gemma-3 the injection does not
separate from the random control).  The flip row is the answer-control study
(Table~\ref{tab:flip}), and the Qwen2.5-VL pilot form gave $24/60\%$.}
\label{tab:retrieval}
\small
\setlength{\tabcolsep}{4pt}
\begin{tabular}{@{}lcccc@{}}
\toprule
Result & Qwen3-VL-8B & Qwen2.5-VL-7B & gemma-3-12b-it & Real charts \\
\midrule
Key (symbol) patch & $.08/.04$ & $.05/{-}.04$ & $.04/{-}.15$ & $-.10$ \\
Value (label) patch & $26.1/11.9$ & $74.8/48.2$ & $87.0/92.6$ & $+17.3$ \\
Label at key, any layer & $<.53$ & $<2.28$ & -- & -- \\
Readout crossing & L24/36 & L24/28 & L29/48 & -- \\
Committee top-8 (out of family) & $80.9$ & $76.1$ & $77.0$ & -- \\
Row identity $\Delta$ at the key & $2.98/1.84$ & $34.1/54.0$ & $3.80/8.53$ & -- \\
\quad norm-matched random control & $0.10/0.15$ & $1.24/1.65$ & $4.47/8.00$ & -- \\
Predicted flips (\%), calibrated & $0.0/0.0$ & $68.2/87.5$ & -- & -- \\
\bottomrule
\end{tabular}
\end{table}

\section{Probing on Natural Benchmarks}
\label{app:probing}

The inference from decodable to used is made most often on pre-answer states
over natural benchmarks, in the hope that a VLM's states know what it cannot
see, so we ask the paper's question there as well.  Decodability and
transferability are established representationally.  Use is bounded
\emph{behaviorally} (by what the signal predicts about the model's own errors
and by what a verifier can do with it), because no intervention along the axis
exists in this setting.  The four model families are Qwen3-VL-8B
\citep{qwen2025qwen3vl}, LLaVA-OneVision-7B \citep{li2024llavaonevision},
Idefics3-8B-Llama3 \citep{huggingfacem4_idefics3}, and InternVL3-8B
\citep{zhu2025internvl3}.  Appendix~\ref{sec:boundary} gives the results.
The subsections after it give the designs, the full tables, and the two
behavioral directions the program ran beside them.

\subsection{Main Results}
\label{sec:boundary}

\textbf{An accessibility axis is decodable and transfers.}  Varying only
the pixels (five blur and five downscale levels plus a blank floor, with item,
question, options and token layout fixed), a pre-answer Qwen3-VL-8B
\citep{qwen2025qwen3vl} state decodes the ladder well, and the feature precedes
answer generation, so answer-text leakage cannot explain it
(Appendix~\ref{app:probing:ladder}).  The signal generalizes: across four model
families and five benchmarks, a probe trained on one operator and tested on the
other clears its bound in $37$ of $40$ cells.  A third operator, Gaussian
noise, breaks transfer cleanly, so the axis is a \emph{low-pass} accessibility
axis rather than corruption invariance.  Decodability and transfer come apart
here as well: Idefics3 posts the highest $R^2$ on all five benchmarks and
accounts for all three non-transferring cells, so here
decodability is a manipulation check rather than the result.

\textbf{The axis is the vision encoder's feature.}
Blur and downscale share a low-pass signature, so the baseline is a probe over
statistics designed to capture it (Laplacian variance, mean gradient
magnitude, FFT high-frequency energy ratio and a $32{\times}32$ grayscale
thumbnail) through the identical probe class, pipeline, folds and held-out
items (Appendix~\ref{app:probing:ladder}).  The model feature beats it in every
transferring cell with paired bootstrap CIs excluding zero
(Fig.~\ref{fig:transfer}).  A second comparison locates the advantage: a connector-token baseline (the state at the vision--language boundary,
before any language-model computation) matches or exceeds the later prompt
state.  The axis is an image-quality feature computed by the vision encoder
that survives into the residual stream, not knowledge the language model
constructed about its own perception.  The probe is reading the encoder.

\textbf{The axis predicts none of the item-level errors.}  Predicting the
item-level accuracy loss after removing per-condition means (five benchmarks,
$250$ base items, sixteen sampled paths per degraded view) is null on all
five.  The null is not a weak probe: a capacity sweep on the sibling
residual-accuracy target finds signal, and it decomposes into a
question-difficulty prior, which survives blanking the image, or into
perceiving the answer itself: on POPE the ground-truth answer decodes from the
sighted state at $\auroc$ $0.979$ against $0.591$ blind.  Predicting
correctness by perceiving the answer is not self-knowledge.

\textbf{Hidden states never beat matched observable evidence.}  A verifier reading
hidden states should beat one reading only observable evidence if those states
carry privileged evidence about the model's own errors.  Our matched comparison
holds training data, splits, capacity and multimodal access equal: a
\emph{policy-latent} verifier reads the answering model's internal states, an
\emph{output-only} verifier the image, step text and observable probability
features.  On a controlled factorial corpus the two are indistinguishable while
both beat text- and probability-only baselines: parity, not a floor
effect.  On natural on-policy paths the policy latent is significantly
\emph{worse} at step-level grounding diagnosis and ties on reasoning diagnosis
and selection, and the equal-budget repair comparison does not separate them
(Appendix~\ref{app:probing:gpr}).  On Qwen3-VL-8B the policy latent never beats
matched observable evidence.

\textbf{Relation to the legend task.}  Decodable, transferable, written by the
encoder, carrying nothing item-level about the model's own errors: that is the
pattern of Secs.~\ref{sec:key}--\ref{sec:mechanisms}, measured where the
inference is made in practice.  This setting cannot install a different value of the axis and
certify that it arrived, so the usability judgment rests on
prediction rather than intervention.  Certification needs a representation
whose content can be rewritten exactly and read back, which the legend task
provides.

\subsection{Path Selection and Vision Ablation}
\label{app:probing:latentselect}

Sampling $16$ reasoning paths per question and probing correctness from
generated-token states, a text-state probe reaches best-of-$N$ accuracy
$0.7455$ on HallusionBench, above majority voting ($0.7266$).  Adding visual
and cross-modal summaries does not help ($0.7371$).  Removing the image before
generation lowers best-of-$N$ by $0.339$ ($[0.325, 0.354]$), so vision's causal
role is large, but a proposed perception-versus-reasoning differential
\emph{changes sign} under answer-format and within-benchmark controls: the
cross-dataset axis was confounded with dataset identity and answer format, the
class of confound the within-item degradation design below removes by
construction.  Four increasingly strict tests reject the fallback that the
model is uniquely blind to \emph{confident} visual errors: (i) sighted-versus-blind
answer agreement does not detect wrong answers on hallucination tasks,
(ii) sighted-minus-blind probe confidence adds nothing beyond sighted confidence,
(iii) conditioned on the model's own answer, perception errors separate no worse
than reasoning errors, and (iv) on questions where at least $13$ of $16$ paths
agree, confident-wrong cases become \emph{easier} to separate ($\auroc \approx
0.97$--$0.98$ on MMBench).

\subsection{Accessibility Axis: Decodability and Transfer}
\label{app:probing:ladder}

\begin{figure}[!ht]
\centering
\includegraphics[width=\textwidth]{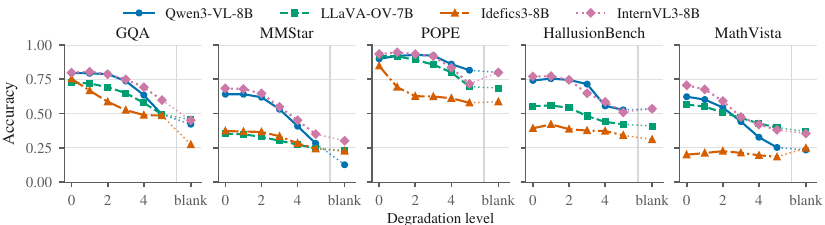}
\caption{The within-item degradation ladder, averaged over blur and downscale.
Only pixels change across a row, and every model--benchmark pair falls toward
the blind floor (right of the rule, uniform gray image).  On $8/20$ pairs
accuracy first rises over the gentlest one or two rungs, by at most $0.03$,
before it falls.  On $5/20$ pairs
the floor sits slightly \emph{above} the last rung (most visibly InternVL3 on
POPE, $+0.083$), so a heavily degraded image can actively mislead.}
\label{fig:ladder}
\end{figure}

\begin{figure}[!ht]
\centering
\includegraphics[width=\textwidth]{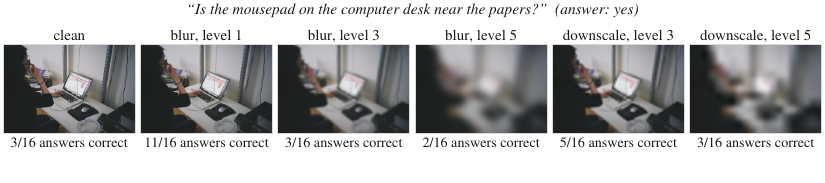}
\caption{One real item of the ladder (the first GQA item of the evaluation
file, on Qwen3-VL-8B with $16$ sampled answers per level).  The degradation is plain
in every panel, and the model's answers do not track it: this is the item-level gap
the bound of Appendix~\ref{sec:boundary} measures over all items.}
\label{fig:photo}
\end{figure}

Table~\ref{tab:decodability} gives the full decodability grid for the
degradation ladder of Appendix~\ref{app:stimuli:ladder}: four model families
$\times$ five benchmarks, pre-answer states, held-out probes with
GroupKFold by base item.  Figure~\ref{fig:ladder} shows the behavioral ladder
the grid is decoded from, and Fig.~\ref{fig:photo} one item of it.

\begin{figure}[!ht]
\centering
\includegraphics[width=0.8\textwidth]{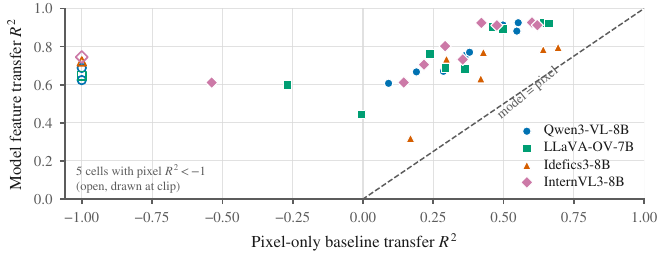}
\caption{Cross-operator transfer: a probe trained on one degradation operator,
tested on the other, on held-out base items.  The $37$ transferring cells of
the $40$ are drawn, and every one lies above the identity line: the internal
state beats the matched classical pixel probe run through the same pipeline,
folds, and held-out rows.  Cells whose pixel baseline collapses below
$R^2=-1$ are drawn open at the clip boundary.}
\label{fig:transfer}
\end{figure}

\textbf{Pixel baseline.}  The matched control is a probe over classical
low-pass statistics chosen to be the strongest cheap explanation of this
manipulation: Laplacian variance, mean Sobel gradient magnitude, FFT
high-frequency energy ratio (one minus the fraction of shifted spectrum mass
inside the central quarter-radius box), and a $32{\times}32$ grayscale
thumbnail, concatenated into a $1{,}027$-dimensional feature and run through
the identical probe class, ridge penalty, GroupKFold folds, and held-out items
as the model feature.  Cells where its $R^2$ collapses below $-1$ are
extrapolation failures on held-out base items, not a missing baseline.  The
transferring ones among them are drawn clipped in Fig.~\ref{fig:transfer}.

\begin{table}[!ht]
\centering
\caption{Pre-answer decodability of the degradation ladder: the last prompt
token's hidden state at median depth (layers $21$, $16$, $19$ and $16$ in column
order), from the full-resolution extraction Fig.~\ref{fig:transfer} reads.
$R^2$ predicts the imposed level, and AUROC separates high- from low-access views.
Every cell is a held-out probe with GroupKFold by base item.}
\label{tab:decodability}
\small
\setlength{\tabcolsep}{3.2pt}
\begin{tabular}{@{}lcccccccc@{}}
\toprule
 & \multicolumn{2}{c}{Qwen3-VL-8B} & \multicolumn{2}{c}{LLaVA-OV-7B} & \multicolumn{2}{c}{Idefics3-8B} & \multicolumn{2}{c}{InternVL3-8B} \\
\cmidrule(lr){2-3}\cmidrule(lr){4-5}\cmidrule(lr){6-7}\cmidrule(lr){8-9}
Benchmark & $R^2$ & AUC & $R^2$ & AUC & $R^2$ & AUC & $R^2$ & AUC \\
\midrule
GQA & 0.982 & 1.000 & 0.954 & 1.000 & 0.962 & 1.000 & 0.973 & 1.000 \\
MMStar & 0.901 & 0.999 & 0.809 & 0.997 & 0.856 & 0.999 & 0.810 & 0.997 \\
POPE & 0.982 & 1.000 & 0.958 & 1.000 & 0.965 & 1.000 & 0.974 & 1.000 \\
HallusionBench & 0.918 & 1.000 & 0.816 & 1.000 & 0.819 & 0.997 & 0.883 & 1.000 \\
MathVista & 0.861 & 0.998 & 0.761 & 1.000 & 0.791 & 0.996 & 0.776 & 0.999 \\
\bottomrule
\end{tabular}
\end{table}

Three structural facts qualify the grid.  Transfer, not decodability, is the
claim: a probe trained on one operator (blur) and tested on the other
(downscale) clears its bound in $37$ of $40$ cells, and beats the matched
pixel-only probe in all $37$ transferring cells (paired bootstrap CIs
excluding zero).  Decodability dissociates from transfer: every model decodes
the imposed level ($R^2$ $0.76$--$0.98$, AUROC $\ge 0.996$), and the model that
fails to transfer is not the one that decodes worst: all three non-transferring
cells are Idefics3's, which ranks second or third on every benchmark.  The
axis is low-pass, not corruption-general: a third operator (Gaussian noise)
breaks transfer cleanly on MathVista in all four directions despite a usable
accuracy range, so the supported claim is a low-pass accessibility axis,
already present at the vision--language connector (a connector-token baseline
matches or exceeds the later prompt state).

The decisive negative is item-level: predicting the item-level accuracy loss
$\acc(\mathrm{clean})-\acc(\mathrm{degraded})$ after removing per-condition
means (five benchmarks, $250$ base items, $3{,}750$ degraded views, $16$ paths
per view) is null on all five (best connector residual: GQA $R^2 = 0.031$,
CI $[-0.089, 0.094]$).  The null is not a weak probe: a capacity sweep on the
sibling residual-accuracy target does find signal, but it decomposes into a
question-difficulty prior (it survives blanking the image) or into perceiving
the answer itself (on POPE the ground-truth answer decodes from the sighted
state at $\auroc$ $0.979$ versus $0.591$ blind).  Predicting correctness by
perceiving the answer is not self-knowledge.

\subsection{Matched-Verifier Comparison}
\label{app:probing:gpr}

If hidden states carried privileged evidence about the model's own errors, a
verifier reading them should beat one reading only observable evidence when
everything else is matched.  Reasoning traces on GQA decompose into
\textsc{observe} and \textsc{infer} steps supervised by factorized
counterfactuals built from executable ground truth (scene graphs and
programs): each correct path yields a same-style, same-length quadruple
$\{$\texttt{OK}, \texttt{V} (one visual fact falsified, valid inference
preserved), \texttt{R} (facts kept, one logical operator flipped), \texttt{VR}
(both)$\}$, with text-identical image-swap pairs and image-identical
inference-swap pairs, answer correctness and error position balanced, and
splits image-disjoint.  The corpus runs to hundreds of thousands of quadruples
across query, multi-step and five-family factorial generations, with schema,
executor, image-existence and checksum audits at zero errors.  The \emph{policy-latent} verifier reads the answering
model's internal states (sighted replay, blank replay, their difference), and the
\emph{output-only} verifier reads the image, step text and observable
probability features, with the same training data, splits, capacity and multimodal
access.  On the controlled factorial corpus ($20{,}000$ paths, $75{,}220$
steps) the two are indistinguishable at near-ceiling (grounding $\auroc$
difference $+0.00040$, CI $[-0.00162, +0.00317]$) while both clearly beat
text- and probability-only baselines: parity, not a floor effect.  On
$6{,}400$ natural on-policy paths, scored with the controlled-set checkpoint
without retraining or re-thresholding, the policy latent is significantly
\emph{worse} at step-level grounding diagnosis ($-0.1011$, $[-0.1247,
-0.0811]$), tied on reasoning diagnosis and best-of-$N$ selection, and
equal-budget typed repair shows no latent advantage ($+0.0025$, CI crossing
zero, Table~\ref{tab:gpr}).  Both verifiers route ${\sim}88\%$ of natural paths to ``no repair
needed'', so the repair comparison is underpowered for equivalence and is
reported as such.

\begin{table}[!ht]
\centering
\caption{Matched policy-latent versus output-only verifier comparison
(Qwen3-VL-8B).  The two AUROC rows and the typed-repair cell are differences,
policy minus output-only.  The path-level row gives the two levels themselves,
policy then output-only.  A dash marks an arm that does not exist in that
setting.}
\label{tab:gpr}
\small
\begin{tabular}{@{}lll@{}}
\toprule
Metric & Controlled & Natural paths \\
\midrule
Grounding AUROC & $+0.00040$ & $-0.1011$ \\
Reasoning AUROC & $-0.00002$ & $-0.0208$ \\
Path-level score & F1 $0.9397/0.9410$ & BoN $0.6100/0.6038$ \\
Typed repair & -- & $+0.0025$, CI $\ni 0$ \\
\bottomrule
\end{tabular}
\end{table}

\subsection{A Terminated Behavioral Direction}
\label{app:probing:topology}

A counting task that varied connectedness (connected components against item
counts) produced directionally consistent negative shifts across four stimulus
redesigns, but each version failed a neutrality control (off-target gray lines
themselves shifted counts), and the independent confirmation of the derived
scaffold-correction effect came out directionally consistent yet below both
magnitude criteria ($S = -0.0560$ against $-0.07$, accuracy gain $+0.0321$
against $+0.05$).  No activation patch was run and no criterion was relaxed.
The direction is kept in the record as what fixed criteria do to a real but
sub-threshold effect.

\section{Validity Checks That Rejected Something}
\label{app:casebook}

A check that never rejects anything demonstrates nothing.  Table~\ref{tab:checks}
lists every case in the program in which a capability criterion, an instrument
check, a guard or a scored prediction rejected a model, a task size, an
instrument, a run or a sentence, with what it removed and where the record is.
Three rules govern their reading: (i) a rejected model or task size is never read
as a mechanism result, (ii) an instrument that fails its own validity check is
never read as a negative finding, and (iii) a correction made after a number was
seen is disclosed as such.  Nothing in the main text depends on a reader
accepting this appendix on trust.

\begingroup
\setlength{\tabcolsep}{3pt}
\footnotesize
\begin{longtable}{@{}>{\raggedright\arraybackslash}p{2.5cm}
                    >{\raggedright\arraybackslash}p{6.2cm}
                    >{\raggedright\arraybackslash}p{4.3cm}@{}}
\caption{What the validity checks caught.  ``Removed'' names the claim, model,
run or wording the check took out of the paper.}
\label{tab:checks}\\
\toprule
Check & What it caught & Removed \\
\midrule
\endfirsthead
\multicolumn{3}{@{}l}{\emph{Table~\ref{tab:checks}, continued.}}\\
\toprule
Check & What it caught & Removed \\
\midrule
\endhead
\midrule
\multicolumn{3}{r@{}}{\emph{continued on the next page}}\\
\endfoot
\bottomrule
\endlastfoot

\multicolumn{3}{@{}l}{\emph{Capability criteria}}\\
\midrule
Behavioral screen, scale &
Qwen3-VL-4B fails two cells (worst accuracy $0.9423$, pair consistency
$0.8993$), and 2B fails everything including parse (down to $0.6250$).  The failure
is monotonic in scale. &
Both models from causal work.  Nothing about their mechanisms is concluded. \\

Behavioral screen, third family &
Idefics3-8B-Llama3 ($32$ layers) parses $1.0000$ on all $9{,}216$ items but
misses accuracy on every cell (worst $0.7474$, pair consistency $0.5807$).
Ovis1.6-Gemma2-9B ($42$ layers) emits chain-of-thought and never reaches a letter within $8$ tokens. &
Both as third-family candidates.  The absolute-versus-relative depth question
waited for gemma-3. \\

Behavioral screen, size 16 &
Vertical accuracy $0.5677$ $[0.5356, 0.5998]$, consistency $0.4575$, flip
$0.6675$, worst stratum $0.3750$.  Not a backend accident ($128$-cell HF recheck
$0.96875$ agreement) and not a manifest defect. &
Every size-16 mechanism arm.  Scope bounded at eight entries. \\

Neutrality control, topology task &
A counting task varied connectedness.  Every redesign failed a neutrality or
capability control (off-target gray lines shifted counts), and the derived
correction missed both magnitude criteria on independent confirmation
($S = -0.0560$ vs.\ $-0.07$). &
The task family.  No patch was ever run. \\
\midrule
\multicolumn{3}{@{}l}{\emph{Interface agreement}}\\
\midrule
vLLM--HF agreement, Idefics3 &
$83.38\%$ item-level agreement.  On a vLLM-selected subset the HF argmax
contradicted the model's own answer on 4--5 of 64 pairs, leaving the estimand
undefined.  Re-deriving the subset from HF gives $0.8919$, below the $0.90$
floor by $0.0081$. &
An exploratory scan tier, with two scan outputs kept on disk, never analyzed.
Agreement $\ge 0.98$ became a precondition for any new checkpoint, and the
tier's near-tautological consistency clause is recorded as a wording defect. \\

Exact argmax, real-chart sweep &
$221/224 = 0.9866$ donors classified correctly in the A--D set under the logit
interface although all three failing pairs (\texttt{car-ecd-ecd10k-004647},
\texttt{-005456} and \texttt{-006770}, with argmax-minus-truth logit $+3.00$, $+0.25$ and
$+1.00$) generate correctly under the deployment backend (reproduced in three
reruns, the first shown in Fig.~\ref{fig:stim-ecd}). &
The committee and binding arms on real charts (Qwen3-VL).  The layer-24 crossing
is diagnostic only. \\

Agreement criterion, real-chart steering &
$124/128 = 0.9688$ against $0.98$.  The four disagreements are near-ties on the
bf16 grid. &
The vLLM-selected population: the study's population is the HF forward that
measures the intervention ($1{,}382/1{,}400$ agreement), and the bridge is
retired program-wide. \\
\midrule
\multicolumn{3}{@{}l}{\emph{Instrument checks}}\\
\midrule
Binding-ID positive control (i) &
A structurally analogous MCQ control (\texttt{A) star B) hexagon \dots}) lets
the model bind by position and cannot certify the instrument.  The substituted
control failed. &
The first estimator.  The control the protocol specified was built
(prose-separated bindings, names crossed with slots). \\

Binding-ID positive control (ii) &
The faithful estimator, certified on the published task, failed its visual
positive control against a $20\%$ criterion inherited from position-basis patching.
Context freezing costs the reference operation $3.2\times$
($26.05\% \to 8.11\%$). &
That criterion.  Criteria were re-fixed as fractions of the same-run reference
and confirmed on held-out pairs and an untouched family.  ``Ceiling'' was
later narrowed to ``reference'': the reference operation is one-sided and was
exceeded $1.70\times$ in one family. \\

Window-restricted ratio &
A windowed row-identity intervention clears a $0.40$ fraction at $1.04$ only
because the window handicaps the reference $6\times$ and the primary
$1.7\times$.  The absolute effect falls from $1.84\%$ to $1.09\%$. &
The windowed ratio as a criterion. \\

Non-collinearity, size 8 &
The slot-permuted control is collinear with the correct delta (max $|\cos|$
$0.8379$ / $0.8195$ against $<0.75$), reproduced exactly on separate GPUs. &
Any binding conclusion at size 8, in either direction. \\

Probe convergence &
Standardizing before PCA but not after left $119$ of ${\sim}570$ logistic fits
at the iteration cap.  A non-converged probe underestimates decodability, i.e.\
biases toward the convenient verdict. &
The run.  The re-run reports zero non-converged folds. \\

Simulated null for an equivalence bound &
A ``label absent at every interface'' bound of $0.30$, calibrated for one
interface but applied as an intersection over $38$, was cleared by pure noise
in only 1 of 5 seeds. &
The bound moved to $0.33$ before any real feature was probed (disclosed as a
loosening), and zero of $38$ interfaces fell below it. \\

Shifted control geometry &
The two families' probe verdicts disagreed only because a shifted control lands
inside the legend-row band in one layout and outside it in the other.  A
fixed-grid map that flattened by construction is kept as an analysis error. &
Any specificity claim in either direction.  The specificity rule, which tested
significance without a magnitude floor, is recorded as defective and was not
repaired after the fact. \\
\midrule
\multicolumn{3}{@{}l}{\emph{Guards and scoring corrections}}\\
\midrule
Absolute-cosine gate &
Two runners implemented ``not collinear'' as max absolute cosine $<0.5$, which
flags the anti-correlated pattern that validated the control (mean cosines
$-0.268$ / $-0.202$).  One family was wrongly blocked on a $-0.5374$ slot
difference. &
The premature invalid labels.  The gate reads max positive cosine $<0.50$,
corrected before any causal forward. \\

Analyzer stricter than its criterion &
A flip-calibration cell with clean baselines $63/64$ and $64/64$ was rejected by
an analyzer demanding exact $1.00$, which the protocol never required.  It
re-scores at accuracy $0.9922$, consistency $0.9844$. &
The over-strict rule, before any configuration was selected.  Grid-completeness
guards added. \\

``Already donor'' is not a flip &
The first flip scorer counted a donor-letter output as a flip even when the
baseline already emitted it. &
That scoring.  A flip requires the token to change from baseline and equal the
predicted letter.  No selection changed. \\

Geometry guard, gemma-3 shard &
A control-equalization rule could expand a control mask into the primary
region on the $48$-px grid.  The guard stopped it at record $15$. &
Fourteen records, quarantined.  Equalization restricted to positions outside
primary and changed regions. \\

Hook placement &
Spurious recovery at layers 0--2 (DeepStack features are added after those
layers, the hook fired before) and a final-layer mismatch (post-norm state vs.\
pre-norm hook). &
Both checks replaced by stronger deterministic ones.  No primary estimand
touched. \\
\midrule
\multicolumn{3}{@{}l}{\emph{Audits and scored predictions}}\\
\midrule
Analysis-code audit &
Four gate-completeness gaps in eleven scripts (an unwired supplementary null, an
ungated ceiling check, a silent \texttt{defaultdict}, and a coverage guard skipping
a mid-list \texttt{nan}). &
Nothing: all analyses re-run, zero of ten verdicts changed, six regression
tests added. \\

Purpose retracted &
The difficulty ladder's mechanism-under-failure purpose: its errors are
upstream of the mechanism, the estimand is undefined on failed pairs, and the
subset would be selected on the dependent variable. &
That purpose.  The color control stands. \\

Concession clause &
Cross-family transport fixed in advance the sentence to withdraw under each
outcome, and the outcome required withdrawing ``abstract''. &
``Abstract row identity'' became ``layout-specific row identity'' throughout. \\

Predictions scored &
The second-model gate was predicted to fail and passed at $1.0000$ (a stale
cross-reference in the prediction text is preserved verbatim and corrected in
place).  The Qwen2.5-VL
row-identity magnitude was predicted smaller and came out $11$--$29\times$
larger.  A constant-freezing-cost prediction missed ($1.9\times$ vs.\
$3.2\times$).  The gemma-3 query-arm prediction was wrong in the model's favor.
The layer-24 deflation, the real-chart gate band and the steering null were
predicted correctly. &
Nothing.  The misses are kept beside the hits. \\
\end{longtable}
\endgroup

\section{Extended Limitations and Outlook}
\label{app:extended-discussion}

\textbf{New versus replication.}  Middle-depth assembly of the answer symbol by
sparse attention heads is reported for text-only models
\citep{lieberum2023does,wiegreffe2024answer} at closely matching relative depths,
and our destination side replicates that in a VLM.  That visual information
leaves the image tokens early for the readout position is the flow the
visual-token literature describes (Sec.~\ref{sec:related}).  The source side
is new: a content-only visual key, no addressable binding slot at its position,
a layout-bound binding code, and a separation dated to the vision encoder rather
than inferred from the language model: a value installed at the image tokens,
certified in place, and bypassed.  So is the handle: a train-free injection
that decides which legend entry the model reads.

\textbf{Limitations.}  The key null (no position-basis intervention at
the key moves the answer) is relative to that instrument.  A learned fixed-rank subspace at the key
\citep{geiger2024finding} leaves it intact on Qwen2.5-VL-7B
(Appendix~\ref{app:key:subspace}), within that class (linear, one layer at a
time, five layers, one checkpoint).  An edge-level path analysis
\citep{goldowskydill2023path,syed2024attribution} could still overturn it,
while patching every position the label reaches
leaves the null intact, holds when the donor value is re-imposed at every
layer so that it cannot be overwritten, and locates the carrier elsewhere
(Sec.~\ref{sec:key}).  The chain closes on one checkpoint: Qwen2.5-VL-7B
carries the probe, the certified install, the readback and the emitted-answer
control.  Qwen3-VL-8B carries the same first half and gemma-3 the certificate.
Behavioral control does not transfer across checkpoints
(Sec.~\ref{sec:extensions}).  Recovery is normalized by each model's own
margin span, so magnitudes do not compare across checkpoints, and the
equivalence bound is an absolute number applied to a model-relative quantity.
Behavioral criteria and mechanism forwards use separate inference stacks.
Agreement is measured and gated, and every causal measurement is
within-harness against a baseline recomputed there, so backend disagreement
cannot manufacture a recovery, only make a selection unrepresentative, which
is why the real-chart diagnosis operates through one interface
(Appendix~\ref{app:steer}).  The task is operation-specified retrieval on
four-entry legends: an abstract prompt scores $0.43$ on the same images
(Appendix~\ref{app:mechanism:study07}), and the binding instrument is valid
through four entries only.

\textbf{Conclusion.}  Does the model's answer run through what the probe
reads?  Where it can be tested by intervention, no: a decodable, verifiably
installable key value the encoder wrote is overwritten rather than read.  Over
natural benchmarks, where use can only be bounded by prediction, the pattern
is the same.  What the answer does run through (the legend rows at the
merger, a readout committee, a layout-specific row identity) was found by
intervention, replicates structurally across three model families, and on
Qwen2.5-VL decides what the model says.  On that one checkpoint the whole
sequence is measured.  The scope is operation-specified retrieval on three
checkpoints: head and layer indices are model-specific, causal binding
evidence is Qwen-only, and real charts support the value locus and carry a
readable row identity whose amplification does not repair the model's
errors.

\textbf{Outlook.}  The open directions are validity and use, not scale: (i) a
non-collinear binding instrument beyond four entries, (ii) a real-chart readout
criterion applied through one interface, (iii) an edge-level analysis at the key,
and (iv) whether the row identity is \emph{necessary} and not only sufficient.  Its
obvious control does not exist within the top $32$ principal components of
the symbol tokens: matched on removed energy, an in-span control
overlaps the identity, an orthogonal one cannot reach its energy, and we report
that removing the tested linear slot component leaves all $192$
answers correct in both layouts (Appendix~\ref{app:rebuttal:necessity}).
This component is not required to preserve these answers, while information
in other components or positions and recomputation remain possible.
The row identity is a handle on what
the model reads, and on Qwen2.5-VL-7B it acts through the readout
committee (Appendix~\ref{app:rebuttal:route}).  On real charts it is readable
at the swatches and amplifying it does not repair errors.  A chart-native row
direction moves a small share of answers to the predicted label
(Appendix~\ref{app:rebuttal:charts}), and whether the model's own identity
guides the real-chart answer is not established.

\section{Side Study: Base-Color Attraction in Geometry Judgments}
\label{sec:pbr}

This study shares the program's minimal-pair and patching methodology and
nothing else: different stimuli, a different task, a different claim, and a
single checkpoint (Qwen3-VL-8B).  No claim in the main text depends on it.  Its
cross-model failures are part of the capability record in
Appendix~\ref{app:casebook}.

Texture--shape conflict is classic for CNNs \citep{geirhos2019texture}.  The
causal VLM version uses rendered stimuli whose ground truth is the scene graph.
Two-image panels ask whether reference and candidate objects share the same 3D
shape.  The key pair reuses the identical wrong mesh, pose, camera, background
and environment lighting (HDRI) while changing only the candidate's
physically-based-rendering (PBR) material between shared and non-shared.  With
\emph{material-only} the condition sharing only the material (different mesh)
and \emph{neither} sharing nothing, the estimand is
$D=\acc(\mathrm{neither})-\acc(\mathrm{material\mbox{-}only})$.  Both conditions
have correct answer \textsc{different}, so a positive $D$ is an attraction
toward \textsc{same} created purely by the shared material.  Six design
iterations eliminated label validity, prompt semantics, presentation order,
view matching and mesh difficulty as confounds.  The first fully controlled
evaluation ($72$ audited Objaverse meshes \citep{deitke2023objaverse}, unseen
PBRs) gives $D=0.344$ $[0.253,0.434]$.  An independent new-pair, new-PBR,
new-pixel replication reproduces the different-mesh attraction,
$D_{\rm sym}=0.115$ $[0.088,0.142]$, but not the same-mesh component, so the
broad ``shared PBR damages geometry'' claim is rejected.  Rendering the same
pairs with single material channels attributes the effect to base color: full
PBR $D=0.128$, base color only $0.164$, microgeometry (normal/roughness) only
$0.056$, uniform clay $0$, with base color exceeding microgeometry by $0.090$
$[0.049,0.133]$: color and texture suffice, and complete material structure is
not necessary.  Patching the candidate-object visual tokens localizes the
effect: the final merger alone recovers $78.4\%$ $[70.2,\,85.5]$ on discovery
and $78.8\%$ $[70.8,\,85.4]$ on zero-overlap confirmation pairs, with
left-region, cross-unit and layer-misalignment controls passing and individual
DeepStack taps near zero.  Smaller Qwen3-VL scales and seven 7B--9B
alternatives fail same/different or response-format capability controls, so
the mechanism is one-checkpoint.  Those are invalid cross-model tests, not
negative replications.

\section{Models and Benchmarks}
\label{app:models}

Table~\ref{tab:models} lists every checkpoint the paper reports and where each
is used, and Table~\ref{tab:benchmarks} lists the benchmarks and data
sources.  The legend stimuli are generated for this paper
(Appendix~\ref{app:stimuli}).

\textbf{Checkpoints.}  All weights are the public releases, run without
fine-tuning: \texttt{Qwen/Qwen2.5-VL-7B-Instruct} \citep{bai2025qwen25vl},
\texttt{Qwen/Qwen3-VL-8B-Instruct}, \texttt{-4B-Instruct} and
\texttt{-2B-Instruct} \citep{qwen2025qwen3vl}, \texttt{google/gemma-3-12b-it}
\citep{gemma2025gemma3}, \texttt{HuggingFaceM4/Idefics3-8B-Llama3}
\citep{huggingfacem4_idefics3}, \texttt{AIDC-AI/Ovis1.6-Gemma2-9B}
\citep{aidc_ovis16}, \texttt{llava-hf/llava-onevision-qwen2-7b-ov-hf}
\citep{li2024llavaonevision}, \texttt{OpenGVLab/InternVL3-8B}
\citep{zhu2025internvl3}, \texttt{OpenGVLab/InternVL3\_5-8B}
\citep{wang2025internvl35}, \texttt{AIDC-AI/Ovis2.5-9B} \citep{lu2025ovis25}
and \texttt{allenai/Molmo-7B-D-0924} \citep{deitke2025molmo}.

\textbf{Visual tokens on the legend canvas.}  The three checkpoints that pass
the legend task's behavioral screen see the $768{\times}768$ canvas as
different grids.  Qwen2.5-VL-7B resizes it to $756$\,px and emits $729$ merged
tokens ($27{\times}27$, $28$\,px each), so symbol boundaries do not fall on
token boundaries.  Qwen3-VL-8B emits $576$ ($24{\times}24$, $32$\,px each),
and three DeepStack taps add the features of encoder blocks $8$, $16$ and $24$
to the first three language-model layers (Appendix~\ref{app:protocols:sites}).
gemma-3-12b-it emits $256$ ($16{\times}16$ after pooling), with pan-and-scan
off.

\begin{table}[!ht]
\centering
\caption{Checkpoints reported in the paper.  Encoder: family, transformer
blocks and patch size.  Language model: backbone and number of layers.  The
Qwen3-VL connectors add DeepStack taps from three encoder blocks.  The
first three pass the legend task's behavioral screen and carry the mechanism
results.  The screens are the legend task's
(Appendix~\ref{app:tables:gates}) and the geometry side study's
(Appendix~\ref{sec:pbr}).}
\label{tab:models}
\footnotesize
\setlength{\tabcolsep}{3pt}
\begin{tabularx}{\textwidth}{@{}ll>{\raggedright\arraybackslash}Xl>{\raggedright\arraybackslash}X@{}}
\toprule
Model & Vision encoder & Connector & Language model & Used in \\
\midrule
Qwen2.5-VL-7B & ViT, 32, 14\,px & $2{\times}2$ patch merger & Qwen2.5-7B, 28 & Secs.~\ref{sec:key}--\ref{sec:extensions} (primary) \\
Qwen3-VL-8B & ViT, 27, 16\,px & $2{\times}2$ patch merger & Qwen3-8B, 36 & Secs.~\ref{sec:key}--\ref{sec:extensions}, App.~\ref{app:probing}, \ref{sec:pbr} \\
gemma-3-12b-it & SigLIP, 27, 14\,px & $4{\times}4$ pooling, linear & Gemma~3 12B, 48 & Sec.~\ref{sec:extensions}, App.~\ref{app:gemma} \\
\midrule
Qwen3-VL-4B & ViT, 24, 16\,px & $2{\times}2$ patch merger & Qwen3-4B, 36 & both screens \\
Qwen3-VL-2B & ViT, 24, 16\,px & $2{\times}2$ patch merger & Qwen3-1.7B, 28 & both screens \\
Idefics3-8B-Llama3 & SigLIP, 27, 14\,px & pixel shuffle, linear & Llama~3.1 8B, 32 & App.~\ref{app:probing}, both screens \\
Ovis1.6-Gemma2-9B & SigLIP, 27, 14\,px & visual embedding table & Gemma~2 9B, 42 & both screens \\
LLaVA-OneVision-7B & SigLIP, 26, 14\,px & two-layer MLP & Qwen2-7B, 28 & App.~\ref{app:probing}, geometry screen \\
InternVL3-8B & InternViT, 24, 14\,px & pixel shuffle, MLP & Qwen2.5-7B, 28 & App.~\ref{app:probing}, geometry screen \\
InternVL3.5-8B & InternViT, 24, 14\,px & pixel shuffle, MLP & Qwen3-8B, 36 & geometry screen \\
Ovis2.5-9B & SigLIP~2, 27, 16\,px & visual embedding table & Qwen3-8B, 36 & geometry screen \\
Molmo-7B-D & CLIP ViT-L, 24, 14\,px & attention pooling, MLP & Qwen2-7B, 28 & geometry screen \\
\bottomrule
\end{tabularx}
\end{table}

\textbf{Benchmarks.}  The degradation ladder (Appendix~\ref{app:stimuli:ladder})
draws its base items from GQA \citep{hudson2019gqa}, MMStar
\citep{chen2024mmstar}, POPE \citep{li2023evaluating}, HallusionBench
\citep{guan2024hallusionbench} and MathVista \citep{lu2024mathvista}, and
renders each at eleven levels plus a blank floor.  The path-selection study
(Appendix~\ref{app:probing:latentselect}) samples $16$ reasoning paths on
$951$ HallusionBench, $958$ MathVista, $1{,}499$ MMStar and $1{,}500$ POPE
questions, with MMBench's English dev split (v1.1) \citep{liu2024mmbench} as
the within-benchmark control.  The verifier comparison
(Appendix~\ref{app:probing:gpr}) builds its reasoning paths from the full GQA
release, with image-disjoint splits of our own.  The real charts are
re-rendered from the matplotlib sources that ECDBench and ECD-10k-Images
\citep{yang2025ecd} ship (Appendix~\ref{app:stimuli:ecd}).  The geometry side
study renders Objaverse \citep{deitke2023objaverse} meshes with the LAS\&T generation scripts \citep{eppel2025shape}, VasTexture
PBR materials and Poly Haven HDRI lighting.

\begin{table}[!ht]
\centering
\caption{Benchmarks and data sources.  Ladder items are base items, each
rendered at eleven levels plus a blank floor.}
\label{tab:benchmarks}
\footnotesize
\setlength{\tabcolsep}{3pt}
\begin{tabularx}{\textwidth}{@{}l>{\raggedright\arraybackslash}Xlll@{}}
\toprule
Source & Split or subset & Answer & Items used & Used in \\
\midrule
GQA & testdev-balanced, \emph{verify} & yes/no & $250$ ladder & App.~\ref{app:probing:ladder} \\
MMStar & test & four-way choice & $250$ ladder & App.~\ref{app:probing:latentselect}, \ref{app:probing:ladder} \\
POPE & test, all three settings & yes/no & $100$ ladder & App.~\ref{app:probing:latentselect}, \ref{app:probing:ladder} \\
HallusionBench & test & yes/no & $100$ ladder & App.~\ref{app:probing:latentselect}, \ref{app:probing:ladder} \\
MathVista & testmini, choice and integer & choice, integer & $100$ ladder & App.~\ref{app:probing:latentselect}, \ref{app:probing:ladder} \\
MMBench & dev, English, v1.1 & choice & control & App.~\ref{app:probing:latentselect} \\
\midrule
GQA & questions v1.2, scene graphs v1.1 & reasoning steps & $20{,}000{+}6{,}400$ paths & App.~\ref{app:probing:gpr} \\
ECDBench, ECD-10k & shipped matplotlib sources & four-way choice & $350$ pairs & Sec.~\ref{sec:extensions}, App.~\ref{app:extensions} \\
Objaverse & $12$ LVIS categories & same/different & $72$ meshes & App.~\ref{sec:pbr} \\
\bottomrule
\end{tabularx}
\end{table}

\section{Additional Mechanistic Controls and Native-State Analyses}
\label{app:rebuttal}

This appendix reports eight additional mechanistic analyses and controls.  The first three
reuse a frozen manifest and the estimator of Sec.~\ref{sec:measuring}, and
each reproduces a number of the main-text runs as a continuity check.  The
expected readings of K.2 and K.3 were written down before they were run.
Attention weights were read with eager attention.  K.4 reports accuracies
already recorded by an earlier run, and K.5 is a new real-chart experiment
with its own chart split, both on Qwen2.5-VL-7B.  K.6 and K.7 repeat the
row-identity control and its committee route with the model's own unscaled
states and the rest of the legend free, also on Qwen2.5-VL-7B.  K.8 tests the
key null of Sec.~\ref{sec:key} against the vision encoder's mixing and six
more readouts, on Qwen3-VL-8B and Qwen2.5-VL-7B.

\subsection{Text-to-Image Attention at Every Layer}
\label{app:rebuttal:attention}

\begin{figure}[!ht]
\centering
\includegraphics[width=\textwidth]{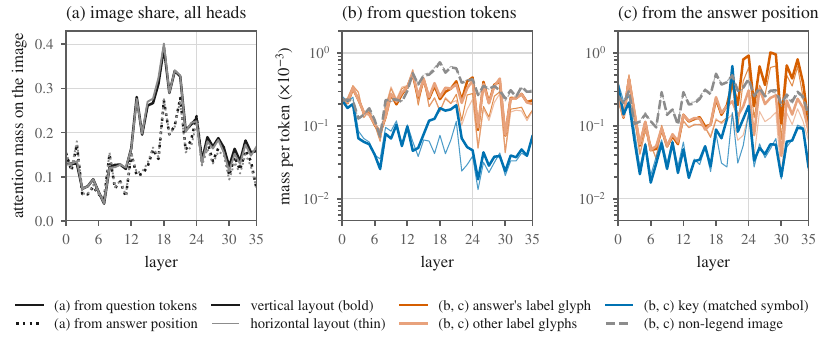}
\caption{Text-to-image attention at every layer of Qwen3-VL-8B ($64$ base
images per layout, all $32$ heads of each layer).  \textbf{(a)} Share of
attention on the $576$ image tokens.  \textbf{(b, c)} Attention per token on
four image regions, log scale.  The grey line marks layer $24$, where the
readout commits (Fig.~\ref{fig:where}b).}
\label{fig:layerwise-attention}
\end{figure}

Appendix~\ref{app:mechanism:stage6} measured attention from the answer
position in layers $12$--$29$.  Here every head of all $36$ layers of
Qwen3-VL-8B is read on the $64$ base images per layout of
Table~\ref{tab:attention}, from the question tokens and from the answer
position (Fig.~\ref{fig:layerwise-attention}).

\textbf{Text attends to the image mostly in the middle layers.}  Averaged
over heads, the question tokens place $0.10$, $0.27$ and $0.17$ of their
attention on the image in layers $0$--$11$, $12$--$23$ and $24$--$35$, in both
layouts, with a maximum at layer $18$ ($0.39$ and $0.40$).  The decline after
layer $24$ coincides with the depth at which the readout commits
(Fig.~\ref{fig:where}b).

\textbf{The key is not a preferred target.}  From the question tokens,
each key token receives less attention than a non-legend image token at every
layer after the first three (at most $0.54\times$ and $0.70\times$), and the
answer's label glyph receives about $2\times$ the key's per-token attention in
layers $0$--$11$ and $5$--$7\times$ in layers $24$--$35$.

\textbf{The committee's preference for the glyph is specific to the answer
position.}  From the answer position the eight committee heads put $0.0314$
and $0.0194$ of their attention on the answer's glyph and $0.0017$ and $0.0012$
on the key, reproducing Table~\ref{tab:attention} ($0.0316$ and $0.0191$;
$0.0017$ and $0.0012$).  From the question tokens the same heads put $0.0080$
and $0.0055$ on the glyph and $0.0075$ and $0.0044$ on an equal-size other
letter, with no preference between them.

\subsection{The Label at the Symbol, Written Into the Label Glyph}
\label{app:rebuttal:exchange}

Sec.~\ref{sec:key} shows that the label decodable at the key does not
reach the answer from the key's position.  This test asks whether it would if
it sat where the model reads labels.  On the value-locus manifests ($64$
calibration and $192$ held-out pairs per layout), one-shot writes into the
base run compare:
(a) the donor's symbol tokens written at the base's label-glyph positions;
(b) the base's own symbol tokens written there, which cover the same pixels as
the donor's and differ only by the displacement that carries the label, so
that (a)$-$(b) isolates the label content;
(c) a norm-matched random write at the same positions;
(d) the donor's glyph tokens at the glyph positions, the within-run reference;
(f) the donor's glyph tokens at the base's symbol positions; and
(g) the key patch of Sec.~\ref{sec:key}.
Symbol regions are reduced to the glyph's six tokens by the rule of the
equal-size controls, so on Qwen3-VL-8B (d) is smaller than the nine-token
value control of Sec.~\ref{sec:key}.  Writing the base's own glyph tokens back
at their positions reproduces the clean logits on every pair.  On Qwen3-VL-8B
the writes act at the merger and the three DeepStack taps, and again at every
layer with the context frozen (the instrument of Table~\ref{tab:persistent}).
On Qwen2.5-VL-7B they act at the merger.

Three readings were fixed in advance: (i) (a)$-$(b) of the order of (d)
means the label at the symbol is usable and unused only because of its
position; (ii) (a)$-$(b) near zero while (d) moves the answer means the label
at the symbol is in a form the answer does not read; (iii) (a) and (b) equal
and nonzero means disturbing the glyph, not the label, moves the answer.

\textbf{Reading (ii) holds on both checkpoints} (Table~\ref{tab:exchange}).
On Qwen3-VL-8B, (a)$-$(b) is $+0.04\%$ and $-0.04\%$ of the margin, $0.4\%$ of
the reference (d), (a) and (b) are no larger than the random write, and no
answer flips.  The every-layer version gives $+0.08\%$ and $+0.07\%$ against
(d) at $8.1\%$ and $6.6\%$.  On Qwen2.5-VL-7B any write over the glyph, random
included, moves $19$--$22\%$ and $12$--$13\%$ of the margin, and the donor's
label content adds $+0.30\%$ and $0.00\%$ to that ($0.4\%$ and $0.0\%$ of (d)).
The mirror write (f) shows that the symbol's positions are read: the donor's
glyph tokens written there move the answer $8.7\%$ and $9.7\%$ on Qwen3-VL-8B,
close to (d), and $40.3\%$ and $36.8\%$ on Qwen2.5-VL-7B.  At the visual
interface, what the probe reads at the key is not in the form in which the
answer reads a label, wherever it is placed.  On Qwen2.5-VL-7B the language
model later writes into the key the label it recomputes from the legend, in a
form the readout heads can read (Appendix~\ref{app:rebuttal:mixing}).  As
continuity checks, (g) reproduces the key null, and on the $64$
calibration pairs (d) on Qwen2.5-VL-7B reproduces the value cell of
Table~\ref{tab:interventions} ($74.82\%$ and $48.29\%$ against $74.84\%$ and
$48.16\%$).

\begin{table}[!ht]
\centering
\footnotesize
\setlength{\tabcolsep}{3pt}
\caption{The label at the symbol, written into the label glyph ($256$
pairs per layout, $64$ calibration and $192$ held-out).  Relative recovery in
percent of the margin, vertical / horizontal; pair-clustered $95\%$ CIs for
the paired difference.  Flips: answers changed to the donor's letter, percent
of pairs.}
\label{tab:exchange}
\begin{tabular}{@{}lrrrrrr@{}}
\toprule
& \multicolumn{2}{c}{Qwen3-VL-8B} & \multicolumn{2}{c}{Qwen3-VL-8B,} & \multicolumn{2}{c}{Qwen2.5-VL-7B,} \\
& \multicolumn{2}{c}{interface} & \multicolumn{2}{c}{every layer} & \multicolumn{2}{c}{merger} \\
\cmidrule(lr){2-3}\cmidrule(lr){4-5}\cmidrule(l){6-7}
Write & V & H & V & H & V & H \\
\midrule
(a) donor symbol $\to$ glyph & $0.44$ & $0.06$ & $0.24$ & $-0.08$ & $21.92$ & $12.52$ \\
(b) base symbol $\to$ glyph & $0.40$ & $0.10$ & $0.15$ & $-0.15$ & $21.61$ & $12.53$ \\
(a)$-$(b) & $\mathbf{0.04}$ & $\mathbf{-0.04}$ & $\mathbf{0.08}$ & $\mathbf{0.07}$ & $\mathbf{0.30}$ & $\mathbf{0.00}$ \\
\quad $95\%$ CI & {\scriptsize$[-0.01, 0.09]$} & {\scriptsize$[-0.09, 0.01]$} & {\scriptsize$[0.02, 0.14]$} & {\scriptsize$[0.01, 0.13]$} & {\scriptsize$[0.21, 0.40]$} & {\scriptsize$[-0.07, 0.07]$} \\
(c) random $\to$ glyph & $0.46$ & $1.12$ & $0.50$ & $0.55$ & $19.00$ & $12.06$ \\
(d) donor glyph $\to$ glyph (ref.) & $10.25$ & $9.36$ & $8.09$ & $6.64$ & $73.94$ & $49.55$ \\
(f) donor glyph $\to$ symbol & $8.73$ & $9.73$ & $6.64$ & $4.78$ & $40.27$ & $36.84$ \\
(g) key patch & $-0.01$ & $0.00$ & $0.17$ & $0.11$ & $-0.03$ & $0.03$ \\
\midrule
flips (a) / (b) / (d) & {\scriptsize$0/0/0.4$} & {\scriptsize$0/0/0.4$} & {\scriptsize$0/0/0$} & {\scriptsize$0/0/0.4$} & {\scriptsize$4.3/3.9/94.9$} & {\scriptsize$0/0/48.8$} \\
\bottomrule
\end{tabular}
\end{table}

\subsection{The Row Identity Acts Through the Readout Committee}
\label{app:rebuttal:route}

The injection of Table~\ref{tab:flip} switches the answer to the predicted
row's label.  This analysis traces the route on Qwen2.5-VL-7B: does the
injected identity change which printed label the committee of
Sec.~\ref{sec:mechanisms} reads, and does its effect pass through the
committee?  It reuses the frozen flip configuration (scale $1.5$, all layers,
context frozen, the frozen $\Delta$) on the $192$ held-out pairs per layout.
Under eager attention the clean answer is correct on every pair, a zero
injection reproduces the clean logits exactly, and the injection flips
$69.8\%$ and $89.6\%$ of answers (Table~\ref{tab:flip}: $68.2\%$ and
$87.5\%$; per-pair predicted-flip agreement $179/192$ and $186/192$).  Attention was not
measured on this checkpoint before.

\textbf{The identity redirects the committee's attention}
(Table~\ref{tab:route-attention}).  In the clean run the eight heads put
$0.129$ and $0.069$ of their attention at the answer position on the base
row's label glyph and $0.011$ and $0.009$ on the predicted row's glyph.  Under
the injection the base glyph loses $0.094$ $[0.087, 0.102]$ and $0.054$
$[0.049, 0.058]$, and the predicted glyph gains $0.057$ $[0.053, 0.062]$ and
$0.041$ $[0.038, 0.045]$, so the committee attends more to the predicted row's
glyph than to the base's.  The slot-permuted control also draws attention off
the base glyph but sends it to the key ($+0.023$ and $+0.029$), not to the
predicted glyph ($+0.006$ and $+0.006$), and the random control moves no region
by more than $0.003$.  The non-committee heads of layers $12$--$27$ move by an
order of magnitude less.  The shift is carried by the five heads that read
the glyph in the clean run (L23H11, L22H1, L24H21, L24H26, L24H27); the three
heads of layer $26$ attend to no glyph and do not move.

\textbf{The effect passes through the committee's outputs}
(Table~\ref{tab:route-patch}).  At the answer position, the eight heads'
outputs (the per-head inputs to each layer's output projection, the patch site
of Sec.~\ref{sec:mechanisms}) are exchanged between the injected and the clean
run.  Restoring the clean outputs inside the injected run undoes every
predicted flip ($134/134$ and $172/172$), returning each to the clean answer,
and $64\%$ and $69\%$ of the margin effect.  Restoring eight layer-matched
random heads, or eight drawn from layers $12$ to $27$, undoes $1/134$ and
$0/172$ predicted flips and returns none to the clean answer.  Writing the
injected outputs of the eight heads into the clean run reproduces $80.3\%$ of
the margin effect and flips
$62.0\%$ and $85.4\%$ of answers to the predicted row's label, and eight
random heads flip none.  The injected identity therefore changes which printed
label the committee reads, and its effect on the answer passes through the
committee.  This traces a sufficient handle.  Whether the model needs the
identity on clean inputs is open (Appendices~\ref{app:extended-discussion}
and~\ref{app:rebuttal:necessity}).

\begin{table}[!ht]
\centering
\small
\setlength{\tabcolsep}{4pt}
\caption{Committee attention at the answer position under the row-identity
injection (Qwen2.5-VL-7B, $192$ held-out pairs per layout, mean over the eight
heads).  Attention mass on the base row's label glyph, the predicted row's
label glyph and the key.}
\label{tab:route-attention}
\begin{tabular}{@{}lrrrrrr@{}}
\toprule
& \multicolumn{3}{c}{Vertical} & \multicolumn{3}{c}{Horizontal} \\
\cmidrule(lr){2-4}\cmidrule(l){5-7}
Condition & base glyph & pred.\ glyph & key & base glyph & pred.\ glyph & key \\
\midrule
clean & $0.129$ & $0.011$ & $0.039$ & $0.069$ & $0.009$ & $0.008$ \\
row-identity injection & $0.035$ & $\mathbf{0.068}$ & $0.036$ & $0.015$ & $\mathbf{0.051}$ & $0.014$ \\
slot-permuted & $0.073$ & $0.017$ & $0.061$ & $0.037$ & $0.015$ & $0.037$ \\
norm-matched random & $0.126$ & $0.011$ & $0.041$ & $0.066$ & $0.010$ & $0.009$ \\
\bottomrule
\end{tabular}
\end{table}

\begin{table}[!ht]
\centering
\small
\setlength{\tabcolsep}{4pt}
\caption{Head-output patching at the answer position (Qwen2.5-VL-7B, $192$
held-out pairs per layout).  Flips: answers changed to the predicted row's
label, percent of pairs.  The second column of each layout is the margin
effect in logits (top block), the fraction of it undone (middle) or the
fraction reproduced (bottom).}
\label{tab:route-patch}
\begin{tabular}{@{}lrrrr@{}}
\toprule
& \multicolumn{2}{c}{Vertical} & \multicolumn{2}{c}{Horizontal} \\
\cmidrule(lr){2-3}\cmidrule(l){4-5}
Condition & flips & margin & flips & margin \\
\midrule
row-identity injection & $69.8$ & $+12.19$ & $89.6$ & $+14.43$ \\
slot-permuted & $3.6$ & $+4.73$ & $6.2$ & $+5.01$ \\
norm-matched random & $0.0$ & $+0.56$ & $0.0$ & $+0.46$ \\
\midrule
\multicolumn{5}{@{}l}{\emph{Injected run, clean outputs restored (fraction undone)}} \\
committee (8 heads) & $\mathbf{0.0}$ & $\mathbf{0.64}$ & $\mathbf{0.0}$ & $\mathbf{0.69}$ \\
8 layer-matched random heads & $69.8$ & $-0.01$ & $90.1$ & $-0.02$ \\
8 random heads, layers $12$--$27$ & $69.8$ & $0.01$ & $89.6$ & $0.00$ \\
\midrule
\multicolumn{5}{@{}l}{\emph{Clean run, injected outputs written in (fraction reproduced)}} \\
committee (8 heads) & $\mathbf{62.0}$ & $\mathbf{0.80}$ & $\mathbf{85.4}$ & $\mathbf{0.80}$ \\
8 layer-matched random heads & $0.0$ & $-0.01$ & $0.0$ & $-0.02$ \\
8 random heads, layers $12$--$27$ & $0.0$ & $0.01$ & $0.0$ & $0.00$ \\
\bottomrule
\end{tabular}
\end{table}

\subsection{Accuracy Recorded Under the Rank-3 Slot Projection}
\label{app:rebuttal:necessity}

Appendix~\ref{app:extended-discussion} reports no necessity result for
the row identity.  The first attempt projected the rank-$3$ subspace spanned
by the four slot identities out of the symbol tokens of all four legend rows, at
every layer and with the rest of the legend held to its clean values, on the
$192$ pairs per layout of Table~\ref{tab:flip}.  Its control was a random
rank-$3$ projection matched on removed energy and drawn from the top $32$
principal components of the same tokens.  The final manipulation-check rule
allowed accuracy to be interpreted only if the projection lowered slot
decodability to at most $0.40$ at every layer from $1$ to $27$ and the control
kept it at $0.90$ or above.  The projection met its part (worst layer $0.3346$
and $0.3307$, chance $0.25$).  The control did not (worst layer $0.6875$ and
$0.7461$): equal energy drawn from the same directions also removes much of
the identity, so the control does not isolate identity-specific effects.  A second control,
drawn orthogonal to the identity, could not match the removed energy within
that space, and no behavioral run of it exists.

The answers of the first attempt were recorded, and
Table~\ref{tab:rebuttal-necessity} reports them as a post-hoc description.
Every condition answers all $192$ pairs correctly in both layouts, the
projection of all four rows included, and no first token falls outside the
four labels.  The base-letter margin falls from $8.14$ and $8.79$ logits to
$6.97$ and $7.25$ under the projection and to $7.39$ and $7.89$ under its
control.  The tested linear slot component at these positions is therefore
not required to preserve these particular answers.  Identity information may
remain in other components, be carried elsewhere or be recomputed.  The
failed control prevents attributing the margin difference specifically to
identity, but does not change the unchanged-accuracy observation.  Our
positive claim is that the injected identity is sufficient to redirect the
answer through the committee; dependence on this component in clean runs is
not established.  The missing control concerns only the top $32$ principal
components of these tokens.

\begin{table}[!ht]
\centering
\footnotesize
\setlength{\tabcolsep}{3pt}
\caption{Recorded accuracy under the rank-$3$ slot projection, a post-hoc
descriptive readout with a failed specificity control (Qwen2.5-VL-7B, $192$ pairs
per layout, every layer, legend context frozen).  Correct: the
full-vocabulary first token is the base answer (no first token was a
non-label token).  Margin: base-letter logit minus the largest other label
logit, mean over pairs.  Decodability: slot accuracy at the worst of layers
$1$ to $27$ (the highest for the identity projection, the lowest for its
control), chance $0.25$.  The criterion required at most $0.40$ for the
projection and at least $0.90$ for its matched random control.  Every paired
accuracy difference is $0$ with $95\%$ CI $[0,0]$.}
\label{tab:rebuttal-necessity}
\begin{tabular*}{\linewidth}{@{\extracolsep{\fill}}lrrrrrr@{}}
\toprule
& \multicolumn{2}{c}{Vertical} & \multicolumn{2}{c}{Horizontal} & \multicolumn{2}{c}{Decodability} \\
\cmidrule(lr){2-3}\cmidrule(lr){4-5}\cmidrule(l){6-7}
Projection & correct & margin & correct & margin & V & H \\
\midrule
Clean run & $192/192$ & $8.14$ & $192/192$ & $8.79$ & -- & -- \\
Rank-$0$ projection (no-op) & $192/192$ & $8.14$ & $192/192$ & $8.79$ & -- & -- \\
Identity subspace, all four rows & $192/192$ & $6.97$ & $192/192$ & $7.25$ & $0.335$ & $0.331$ \\
Matched random subspace, all four rows & $192/192$ & $7.39$ & $192/192$ & $7.89$ & $0.688$ & $0.746$ \\
Identity subspace, matched row only & $192/192$ & $7.57$ & $192/192$ & $7.94$ & -- & -- \\
Matched random subspace, matched row only & $192/192$ & $7.57$ & $192/192$ & $8.01$ & -- & -- \\
\bottomrule
\end{tabular*}
\end{table}

\subsection{A Chart-Native Row Direction on Real Charts}
\label{app:rebuttal:charts}

Appendix~\ref{app:steer} finds the row identity readable at real-chart
swatches and shows that amplifying it does not repair errors.  This experiment
writes row-direction differences at the swatches, on Qwen2.5-VL-7B and
the ECD charts of Appendix~\ref{app:steer}, split by chart into disjoint sets
for a decoder, a direction, a pilot and evaluation ($229$ charts, $916$
cells).  The population, the installation certificate and every condition are
defined through one interface.  The operator adds $\alpha$ times the
difference of two row directions to every swatch token of the ringed series'
row, subtracts it at the exchanged row, and holds the rest of the legend to
its clean values at every layer.  The predicted answer is the letter printed
for the exchanged row, which differs between a chart's two label forms.  The
synthetic identity of Sec.~\ref{sec:control} did not meet the installation
criterion (Table~\ref{tab:rebuttal-charts}), so it supports no conclusion about transfer
in either direction and was not evaluated further.  A chart-native direction,
the difference of row centroids of clean swatch features on $32$ separate
charts, installs on every cell at the scale chosen on the pilot.

\begin{table}[!ht]
\centering
\footnotesize
\setlength{\tabcolsep}{3pt}
\caption{A chart-native row direction written at real-chart swatches
(Qwen2.5-VL-7B, $229$ evaluation charts, $916$
cells, scale $2.0$).  Rates are fractions of cells, with
$95\%$ CIs clustered by chart.  The stronger control is the third-row
exchange scored on the same target.  The synthetic row identity of
Sec.~\ref{sec:control} was not evaluated: on $160$ pilot cells an independent
decoder read the exchanged row at the target swatch on $0.025$, $0.425$, $0.575$ and $0.662$ of cells at
scales $1.0$, $1.5$, $2.0$ and $3.0$, below the $0.80$ requirement.}
\label{tab:rebuttal-charts}
\begin{tabular*}{\linewidth}{@{\extracolsep{\fill}}lrlr@{}}
\toprule
Condition & rate & $95\%$ CI & cells / charts \\
\midrule
\multicolumn{4}{@{}l}{\emph{Clean-correct cells: answer moved to the predicted label}} \\
\quad Chart-native row direction & $0.138$ & {\scriptsize$[0.101,\,0.178]$} & 674 / 194 \\
\quad Energy-matched random direction & $0.016$ & {\scriptsize$[0.007,\,0.027]$} & 674 / 194 \\
\quad Third-row exchange, same target & $0.047$ & {\scriptsize$[0.027,\,0.071]$} & 674 / 194 \\
\quad Third-row exchange, its own target & $0.104$ & {\scriptsize$[0.069,\,0.143]$} & 674 / 194 \\
\quad Printed-label control & $0.902$ & {\scriptsize$[0.873,\,0.929]$} & 674 / 194 \\
\quad Direction minus stronger control & $+0.091$ & {\scriptsize$[+0.055,\,+0.128]$} & 674 / 194 \\
\quad Hits in both label forms (two letters) & $0.069$ & {\scriptsize$[0.036,\,0.107]$} & 304 pairs / 164 \\
\addlinespace[2pt]
\multicolumn{4}{@{}l}{\emph{Original errors whose clean answer is not the target}} \\
\quad Direction minus stronger control & $+0.048$ & {\scriptsize$[-0.014,\,+0.117]$} & 145 / 48 \\
\bottomrule
\end{tabular*}
\end{table}

\textbf{The chart-native direction moves a small share of answers to the
predicted label.}  On $674$ clean-correct cells from $194$ charts it moves
$0.138$, against $0.016$ for an energy-matched random direction and $0.047$
for an exchange with a third row scored on the same target, while the
printed-label control through the same interface moves $0.902$
(Table~\ref{tab:rebuttal-charts}).  The contrast with the stronger control is
$+0.091$ $[0.055, 0.128]$.  Its estimate falls below the $0.10$ criterion
fixed before the run and its interval extends above it, so the data establish
a directional effect without showing that the effect is smaller than $0.10$.
The same write reaches two different letters in the two label forms of
$0.069$ of $304$ chart prompts answered correctly in both forms (random $0$),
which excludes the injection of a fixed letter, and the third-row exchange
moves more answers to its own row's label ($0.104$).  The answer stays
unchanged on $80.7\%$ of cells.

The direction mixes row position, layout and content: rows decode at
$1.000$ already at layer $0$, the printed letters are unbalanced across rows
on the $32$ direction charts, and the write is large, about $0.79$ of the
residual norm averaged over all $28$ layers.  The result is therefore a
chart-native row-direction intervention.  It does not show that the clean
answer needs this direction, that it equals the synthetic row identity, that
it holds on other checkpoints, or where the model's original errors arise.  On
the $145$ errors whose clean answer is not already the target the contrast is
$+0.048$ $[-0.014, 0.117]$, and committee mediation, reserved for an effect of
at least $0.10$, was not run.


\subsection{Model-Computed Row States With the Legend Free}
\label{app:rebuttal:native}

\noindent The injection of Sec.~\ref{sec:control} adds $1.5$ times a mean
difference $\Delta=b(j)-b(k)$ and holds the other legend symbol and letter
lattices to their clean values.  This analysis uses the model's own states
and leaves the other tokens free.  On
Qwen2.5-VL-7B and the $\natPairs$ evaluation pairs per layout of
Table~\ref{tab:flip}, a source image exchanges the whole legend entries,
symbol and printed letter, of the matched row $k$ and another row $j$.  The
matched symbol keeps its letter $L_k$ and sits in row $j$, where the base
prints $L_j$, the donor's answer.  At the input of all $28$ layers, the source
run's states of this symbol overwrite the key's $3{\times}3$ lattice in the
base run, and the states of the symbol moved to row $k$ overwrite row $j$'s
lattice.  Nothing is scaled.  The question, the readout and the rest of the
legend evolve freely, and only the $18$ written tokens are held.  The
prediction is $L_j$, the letter printed at the written state's origin row.
Two controls use the same write: sources that exchange row $k$ with either of
the two other rows (wrong origin rows), and the donor's states at the same two
lattices, which keep their row and change their attached letter (same row).
Full states carry the source's position and context along with its row.

\begin{table}[!ht]
\centering
\footnotesize
\setlength{\tabcolsep}{3pt}
\caption{Model-computed row states written at the key (Qwen2.5-VL-7B,
$192$ evaluation pairs per layout).  Unscaled states of the matched
symbol computed at another row overwrite the key's $3{\times}3$ lattice, and the
states of the symbol it exchanged rows with overwrite that symbol's lattice.
Recovery: the estimand of Sec.~\ref{sec:measuring} toward $L_j$, the letter the
base prints at the origin row and the donor's answer, in percent (the two wrong
origin rows listed separately).  Answers: pairs whose first token is $L_j$.
Brackets: $95\%$ CIs over pairs.  The last block reports a logit contrast.  Both
choices of the third row $u$ run on every pair and are averaged within the pair
before resampling, so its $384$ runs are not independent.
$^{\dagger}$Matched to the origin-row write in positions, token count and
persistence.  The two writes differ in norm.}
\label{tab:rebuttal-native}
\begin{tabular*}{\linewidth}{@{\extracolsep{\fill}}lrrrr@{}}
\toprule
& \multicolumn{2}{c}{Vertical} & \multicolumn{2}{c}{Horizontal} \\
\cmidrule(lr){2-3}\cmidrule(l){4-5}
Write & recovery & answers & recovery & answers \\
\midrule
\multicolumn{5}{@{}l}{\emph{Every layer, rest of the legend free}} \\
\quad Origin row $j$ (prediction) & $31.3$ & $35$ & $55.2$ & $111$ \\
\quad Wrong origin rows (two) & $13.8, 10.0$ & $0, 1$ & $23.8, 19.9$ & $2, 1$ \\
\qquad answers to their own origin letter & -- & $61, 19$ & -- & $117, 96$ \\
\quad Same row, attached letter changed$^{\dagger}$ & $2.1$ & $0$ & $1.0$ & $0$ \\
\quad Origin row minus larger wrong row & \multicolumn{2}{c}{$+17.5$ {\scriptsize$[14.6,\,20.4]$}} & \multicolumn{2}{c}{$+31.4$ {\scriptsize$[28.3,\,34.5]$}} \\
\quad Origin row minus same row & \multicolumn{2}{c}{$+29.2$ {\scriptsize$[26.7,\,31.8]$}} & \multicolumn{2}{c}{$+54.2$ {\scriptsize$[51.3,\,57.1]$}} \\
\addlinespace[2pt]
\multicolumn{5}{@{}l}{\emph{Every layer, other legend lattices held to clean values}} \\
\quad Origin row $j$ & $33.5$ & $39$ & $55.1$ & $110$ \\
\quad Origin row minus larger wrong row & \multicolumn{2}{c}{$+18.2$ {\scriptsize$[15.4,\,21.0]$}} & \multicolumn{2}{c}{$+31.1$ {\scriptsize$[28.1,\,34.2]$}} \\
\quad Held minus free, origin row & \multicolumn{2}{c}{$+2.2$ {\scriptsize$[1.7,\,2.7]$}} & \multicolumn{2}{c}{$-0.1$ {\scriptsize$[-0.3,\,+0.1]$}} \\
\addlinespace[2pt]
\multicolumn{5}{@{}l}{\emph{One write, then free (origin row / larger wrong row)}} \\
\quad Merger output (layer $0$) & $3.9$ / $2.6$ & $0$ & $70.0$ / $31.9$ & $171$ \\
\quad Layer $12$ & $10.5$ / $7.0$ & $0$ & $60.5$ / $25.1$ & $138$ \\
\quad Layer $16$ & $9.6$ / $4.3$ & $2$ & $3.7$ / $1.0$ & $0$ \\
\quad Donor's printed letter, merger (reference) & $81.0$ & $183$ & $54.8$ & $120$ \\
\addlinespace[2pt]
\multicolumn{5}{@{}l}{\emph{Three-row cycle (logit contrast, answers $L_j$ / $L_u$ of $384$ runs)}} \\
\quad Cycle, old-row letter $L_u$ & $+3.08$ {\scriptsize$[2.68,\,3.48]$} & $69$ / $4$ & $+5.38$ {\scriptsize$[5.06,\,5.69]$} & $222$ / $0$ \\
\quad Three-site write, two-row source & $+3.50$ {\scriptsize$[3.12,\,3.88]$} & $74$ / $0$ & $+5.53$ {\scriptsize$[5.20,\,5.85]$} & $228$ / $0$ \\
\quad Same rows, attached letters changed & $+0.29$ {\scriptsize$[0.23,\,0.36]$} & $0$ / $0$ & $+0.12$ {\scriptsize$[0.08,\,0.16]$} & $0$ / $0$ \\
\bottomrule
\end{tabular*}
\end{table}

\textbf{Model-computed row states move the answer to the origin row's
letter} (Table~\ref{tab:rebuttal-native}).  The write recovers
$\natVRecMain\%$ and $\natHRecMain\%$ of the margin toward $L_j$ and changes
the answer to $L_j$ on $\natVHitsMain$ and $\natHHitsMain$ of $\natPairs$
pairs.  Its recovery exceeds the larger wrong-row control by $\natVD$
$\natVDCI$ and $\natHD$ $\natHDCI$ points.  Wrong origin rows produce $L_j$ on
at most $\natWrongHitsMax$ pairs and move answers to the letter of their own
origin row ($\natVOwnLo$ and $\natVOwnHi$, $\natHOwnLo$ and $\natHOwnHi$
pairs).  The same-row control recovers $\natVRecSame\%$ and $\natHRecSame\%$
and changes no answer.  Holding the other legend lattices to their clean values, as in
Sec.~\ref{sec:control}, changes the recovery by $\natVHeldMinusFree$
$\natVHeldMinusFreeCI$ points in the vertical layout and by
$\natHHeldMinusFree$ $\natHHeldMinusFreeCI$ in the horizontal one.

\textbf{A single write moves answers in the horizontal layout.}  Written
once at the merger output, layer $12$ or layer $16$ and then left free, the
state changes the answer to $L_j$ on $\natHOneShotZero$, $\natHOneShotTwelve$
and $\natHOneShotSixteen$ horizontal pairs.  In the vertical layout it moves
$\natVOneShotZero$, $\natVOneShotTwelve$ and $\natVOneShotSixteen$ answers to
$L_j$ and recovers at most $\natVOneShotRecMax\%$.

\textbf{The answer follows the written state's origin row.}  In the
two-row source, both the written symbol's origin row $j$ and the letter at its
old row $k$ predict $L_j$.  A three-row cycle separates them: the matched symbol
moves to row $j$, the symbol of row $j$ to a third row $u$, and the entry of
row $u$ to row $k$, so the source's letter at the old row becomes $L_u$.
The cycle preserves each symbol's attached letter while changing where its
states were computed.  The logit of $L_j$ rises relative to that of
$L_u$ by $\cycVP$ $\cycVPCI$ and $\cycHP$ $\cycHPCI$ logits, $\cycVRatio$ and
$\cycHRatio$ of the matched three-site write from the two-row source.  Of
$\natRuns$ runs per layout, two per pair, $\cycVLj$ and $\cycHLj$ answer $L_j$
and $\cycVLu$ and $\cycHLu$ answer $L_u$.  In the vertical layout the cycle
also raises $L_u$ by $\cycVLuLo$ and $\cycVLuHi$ logits for the two choices of
$u$, a component this design cannot assign to one source.  The cycle excludes
an explanation based solely on the old-row letter, and other features of the source's
position and context still travel with the written state.

\subsection{Model-Computed Row States Through the Readout Committee}
\label{app:rebuttal:native-route}

\noindent Appendix~\ref{app:rebuttal:route} traced the scaled injection through
the committee.  The same test is applied here to the two-row write of
Appendix~\ref{app:rebuttal:native}, rerun with clean and written logits
identical bit for bit to the first run on all $\natPairs$ pairs per layout.
At the readout, the outputs of the eight committee heads are restored to
their clean-run values inside the written run, with two fixed sets of eight
random heads from the same layers as controls.  The converse writes the
committee's outputs from the written run into a clean run.

\begin{table}[!ht]
\centering
\footnotesize
\setlength{\tabcolsep}{3pt}
\caption{Head outputs exchanged at the readout under the native write of
Table~\ref{tab:rebuttal-native} (Qwen2.5-VL-7B, $192$ evaluation pairs per
layout).  The native write is rerun and matches the first run bit for bit.
Effect: the native write's margin effect in logits (first row), the percent of
it removed by restoring clean head outputs, or the percent reproduced by
writing the native outputs into a clean run, with $95\%$ CIs over pairs.
Answers: changed answers / answers changed to $L_j$ (first row), how many of
these return to the clean answer / remain flips to $L_j$ (restoration), or
flips to $L_j$ (writing in).  Removed and reproduced fractions come from two
different operations and are not additive shares of separate pathways.}
\label{tab:rebuttal-native-route}
\begin{tabular*}{\linewidth}{@{\extracolsep{\fill}}lrrrr@{}}
\toprule
& \multicolumn{2}{c}{Vertical} & \multicolumn{2}{c}{Horizontal} \\
\cmidrule(lr){2-3}\cmidrule(l){4-5}
Condition & effect & answers & effect & answers \\
\midrule
Native write & $+5.68$ {\scriptsize$[5.21,\,6.17]$} & $35$ / $35$ & $+9.42$ {\scriptsize$[8.90,\,9.93]$} & $112$ / $111$ \\
\addlinespace[2pt]
\multicolumn{5}{@{}l}{\emph{Native run with the heads' clean outputs restored}} \\
\quad Committee (8 heads) & $50.6$ {\scriptsize$[48.1,\,53.1]$} & $35$ / $0$ & $58.4$ {\scriptsize$[56.5,\,60.2]$} & $112$ / $0$ \\
\quad 8 layer-matched random heads, set A & $2.4$ {\scriptsize$[2.0,\,2.8]$} & $0$ / $35$ & $2.5$ {\scriptsize$[2.2,\,2.8]$} & $5$ / $105$ \\
\quad 8 layer-matched random heads, set B & $0.5$ {\scriptsize$[0.2,\,0.9]$} & $0$ / $35$ & $0.6$ {\scriptsize$[0.4,\,0.8]$} & $0$ / $110$ \\
\addlinespace[2pt]
\multicolumn{5}{@{}l}{\emph{Clean run with the heads' native outputs written in}} \\
\quad Committee (8 heads) & $70.7$ {\scriptsize$[67.4,\,73.6]$} & $24$ & $83.7$ {\scriptsize$[82.0,\,85.2]$} & $92$ \\
\quad 8 layer-matched random heads, set A & $2.0$ {\scriptsize$[1.6,\,2.4]$} & $0$ & $1.9$ {\scriptsize$[1.6,\,2.2]$} & $0$ \\
\quad 8 layer-matched random heads, set B & $2.1$ {\scriptsize$[1.6,\,2.6]$} & $0$ & $1.7$ {\scriptsize$[1.4,\,1.9]$} & $0$ \\
\bottomrule
\end{tabular*}
\end{table}

\textbf{Restoring the committee returns every changed answer to the
clean answer} (Table~\ref{tab:rebuttal-native-route}).  The write changes
$\rteVChanged$ and $\rteHChanged$ answers, $\rteVFlipped$ and $\rteHFlipped$
of them to $L_j$.  Restoring the committee's eight clean outputs returns all
$\rteVBack$ and all $\rteHBack$ to the clean answer and removes $\rteVF\%$
$\rteVFCI$ and $\rteHF\%$ $\rteHFCI$ of the margin effect.  The random sets
remove $\rteRandFMin\%$ to $\rteRandFMax\%$, keep at least $\rteVRandKeptMin$
of $\rteVFlipped$ and $\rteHRandKeptMin$ of $\rteHFlipped$ flips, and return
at most $\rteHRandBackMax$ answers to clean.  Writing the committee's outputs
from the written run into a clean run reproduces $\rteVG\%$ and $\rteHG\%$ of
the margin effect and flips $\rteVGFlips$ and $\rteHGFlips$ answers to $L_j$,
against at most $\rteRandGMax\%$ and no flips for the random sets.  The rest
of the margin effect survives restoration and changes no answer.  The removed
and reproduced fractions describe two different operations and are not
additive shares of separate pathways.

Both analyses use one checkpoint, Qwen2.5-VL-7B, and synthetic legends.  They show that
model-computed row states, unscaled and with the legend free, suffice to
redirect the answer through the committee.  How the model computes the row
identity is not traced, and whether clean runs need it remains open
(Appendix~\ref{app:rebuttal:necessity}).

\textbf{Reproducibility.}  Both protocols, with conditions, estimators
and readings, were fixed before any intervened forward pass and ship with the
supplement in \texttt{docs/studies/} as protocols
\href{https://anonymous.4open.science/r/sightline-supplement/docs/studies/19_rebuttal_native_interchange.md}{19}
and
\href{https://anonymous.4open.science/r/sightline-supplement/docs/studies/20_rebuttal_native_route_controls.md}{20}.
Every clean and intervened run used one CPU interface (bf16, eager
attention).  Every written state matched its source exactly at every written
layer, empty and self writes reproduced the clean logits exactly, and every
image of every pair was answered correctly without intervention, so no pair
was excluded.  In engineering runs before the second analysis, the clean
encoding of one calibration pair differed once by $\rteAnomaly$ label logits
from a full forward pass and from the first analysis, and repeated runs did
not reproduce it.  Its cause is undetermined.  Before evaluation we added
three checks without changing any condition or tolerance: a discarded
warm-up, a bit-identical repeat encoding of every image, and bit-identical
agreement of each clean run with an independent full forward pass.  All
$\rteFirstAttempt$ of $\rteEvalPairs$ evaluation pairs passed them on the first
attempt.  CPU contention stopped one execution block, and the locked launcher
resumed from the saved records with the same conditions, pairs, seeds and
code.

\subsection{Encoder Mixing and Readout Families}
\label{app:rebuttal:mixing}

\newcommand{\mixCompPixThrV}{77.5}%
\newcommand{\mixCompPixFlipsThrV}{227}%
\newcommand{\mixLFourThrV}{22.4}%
\newcommand{\mixCompLFourThrV}{77.5}%
\newcommand{\mixGlyphThrV}{10.3}%
\newcommand{\mixLambdaThrV}{99.0}%
\newcommand{\mixPhiMLThrV}{89.7}%
\newcommand{\mixPhiMSThrV}{3.7}%
\newcommand{\mixPhiMSCIThrV}{[2.9,\,4.4]}%
\newcommand{\mixPhiOSThrV}{-1.8}%
\newcommand{\mixHeadsKeyThrV}{0.260}%
\newcommand{\mixHeadsKeyCIThrV}{[0.228,\,0.292]}%
\newcommand{\mixVLMKeyThrV}{0.222}%
\newcommand{\mixVLMKeyCIThrV}{[0.195,\,0.250]}%
\newcommand{\mixHeadsInstThrV}{0.273}%
\newcommand{\mixHeadsKeepThrV}{0.238}%
\newcommand{\mixCompPixThrH}{99.0}%
\newcommand{\mixCompPixFlipsThrH}{255}%
\newcommand{\mixLFourThrH}{37.0}%
\newcommand{\mixCompLFourThrH}{60.1}%
\newcommand{\mixGlyphThrH}{9.4}%
\newcommand{\mixLambdaThrH}{98.8}%
\newcommand{\mixPhiMLThrH}{87.2}%
\newcommand{\mixPhiMSThrH}{1.0}%
\newcommand{\mixPhiMSCIThrH}{[0.8,\,1.2]}%
\newcommand{\mixPhiOSThrH}{-1.1}%
\newcommand{\mixHeadsKeyThrH}{0.237}%
\newcommand{\mixHeadsKeyCIThrH}{[0.206,\,0.269]}%
\newcommand{\mixVLMKeyThrH}{0.241}%
\newcommand{\mixVLMKeyCIThrH}{[0.211,\,0.272]}%
\newcommand{\mixHeadsInstThrH}{0.316}%
\newcommand{\mixHeadsKeepThrH}{0.184}%
\newcommand{\mixCompPixTwoV}{6.5}%
\newcommand{\mixCompPixFlipsTwoV}{0}%
\newcommand{\mixLFourTwoV}{98.4}%
\newcommand{\mixCompLFourTwoV}{1.6}%
\newcommand{\mixGlyphTwoV}{74.0}%
\newcommand{\mixLambdaTwoV}{37.2}%
\newcommand{\mixPhiMLTwoV}{62.4}%
\newcommand{\mixPhiMSTwoV}{25.7}%
\newcommand{\mixPhiMSCITwoV}{[24.9,\,26.6]}%
\newcommand{\mixPhiOSTwoV}{-22.3}%
\newcommand{\mixHeadsKeyTwoV}{0.969}%
\newcommand{\mixHeadsKeyCITwoV}{[0.954,\,0.983]}%
\newcommand{\mixVLMKeyTwoV}{0.562}%
\newcommand{\mixVLMKeyCITwoV}{[0.511,\,0.613]}%
\newcommand{\mixHeadsInstTwoV}{0.035}%
\newcommand{\mixHeadsKeepTwoV}{0.930}%
\newcommand{\mixCompPixTwoH}{24.1}%
\newcommand{\mixCompPixFlipsTwoH}{29}%
\newcommand{\mixLFourTwoH}{93.9}%
\newcommand{\mixCompLFourTwoH}{5.7}%
\newcommand{\mixGlyphTwoH}{49.5}%
\newcommand{\mixLambdaTwoH}{70.6}%
\newcommand{\mixPhiMLTwoH}{68.3}%
\newcommand{\mixPhiMSTwoH}{11.1}%
\newcommand{\mixPhiMSCITwoH}{[10.5,\,11.7]}%
\newcommand{\mixPhiOSTwoH}{-8.7}%
\newcommand{\mixHeadsKeyTwoH}{0.538}%
\newcommand{\mixHeadsKeyCITwoH}{[0.491,\,0.585]}%
\newcommand{\mixVLMKeyTwoH}{0.266}%
\newcommand{\mixVLMKeyCITwoH}{[0.237,\,0.295]}%
\newcommand{\mixHeadsInstTwoH}{0.188}%
\newcommand{\mixHeadsKeepTwoH}{0.508}%
\newcommand{\mixIsoRecThrV}{89.5}%
\newcommand{\mixIsoRecThrH}{84.2}%
\newcommand{\mixIsoRecTwoV}{89.6}%
\newcommand{\mixIsoRecMin}{84.2}%
\newcommand{\mixIsoRecMax}{89.6}%
\newcommand{\mixIsoSAccMin}{0.949}%
\newcommand{\mixPairs}{256}%
\newcommand{\mixKeyMax}{0.02}%
\newcommand{\mixKeyCIMax}{0.12}%
\newcommand{\mixGlyphMin}{9.4}%
\newcommand{\mixGlyphMax}{74.0}%
\newcommand{\mixHiddenAccMin}{0.996}%
\newcommand{\mixPOneAccMin}{0.22}%
\newcommand{\mixPOneAccMax}{0.28}%
\newcommand{\mixIsoAccMin}{0.973}%
\newcommand{\mixIsoTwoHBase}{0.33}%
\newcommand{\mixIsoTwoHDonor}{0.32}%
\newcommand{\mixPsiMax}{0.24}%
\newcommand{\mixPsiCILo}{-0.06}%
\newcommand{\mixPsiCIHi}{0.35}%
\newcommand{\mixPsiTwoV}{3.83}%
\newcommand{\mixPsiTwoVCI}{[3.28,\,4.40]}%
\newcommand{\mixPsiFlipsTwoV}{7}%
\newcommand{\mixPsiBGTwoV}{-0.72}%
\newcommand{\mixHiddenAccTwoVLo}{0.45}%
\newcommand{\mixHiddenAccTwoVHi}{0.48}%
\newcommand{\mixBGAccMin}{0.998}%
\newcommand{\mixTrainedGlyphMin}{0.996}%
\newcommand{\mixLinearKeyMin}{0.998}%
\newcommand{\mixTwoMLMin}{0.269}%
\newcommand{\mixTwoMLMax}{0.360}%
\newcommand{\mixLateMax}{5.9}%
\newcommand{\mixIsoKeyMin}{0.364}%
\newcommand{\mixIsoKeyMax}{0.396}%
\noindent The key null of Sec.~\ref{sec:key} writes the donor's key
tokens into the base run, and the label there is read with a linear probe.  Two
concerns follow.  The vision encoder mixes information across patches, so the
printed label could reach the answer through tokens the encoder wrote outside
its glyph.  A readout closer to the model's own could also read the key
differently.  We tested both on Qwen3-VL-8B and Qwen2.5-VL-7B, in both
layouts, on the $\mixPairs$ pairs per layout of
Appendix~\ref{app:rebuttal:exchange}, whose base and donor exchange the
printed labels of the matched row and one other row.  Every other pixel, the
key's included, is identical across the pair, so any difference at those
tokens after the encoder was written there by the encoder.

\begin{table}[!ht]
\centering
\footnotesize
\setlength{\tabcolsep}{3pt}
\caption{Encoder mixing and answers without the label glyphs (Qwen3-VL-8B
and Qwen2.5-VL-7B, $256$ pairs per layout).  Recovery, surviving span and
forced reads in percent of the clean base-to-donor margin
(Sec.~\ref{sec:measuring}), mean over pairs, with pair-bootstrap $95\%$ CIs.
Flips: answers changed to the donor's letter, of $256$ pairs.
$^{*}$Ratio of pair means over the isolated span.  Not interpretable where
isolation drops accuracy below $0.90$.  $^{\dagger}$Post-hoc, added after the
letter-hidden accuracy of $1.000$ on Qwen3-VL-8B was observed.  Writes with
the glyphs hidden are measured against the letter-hidden base run.}
\label{tab:rebuttal-mixing}
\begin{tabular*}{\linewidth}{@{\extracolsep{\fill}}lrrrr@{}}
\toprule
& \multicolumn{2}{c}{Qwen3-VL-8B} & \multicolumn{2}{c}{Qwen2.5-VL-7B} \\
\cmidrule(lr){2-3}\cmidrule(l){4-5}
& V & H & V & H \\
\midrule
Clean span (logits) & $53.97$ & $53.34$ & $19.22$ & $19.62$ \\
\addlinespace[2pt]
\multicolumn{5}{@{}l}{\emph{Donor tokens written into the base run at the visual interface (recovery)}} \\
\quad Pixel-changed tokens & $22.4$ & $1.0$ & $93.2$ & $74.9$ \\
\quad Pixel-identical tokens & $77.5$ & $99.0$ & $6.5$ & $24.1$ \\
\qquad $95\%$ CI & {\scriptsize$[75.1,\,79.8]$} & {\scriptsize$[98.7,\,99.1]$} & {\scriptsize$[6.0,\,7.1]$} & {\scriptsize$[22.0,\,26.3]$} \\
\qquad flips & $227$ & $255$ & $0$ & $29$ \\
\quad Four label glyphs & $22.4$ & $37.0$ & $98.4$ & $93.9$ \\
\quad All tokens outside the four glyphs & $77.5$ & $60.1$ & $1.6$ & $5.7$ \\
\qquad flips & $227$ & $155$ & $0$ & $0$ \\
\quad Matched label glyph & $10.3$ & $9.4$ & $74.0$ & $49.5$ \\
\quad Key (matched symbol) & $0.02$ & $0.02$ & $0.01$ & $0.02$ \\
\qquad $95\%$ CI & {\scriptsize$[-0.03,\,0.08]$} & {\scriptsize$[-0.04,\,0.07]$} & {\scriptsize$[-0.10,\,0.12]$} & {\scriptsize$[-0.06,\,0.09]$} \\
\qquad flips & $0$ & $0$ & $0$ & $0$ \\
\addlinespace[2pt]
\multicolumn{5}{@{}l}{\emph{Isolated in every encoder block}} \\
\quad Each label glyph: accuracy, base\,/\,donor & $1.000$\,/\,$1.000$ & $0.977$\,/\,$0.973$ & $0.984$\,/\,$0.980$ & $0.332$\,/\,$0.320$ \\
\qquad isolated donor glyph written in$^{*}$ & $89.5$ & $84.2$ & $89.6$ & -- \\
\qquad $95\%$ CI & {\scriptsize$[88.3,\,90.6]$} & {\scriptsize$[82.5,\,85.8]$} & {\scriptsize$[87.4,\,91.8]$} &  \\
\quad Each symbol: accuracy, base\,/\,donor & $0.949$\,/\,$0.949$ & $0.633$\,/\,$0.578$ & $0.965$\,/\,$0.961$ & $0.273$\,/\,$0.285$ \\
\addlinespace[2pt]
\multicolumn{5}{@{}l}{\emph{All four label glyphs hidden from the language model}} \\
\quad Accuracy, base\,/\,donor & $1.000$\,/\,$1.000$ & $0.996$\,/\,$1.000$ & $0.480$\,/\,$0.453$ & $0.961$\,/\,$0.961$ \\
\quad Span that survives & $99.0$ & $98.8$ & $37.2$ & $70.6$ \\
\quad Equal-size background hidden, accuracy & $1.000$ & $0.998$ & $1.000$ & $1.000$ \\
\quad Glyphs also isolated in the encoder$^{\dagger}$, accuracy & $0.262$\,/\,$0.223$ & $0.277$\,/\,$0.230$ & $0.262$\,/\,$0.223$ & $0.273$\,/\,$0.250$ \\
\qquad pairs with identical base and donor logits & $256$ & $256$ & $256$ & $256$ \\
\quad Donor key tokens written in$^{\dagger}$ & $0.00$ & $0.01$ & $3.83$ & $0.24$ \\
\qquad $95\%$ CI & {\scriptsize$[-0.06,\,0.06]$} & {\scriptsize$[-0.04,\,0.06]$} & {\scriptsize$[3.28,\,4.40]$} & {\scriptsize$[0.14,\,0.35]$} \\
\qquad flips & $0$ & $0$ & $7$ & $0$ \\
\quad Equal-size background written in$^{\dagger}$ & $0.13$ & $0.00$ & $-0.72$ & $0.07$ \\
\addlinespace[2pt]
\multicolumn{5}{@{}l}{\emph{Eight readout heads forced to read one region of the donor run}} \\
\quad Matched label glyph & $89.7$ & $87.2$ & $62.4$ & $68.3$ \\
\quad Key & $3.7$ & $1.0$ & $25.7$ & $11.1$ \\
\qquad $95\%$ CI & {\scriptsize$[2.9,\,4.4]$} & {\scriptsize$[0.8,\,1.2]$} & {\scriptsize$[24.9,\,26.6]$} & {\scriptsize$[10.5,\,11.7]$} \\
\quad Other exchanged symbol$^{\dagger}$ & $-1.8$ & $-1.1$ & $-22.3$ & $-8.7$ \\
\bottomrule
\end{tabular*}
\end{table}

\textbf{The encoder spreads the printed label, and the key's mixed tokens
still move no answer} (Table~\ref{tab:rebuttal-mixing}).  Written into the
base run, the donor's pixel-identical tokens carry $\mixCompPixThrV\%$ and
$\mixCompPixThrH\%$ of the margin on Qwen3-VL-8B and flip
$\mixCompPixFlipsThrV$ and $\mixCompPixFlipsThrH$ of $\mixPairs$ answers.  On
Qwen2.5-VL-7B the four label glyphs carry $\mixLFourTwoV\%$ and
$\mixLFourTwoH\%$ and everything outside them $\mixCompLFourTwoV\%$ and
$\mixCompLFourTwoH\%$, with no flip.  The key's tokens, with everything the
encoder mixed into them, move the answer by at most $\mixKeyMax\%$ of the
margin, with every CI inside $\pm\mixKeyCIMax\%$, and change none of the
$\mixPairs$ answers in any of the four settings.

\textbf{Without the encoder's mixing, the printed label still decides.}
Isolating each label glyph in every encoder block, so that its tokens see only
that glyph and no other token sees any glyph, keeps accuracy at
$\mixIsoAccMin$ or above in three of the four settings.  There the isolated
donor glyph, written into the isolated base run at the matched row, recovers
$\mixIsoRecMin\%$ to $\mixIsoRecMax\%$ of the isolated span.  On
Qwen2.5-VL-7B horizontal, isolation drops accuracy to $\mixIsoTwoHBase$ and
$\mixIsoTwoHDonor$ while the linear probe still reads the isolated matched
glyph's label at $1.000$, so in that layout the model answers from intact
glyphs only with encoder context.  Isolating each symbol the same way keeps
accuracy at $\mixIsoSAccMin$ or above in both vertical layouts, so there the
label the encoder writes into the symbols is not needed for a correct
answer.

\textbf{On Qwen3-VL-8B the answer reads copies of the label that the
encoder writes outside the glyphs.}  Hiding all four label glyphs from every
other token at every layer of the language model leaves Qwen3-VL-8B's
accuracy at $\mixHiddenAccMin$ or above and $\mixLambdaThrV\%$ and
$\mixLambdaThrH\%$ of the margin.  On Qwen2.5-VL-7B the same mask leaves
$\mixLambdaTwoV\%$ and $\mixLambdaTwoH\%$ of the margin, and vertical
accuracy falls to $\mixHiddenAccTwoVLo$ and $\mixHiddenAccTwoVHi$.  Hiding an
equal number of background tokens keeps accuracy at $\mixBGAccMin$ or above.
Two checks added after the Qwen3-VL-8B accuracy was observed (marked
$^{\dagger}$) confirm the mask and test the key.  With the glyphs also
isolated in the encoder, base and donor give identical logits on all
$\mixPairs$ pairs in every setting and accuracy falls to chance
($\mixPOneAccMin$ to $\mixPOneAccMax$), so once the encoder cannot copy the
labels, nothing about them reaches the answer.  With the glyphs hidden, the
donor's key tokens written into the base run move the answer by at most
$\mixPsiMax\%$ of the margin, with every CI between $\mixPsiCILo\%$ and
$\mixPsiCIHi\%$, and flip no answer in three settings.  On Qwen2.5-VL-7B
vertical they carry $\mixPsiTwoV\%$ $\mixPsiTwoVCI$ and flip
$\mixPsiFlipsTwoV$ answers, against $\mixPsiBGTwoV\%$ for an equal-size
background write.

\begin{table}[!ht]
\centering
\footnotesize
\setlength{\tabcolsep}{3pt}
\caption{The label read by six readout families ($512$ images per
setting, five pair-disjoint folds, chance $0.25$).  Balanced accuracy of the
label.  Linear: the paper's probe.  Attentive: learned-query attention pooling
over the region's tokens.  VLM-style: one cross-attention block with a SwiGLU
layer, then the model's frozen final normalization and unembedding rows of the
four labels.  Affine: a rank-$16$ affine map into the same frozen
unembedding.  Logit lens: the frozen final normalization and unembedding,
untrained.  Heads: the eight readout heads' own value and output
projections at their layers ($23$ to $29$ on Qwen3-VL-8B, $22$ to $26$ on
Qwen2.5-VL-7B), untrained, so their rows report those layers.  The last two
blocks give the share of pairs whose written run is read as the donor's label,
with readouts trained on the other folds' clean images.  At the label glyph
on Qwen3-VL-8B the logit lens names one of the three other labels on every
image.  An MLP probe read the label glyph at $0.269$ to $0.360$ and is
omitted.}
\label{tab:rebuttal-readouts}
\begin{tabular*}{\linewidth}{@{\extracolsep{\fill}}lrrrrrr@{}}
\toprule
& Linear & Attentive & VLM-style & Affine & Logit lens & Heads \\
\midrule
\multicolumn{7}{@{}l}{\emph{Label at the key, visual interface}} \\
\quad Qwen3-VL-8B, V & $1.000$ & $0.859$ & $0.222$ & $0.492$ & $0.245$ & $0.260$ \\
\quad Qwen3-VL-8B, H & $0.998$ & $0.318$ & $0.241$ & $0.350$ & $0.256$ & $0.237$ \\
\quad Qwen2.5-VL-7B, V & $1.000$ & $1.000$ & $0.562$ & $1.000$ & $0.256$ & $0.969$ \\
\quad Qwen2.5-VL-7B, H & $1.000$ & $0.951$ & $0.266$ & $0.886$ & $0.227$ & $0.538$ \\
\addlinespace[2pt]
\multicolumn{7}{@{}l}{\emph{Label at the matched label glyph, visual interface}} \\
\quad Qwen3-VL-8B, V & $1.000$ & $1.000$ & $1.000$ & $1.000$ & $0.000$ & $1.000$ \\
\quad Qwen3-VL-8B, H & $1.000$ & $1.000$ & $1.000$ & $1.000$ & $0.000$ & $1.000$ \\
\quad Qwen2.5-VL-7B, V & $1.000$ & $1.000$ & $1.000$ & $1.000$ & $0.231$ & $1.000$ \\
\quad Qwen2.5-VL-7B, H & $1.000$ & $1.000$ & $1.000$ & $1.000$ & $0.219$ & $1.000$ \\
\addlinespace[2pt]
\multicolumn{7}{@{}l}{\emph{Label at the key, final layer}} \\
\quad Qwen3-VL-8B, V & $0.998$ & $0.970$ & $0.307$ & $0.969$ & $0.579$ & -- \\
\quad Qwen3-VL-8B, H & $0.988$ & $0.935$ & $0.432$ & $0.939$ & $0.475$ & -- \\
\quad Qwen2.5-VL-7B, V & $1.000$ & $1.000$ & $1.000$ & $1.000$ & $0.974$ & -- \\
\quad Qwen2.5-VL-7B, H & $0.998$ & $0.996$ & $0.786$ & $0.992$ & $0.863$ & -- \\
\addlinespace[2pt]
\multicolumn{7}{@{}l}{\emph{Donor label read at the key after the donor's key tokens are written in}} \\
\quad Qwen3-VL-8B, V & $1.000$ & $0.906$ & $0.246$ & $0.594$ & $0.227$ & $0.273$ \\
\quad Qwen3-VL-8B, H & $1.000$ & $0.336$ & $0.254$ & $0.422$ & $0.238$ & $0.316$ \\
\quad Qwen2.5-VL-7B, V & $1.000$ & $1.000$ & $0.586$ & $1.000$ & $0.250$ & $0.035$ \\
\quad Qwen2.5-VL-7B, H & $1.000$ & $0.977$ & $0.289$ & $0.969$ & $0.234$ & $0.188$ \\
\addlinespace[2pt]
\multicolumn{7}{@{}l}{\emph{The same, at layer $20$ (Qwen3-VL-8B) and $15$ (Qwen2.5-VL-7B)}} \\
\quad Qwen3-VL-8B, V & $0.000$ & $0.027$ & $0.199$ & $0.031$ & $0.266$ & -- \\
\quad Qwen3-VL-8B, H & $0.004$ & $0.055$ & $0.227$ & $0.023$ & $0.262$ & -- \\
\quad Qwen2.5-VL-7B, V & $0.004$ & $0.012$ & $0.164$ & $0.059$ & $0.270$ & -- \\
\quad Qwen2.5-VL-7B, H & $0.000$ & $0.004$ & $0.102$ & $0.031$ & $0.234$ & -- \\
\bottomrule
\end{tabular*}
\end{table}

\textbf{No readout family reads the key's label better than the linear
probe} (Table~\ref{tab:rebuttal-readouts}).  Beside the probe we trained an
attentive probe, a VLM-style readout that ends in the model's frozen final
normalization and unembedding, and an affine map into that unembedding.  We
also applied two untrained readouts of the model's own, the logit lens and
the value and output projections of the eight readout heads at their layers.
At the label glyph, the four trained readouts reach $\mixTrainedGlyphMin$ or
above at every layer and the heads' projections $1.000$.  At the key the
linear probe reads the label at $\mixLinearKeyMin$ or above, while on
Qwen3-VL-8B the VLM-style readout reads it at chance ($\mixVLMKeyThrV$
$\mixVLMKeyCIThrV$ and $\mixVLMKeyThrH$ $\mixVLMKeyCIThrH$) and so do the
heads' projections ($\mixHeadsKeyThrV$ and $\mixHeadsKeyThrH$).  On
Qwen2.5-VL-7B the heads' projections read the key at $\mixHeadsKeyTwoV$
$\mixHeadsKeyCITwoV$ and $\mixHeadsKeyTwoH$ $\mixHeadsKeyCITwoH$ at their
layers.

\textbf{Forced to read the key, the readout heads barely move
Qwen3-VL-8B's answer.}  When the outputs of the eight readout heads are
replaced in the base and the donor run by a uniform read of one region, the
matched label glyph carries $\mixPhiMLThrV\%$ and $\mixPhiMLThrH\%$ of the
margin and the key $\mixPhiMSThrV\%$ $\mixPhiMSCIThrV$ and $\mixPhiMSThrH\%$
$\mixPhiMSCIThrH$.  On Qwen2.5-VL-7B the key carries $\mixPhiMSTwoV\%$ and
$\mixPhiMSTwoH\%$, against $\mixPhiMLTwoV\%$ and $\mixPhiMLTwoH\%$ for the
glyph.  Read the same way, the other exchanged symbol, whose donor label is
the base's answer, moves the answer toward that label in every setting
($\mixPhiOSThrV\%$, $\mixPhiOSThrH\%$, $\mixPhiOSTwoV\%$ and
$\mixPhiOSTwoH\%$, post-hoc), so the heads' read follows the label each symbol
carries at their layers.

\textbf{The label the readout heads can read at the key is recomputed
from the image's own legend.}  Written into the base run at the interface,
the donor's key tokens carry the donor's label for the linear probe on every
pair.  By layer $20$ on Qwen3-VL-8B and layer $15$ on Qwen2.5-VL-7B, the
linear, attentive and affine readouts read it on at most $\mixLateMax\%$ of
pairs, the overwrite of Sec.~\ref{sec:key}.  At their own layers, the readout
heads' projections read the donor's label on $\mixHeadsInstTwoV$ and
$\mixHeadsInstTwoH$ of Qwen2.5-VL-7B pairs and the base's on
$\mixHeadsKeepTwoV$ and $\mixHeadsKeepTwoH$.

These analyses use two checkpoints and the synthetic legends of
Sec.~\ref{sec:key}.  They show that the key's tokens move no answer with the
encoder's mixing included, and that no tested readout reads a label at the
key's interface tokens better than the linear probe.  The printed label
reaches the answer on Qwen3-VL-8B mainly through copies the encoder writes
outside the glyphs, and on Qwen2.5-VL-7B mainly through the glyphs' own
tokens, where the language model also writes a recomputed label into the key
that the readout heads can read.  How the encoder writes the copies is not
traced.

\textbf{Reproducibility.}  The protocol, with conditions, estimators and
readings, was fixed before any intervened forward pass and ships with the
supplement in \texttt{docs/studies/} as protocol
\href{https://anonymous.4open.science/r/sightline-supplement/docs/studies/21_rebuttal_encoder_mixing_and_readouts.md}{21}.
The rows marked $^{\dagger}$ come from a block specified after the
letter-hidden answers and before any readout result was read.  It changes no
reading fixed in advance.  Every run used one CPU interface (bf16) per pair,
and every check was exact on every pair: writing all of the base's or the
donor's interface tokens reproduced the clean logits, a mask that hides
nothing reproduced the unmasked run, isolating the glyphs left every other
token identical across the pair, and isolating the symbols left their own
tokens identical.  No pair was excluded.

\end{document}